\documentclass[10pt,twocolumn,letterpaper]{article}

\usepackage{wacv}

\usepackage{pifont}
\newcommand{\cmark}{\ding{51}}
\newcommand{\xmark}{\ding{55}}

\usepackage[accsupp]{axessibility}
\usepackage{tocloft}
\cftpagenumbersoff{section}
\cftpagenumbersoff{subsection}
\cftpagenumbersoff{subsubsection}

\usepackage{algorithm}
\usepackage{algorithmic}

\usepackage{tabularx}

\newcommand{\pvqa}{\textsc{PolarityVQA}\xspace}
\newcommand{\pvqap}{\textsc{PolarityVQA-Protocol}\xspace}
\newcommand{\pvqab}{\textsc{PolarityVQA-Bench}\xspace}

\newcommand{\Yes}{\textsc{Yes}}
\newcommand{\No}{\textsc{No}}

\usepackage{listings}
\usepackage[skins,breakable]{tcolorbox}
\tcbuselibrary{listings}

\lstdefinestyle{promptstyle}{
  basicstyle=\ttfamily\footnotesize,
  breaklines=true,
  breakatwhitespace=false,
  columns=fullflexible,
  keepspaces=true,
  showstringspaces=false,
  tabsize=2
}

\newcommand{\setA}{\mathcal{A}}
\newcommand{\setU}{\mathcal{U}}
\newcommand{\setO}{\mathcal{O}}
\newcommand{\setX}{\mathcal{X}}
\newcommand{\setQ}{\mathcal{Q}}

\newcommand{\fnE}{\mathrm{E}}
\newcommand{\fnP}{\mathrm{P}}
\newcommand{\fnN}{\mathrm{N}}
\newcommand{\fnC}{\mathrm{C}}
\newcommand{\fnA}{\mathrm{A}}

\newcommand{\prob}{\text{Pr}}

\definecolor{wacvblue}{rgb}{0.21,0.49,0.74}
\usepackage[breaklinks,colorlinks,allcolors=wacvblue]{hyperref}

\def\confName{WACV}
\def\confYear{2027}

\title{\textsc{PolarityVQA}: A Diagnostic Benchmark and Reliability-Aware Protocol for Multi-Object Attribute Binding in Text-to-Image Evaluation}

\author{
Jihyun Yu$^{1}$,\quad
Mingyeong Song$^{1,*}$,\quad
Jaeyi Sung$^{1,*}$,\quad
Soomin Kim$^{1}$,\\
Wonho Bae$^{2}$,\quad
Mingyu Kim$^{3}$,\quad
Junhyug Noh$^{1,\dagger}$
\\[0.4em]
$^{1}$Ewha Womans University\quad
$^{2}$University of British Columbia\quad
$^{3}$Kookmin University
\\[0.1em]
{\ttfamily\small
\{jeehyun.yu, smk0219, hellojaeyi98, rosy1216, junhyug\}@ewha.ac.kr}
\\[0.1em]
{\small Project page: \url{https://yugomee.github.io/PolarityVQA/}}
}

\newcommand{\wacvteaserfigure}{%
\vspace{-2.5em}
\begin{center}
\includegraphics[width=0.95\textwidth]{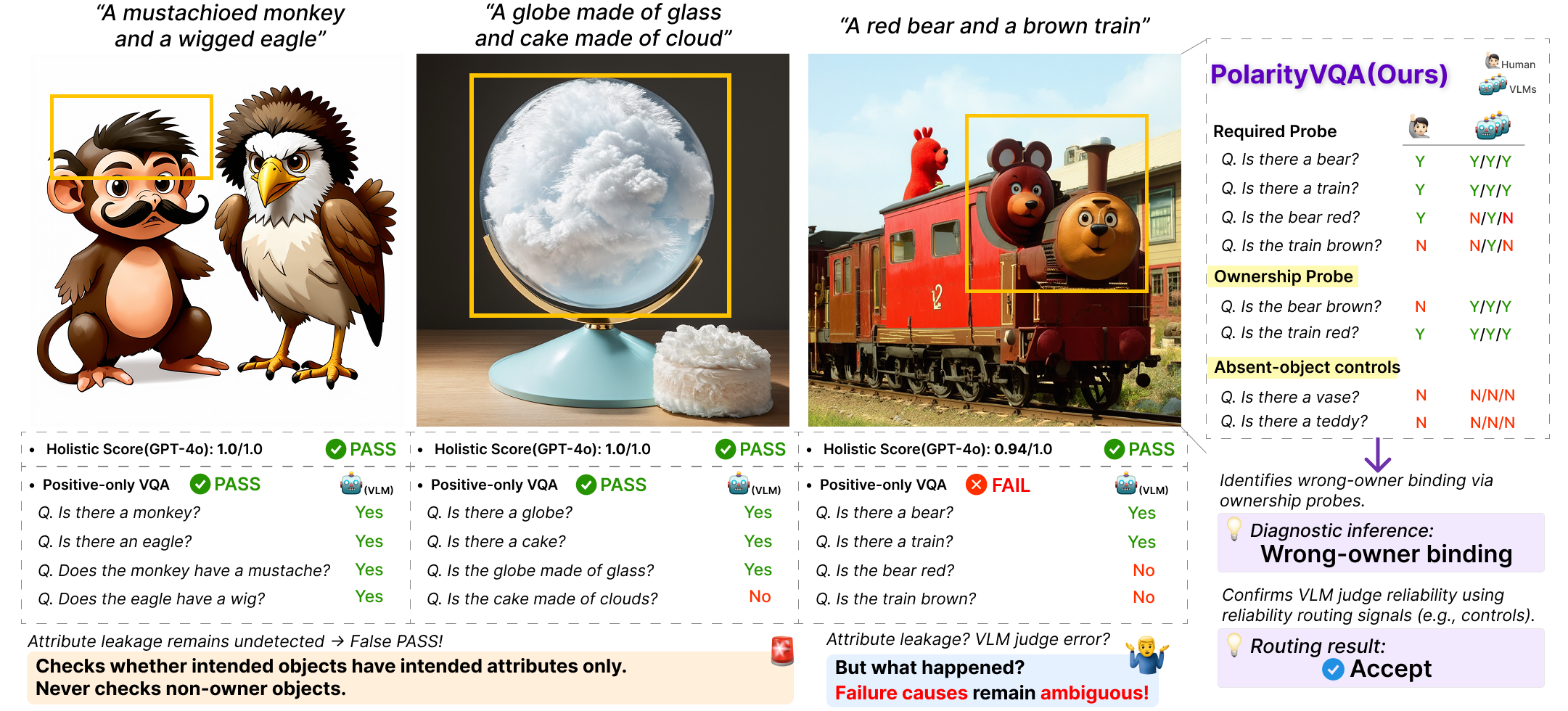}
\vspace{-0.8em}
\captionof{figure}{
Motivation for \pvqa.
Positive-only VQA verifies required facts but can miss attribute leakage onto non-owner objects.
\pvqa adds ownership-violation probes to diagnose wrong-owner binding and cross-owner leakage.
It then routes VLM judgments into \textsc{Accept}, \textsc{Flag}, or \textsc{Defer} using reliability signals, yielding diagnostic reports that distinguish generation failures from potentially unreliable judgments.
}
\label{fig:motivation}
\end{center}
\vspace{0.1em}
}
\makeatletter
\apptocmd{\@maketitle}{\wacvteaserfigure}{}{\typeout{Failed to patch maketitle}}
\makeatother

\begin{document}
\maketitle

\addtocontents{toc}{\protect\setcounter{tocdepth}{-1}}

\begingroup
\renewcommand{\thefootnote}{}
\footnotetext{$^{*}$Equal contribution. \quad $^{\dagger}$Corresponding author.}
\endgroup

\AddToHookNext{shipout/foreground}{%
  \put(36pt,\dimexpr 12pt-\paperheight\relax){%
    \parbox[b]{\dimexpr\paperwidth-72pt\relax}{%
      \centering
      \fontsize{6}{7}\selectfont
      \textcopyright\ 2027 IEEE.
      Personal use of this material is permitted.
      Permission from IEEE must be obtained for all other uses, in any current or future media, including reprinting/republishing this material for advertising or promotional purposes, creating new collective works, for resale or redistribution to servers or lists, or reuse of any copyrighted component of this work in other works.
    }%
  }%
}

\begin{abstract}
VQA-based evaluation of text-to-image (T2I) models typically verifies required objects and attributes through positive probes.
However, positive-only verification cannot reliably distinguish missing attributes, wrong-owner binding, cross-owner leakage, or VLM judge errors in multi-object prompts.
We introduce \pvqa, a diagnostic evaluation suite for auditing multi-object attribute binding and VLM judge reliability. \pvqa augments positive probes with ownership-violation probes: affirmative-form expected-\No{} questions that test whether a prompt-specified attribute appears on a non-owner object.
It then maps probe answers into interpretable diagnostic signatures and routes automatic judgments into \textsc{Accept}, \textsc{Flag}, or \textsc{Defer} using reliability signals, including absent-object controls, cross-VLM disagreement, repeatability instability, and target-presence contradictions.
We instantiate \pvqa as \pvqab, a human-grounded benchmark with 400 prompts, 3{,}200 generated images, and 4{,}232 released probe specifications, including 800 prompt-level absent-object controls. We also provide \pvqap, a label-free audit protocol for new prompt--image sets. On \pvqab, {22.0\%} of images that pass all positive required probes still contain a human-confirmed ownership violation.
Reliability Routing reduces VLM--human diagnostic error from 24.4\% to 15.5\% at 73.2\% \textsc{Accept} coverage.
\end{abstract}
\section{Introduction}
\label{sec:intro}

Text-to-image (T2I) generation has made rapid progress in visual quality and prompt following, but multi-object prompts still expose a fundamental compositional weakness: attribute ownership. As illustrated in Figure~\ref{fig:motivation}, for a prompt such as ``a red bear and a brown train,'' a model may generate both objects and both attributes, yet still bind the attributes incorrectly. The bear should be red, the train should be brown, and each attribute should be restricted to its intended owner. Thus, evaluating multi-object attribute binding requires more than checking whether required objects and attributes appear; it also requires checking whether each attribute is assigned only to its intended object.

Existing automatic T2I evaluation only partially addresses this problem. Holistic VLM-as-a-judge methods provide flexible image--prompt alignment scores~\cite{genai_arxiv2024,han2024evalmuse,r2f_iclr2025}, but a single score rarely explains which object or attribute failed. VQA-based evaluation improves interpretability by decomposing prompts into positive visual questions, such as ``Is there a bear?'' or ``Is the bear red?''~\cite{tifa_cvpr2023,geneval2_arxiv2025,t2icomp++_tpami2025}. These positive required probes are useful for verifying prompt-specified facts, but they are diagnostically incomplete for ownership evaluation. A negative answer to ``Is the bear red?'' cannot distinguish whether the bear is missing, the red attribute is absent, the attribute has moved to another object, or the VLM judge failed to recognize the evidence. Conversely, a positive answer does not rule out cross-object leakage: the bear may be red while the train is also red. Therefore, positive-only VQA can both under-specify failure causes and overestimate compositional success.

This limitation is amplified by the use of VLMs as automatic judges. To test ownership, an evaluator must ask not only expected-\Yes{} questions about required facts, but also expected-\No{} questions about unsupported bindings, such as ``Is the train red?'' for the prompt above. A \Yes{} answer to such a question may indicate a real ownership failure, but it may also be a false alarm caused by VLM over-affirmation, hallucination, or visual ambiguity~\cite{pope_emnlp2023,hallusionbench_cvpr2024,trihe_tmlr2025,rbench_icml2024,xiao2026finer}. Thus, an ownership-aware evaluator must solve two coupled problems: it must expose unsupported owner--attribute bindings, and it must decide when the resulting VLM alarms are reliable enough to report.

We propose \pvqa, a reliability-aware diagnostic protocol for multi-object T2I evaluation. Given a multi-object prompt, \pvqa automatically constructs ownership-violation probes in addition to positive required probes. These probes transfer a prompt-specified attribute to a non-owner object and ask whether the unsupported binding is visually present. For a red bear and a brown train, \pvqa asks not only ``Is the bear red?'' and ``Is the train brown?'' but also expected-\No{} questions such as ``Is the train red?'' and ``Is the bear brown?'' A \Yes{} answer to such a probe is treated as an \emph{ownership alarm}: candidate evidence that an attribute appears on a non-owner object.

\pvqa then maps probe answers to diagnostic signatures. If the intended owner lacks the attribute while a visible non-owner has it, the failure is diagnosed as wrong-owner binding; if the intended owner has the attribute but a visible non-owner also has it, the failure is diagnosed as cross-owner leakage. Together with object-presence and required-attribute probes, these rules separate missing objects, missing attributes, wrong-owner binding, cross-owner leakage, and non-informative cases where ownership cannot be tested because the non-owner target is absent.

Finally, \pvqa routes automatic VLM judgments using reliability signals such as absent-object controls, cross-VLM disagreement, repeatability instability, and target-presence contradictions. The output is not a single corrected scalar score, but a diagnostic report that shows what failed, where ownership alarms arise, and whether each automatic judgment is reliable enough to report or should be treated with caution.

We instantiate this protocol as \pvqab, a human-grounded benchmark built from multi-object compositional prompts, and evaluate it with multiple T2I generators and VLM judges. On \pvqab, the ownership-aware diagnostic view reveals failures and VLM judge errors that are masked by positive-only scoring, while reliability-aware routing improves agreement on the retained automatic subset. Together, \pvqa provides a polarity-aware audit layer for T2I evaluation: it diagnoses both generation failures and unreliable VLM-as-a-judge behavior.
Our contributions are:
\begin{itemize}[leftmargin=*]
    \item We identify and address an ownership blind spot in positive-only VQA evaluation for multi-object T2I prompts by introducing ownership-violation probes, affirmative-form expected-\No{} questions that expose wrong-owner binding and cross-owner leakage.
    \item We propose a reliability-aware diagnostic protocol that combines probe construction, Diagnostic Inference, and Reliability Routing to separate generation failures from unreliable VLM judgments.
    \item We instantiate the protocol as \pvqab, a human-grounded benchmark for multi-object attribute ownership, and provide \pvqap, a label-free audit protocol for new prompt--image sets.
    \item We show that ownership-aware evaluation reveals failures hidden by positive-only scoring and that reliability-aware routing improves the trustworthiness of automatic diagnostic reports.
\end{itemize}

\begin{figure*}[t!]
\centering
\includegraphics[width=\textwidth]{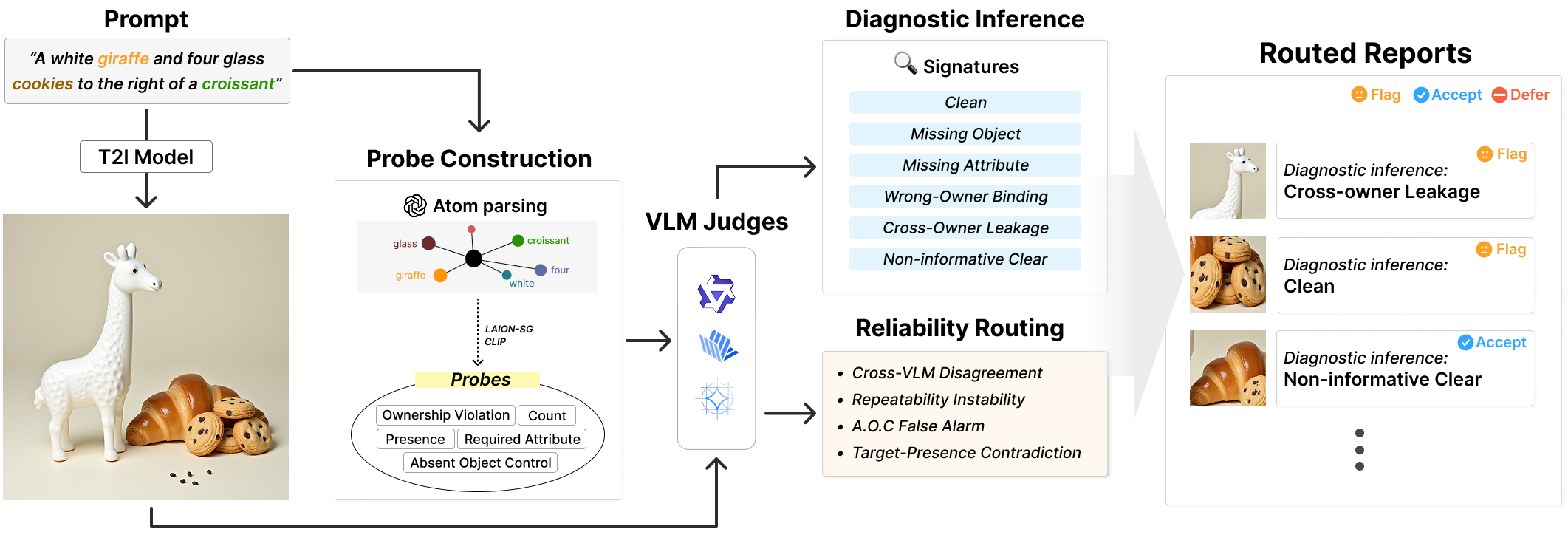}
\vspace{-4mm}
\caption{
Overview of \pvqa.
Given a multi-object prompt and image, \pvqa constructs positive, ownership-violation, count, and absent-object-control probes.
VLM answers are converted into diagnostic signatures and routed using reliability signals, producing reports that indicate both generation failures and whether the automatic judgment is reliable enough to report.
The same pipeline supports \pvqab, a human-grounded benchmark, and \pvqap, a label-free audit protocol.
}
\label{fig:overview}
\end{figure*}

\section{Related Work}
\label{sec:related}

\noindent\textbf{Compositional T2I Evaluation.}
T2I evaluation has shifted from global similarity benchmarks~\cite{imagen_neurips2022,tise_eccv2022,het2i_2022,dalleval_iccv2023,hrsbench_iccv2023} toward fine-grained compositionality.
Current suites evaluate spatial relations, visual primitives~\cite{ghosh2023geneval,geneval2_arxiv2025}, broader compositional phenomena~\cite{t2icomp_neruips2023,t2icomp++_tpami2025,genai_arxiv2024}, or rare combinations~\cite{r2f_iclr2025}, but typically summarize performance using aggregate scores or positive fact verification.
\pvqa is complementary: rather than introducing another metric, it adds a targeted diagnostic layer to audit whether prompt-specified attributes are restricted to their intended owners.

\smallskip
\noindent\textbf{VQA-Based and Counterfactual Evaluation.}
Decomposing prompts into atomic visual questions improves interpretability~\cite{tifa_cvpr2023,cho2024davidsonian,wan2025compalign}, but existing T2I protocols primarily verify required positive facts.
Caption-level hard-negative benchmarks show that positive examples alone are insufficient for evaluating compositionality~\cite{ma2023crepe,hsieh2023sugarcrepe}.
\pvqa explicitly localizes this counterfactual test to owner--attribute binding within generated images.

\smallskip
\noindent{\textbf{Negative-Query Evaluation and VLM Judge Reliability.}
FINER~\cite{xiao2026finer} evaluates fine-grained MLLM hallucination using negative queries with plausible but unsupported object or attribute alternatives.
In \pvqa, the VLM instead judges generated images, and expected-\No{} ownership probes test whether a prompt-specified attribute appears on a co-prompt non-owner.
Together with positive probes, they distinguish missing attributes, wrong-owner binding, and cross-owner leakage.
Because false \Yes{} responses can fabricate ownership failures~\cite{pope_emnlp2023,hallusionbench_cvpr2024,rbench_icml2024,trihe_tmlr2025,pham2024h}, \pvqa routes judgments using AOC false alarms, cross-VLM disagreement, repeatability instability, and logical contradictions.
FineGRAIN studies broader T2I failure taxonomies~\cite{hayes2026finegrain}, whereas \pvqa focuses on multi-object attribute ownership and reliability-aware auditing.
Comparisons are provided in Appendices~\ref{app:finer} and~\ref{app:extended_related_work}.}

\section{The \pvqa Evaluation Design}
\label{sec:method}

\pvqa is an evaluation design for diagnosing multi-object attribute binding and auditing the reliability of VLM-as-a-judge evaluation. Its key principle is to separate three steps that are often conflated in VQA-based evaluation: \emph{Probe Construction} (determines what visual facts should be asked), \emph{Diagnostic Inference} (maps probe answers into interpretable failure signatures), and \emph{Reliability Routing} (estimates whether an automatic VLM judgment is reliable enough to report).
This design supports two instantiations. \pvqap applies the pipeline to new prompt--image sets without human labels, producing automatic diagnostic hypotheses and reliability routes. \pvqab is a benchmark instantiation with human-verified question validity, visual answers, absent-object controls, and diagnostic labels (see \Cref{fig:overview}).

\subsection{Probe Construction}
\label{sec:probe_construction}

\noindent\textbf{Typed Atoms and Probes.}
Given a prompt $T$, \pvqa parses it into typed visual atoms.
Let $\setO =\{o_i\}_{i=1}^{n}$ be the set of parsed prompt objects. Each object $o_i$ has an optional expected count $c_i^\star$ and a set of visually checkable attributes $\setA_i$. We define the set of owner--attribute units as:
\begin{equation}
\mathcal{U}=\{(o_i,a): o_i\in \setO,\; a\in \setA_i\}.
\end{equation}
For each unit $u=(o,a)$, $o$ is the intended owner and $a$ is a prompt-specified attribute.

\pvqa constructs five probe families, summarized in Table~\ref{tab:probe_families}. Presence and required-attribute probes are expected-\Yes{} questions that verify prompt-required facts following~\citep{tifa_cvpr2023,cho2024davidsonian,geneval2_arxiv2025}. Ownership-violation probes are expected-\No{} questions that test whether an attribute appears on a non-owner object. Count probes are used only when an explicit count is specified. Absent-object controls (AOCs) are expected-\No{} object-presence probes used to detect VLM over-affirmation and hallucination.

\begin{table}[t]
  \centering
  \caption{Probe families in \pvqa. Ownership-violation probes are expected-\No{} questions written in affirmative form.}
  \label{tab:probe_families}
  \footnotesize
  \setlength{\tabcolsep}{3pt}
  \renewcommand{\arraystretch}{1.0}
  \begin{tabularx}{\columnwidth}{@{}
    >{\raggedright\arraybackslash}p{0.30\columnwidth}
    >{\centering\arraybackslash}p{0.15\columnwidth}
    >{\raggedright\arraybackslash}X
  @{}}
    \toprule
    \textbf{Probe} & \textbf{Exp.} & \textbf{Role} \\
    \midrule
    Presence & \Yes & Object precondition \\
    Required attribute & \Yes & Intended owner--attribute binding \\
    Ownership violation & \No & Wrong-owner or leakage alarm \\
    Count & Number & Secondary count check \\
    AOC & \No & Judge reliability signal \\
    \bottomrule
  \end{tabularx}
\end{table}

Formally, we define the presence ($\fnE$), required-attribute ($\fnP$), ownership-violation ($\fnN$), count ($\fnC$), and AOC ($\fnA$) probe constructors. The full probe set is defined as follows:
\begin{equation}
\label{eq:probe_set}
\begin{aligned}
\setQ &= \setQ_\fnE \cup \setQ_\fnP \cup \setQ_\fnN \cup \setQ_\fnC \cup \setQ_\fnA,\\
\setQ_\fnE &= \{\fnE(o_i): o_i\in \setO\},\\
\setQ_\fnP &= \{\fnP(o_i,a): (o_i,a)\in\setU\},\\
\setQ_\fnN &= \{\fnN(t,a;o_i): (o_i,a)\in\setU,\; t\in \setO\setminus\{o_i\}\},\\
\setQ_\fnC &= \{\fnC(o_i): c_i^\star \text{ is specified}\},\\
\setQ_\fnA &= \{\fnA(x): x \in \setX_{\mathrm{AOC}}\}.
\end{aligned}
\end{equation}
Here, $\setX_{\mathrm{AOC}} = \setX_{\mathrm{AOC}}^{\mathrm{easy}} \cup \setX_{\mathrm{AOC}}^{\mathrm{hard}}$ and $\fnN(t,a;o_i)$ checks whether target object $t$ exhibits attribute $a$ specified for owner $o_i$. We provide the system prompt used to parse typed atoms using GPT-4o~\citep{gpt4o_2024}, along with detailed examples of probes paired with real prompts, in Appendix~\ref{app:probe_realization}.

\smallskip
\noindent\textbf{Absent-Object Control.}
AOCs are expected-\No{} object-presence probes for detecting judge over-affirmation. Easy AOCs use contextually unlikely objects, whereas Hard AOCs use semantically or visually confusable neighbors. Candidates are filtered and ranked using LAION-SG co-occurrence statistics~\cite{laionsg_arxiv2024} as a construction prior rather than ground-truth absence. Full construction, backup selection, and human validation are described in Appendix~\ref{app:aoc}.

\smallskip
\noindent\textbf{Question Realization.}
Probes are single-fact visual questions. Required-attribute and ownership-violation probes use parallel syntactic structures -- differing only in the target object -- to minimize phrasing artifacts and serve as controlled counterparts. Consider the prompt ``a cactus made of steel and two sunflowers made of glass.'' The required probe ``Is the cactus made of steel?'' pairs with the ownership-violation probe ``Are the sunflowers made of steel?'' Templates are tailored to specific attribute families (e.g., adjectives for color, ``made of'' for material), ensuring natural phrasing. We employ an LLM for question realization using the system prompt and attribute-specific guidelines in Appendix~\ref{app:probe_realization}. After realization, a deterministic quality-control pipeline filters out structurally invalid questions, verifies the target object and answer type, and ensures each probe targets a single visual fact. Broken questions are discarded, while ambiguous but viable candidates are routed to human validation in \pvqab.

\subsection{Diagnostic Inference}
\label{sec:diagnostic_inference}

\begin{figure}[t]
\centering
\includegraphics[width=\columnwidth]{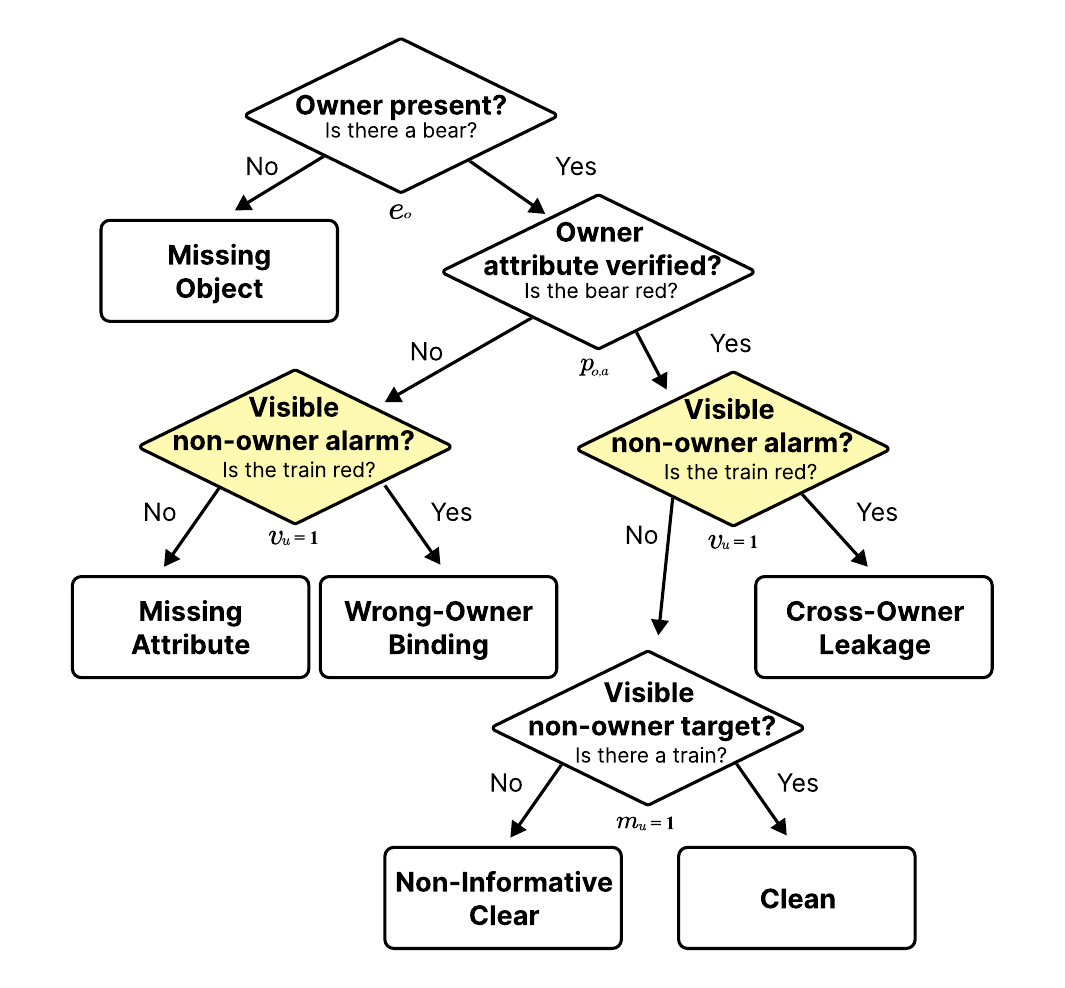}
\caption{Diagnostic Inference for owner--attribute units of the example prompt ``A \textbf{red bear} and a brown train.'' Yellow decision nodes mark the added ownership-violation probes.}
\label{fig:di_flowchart}
\end{figure}

For a valid question $q$ and image $I$, let $y(q,I)$ denote the normalized answer. For readability, we write:
\begin{equation}
\begin{aligned}
e_o &= y(\fnE(o),I),\\
p_{o,a} &= y(\fnP(o,a),I),\\
n_{t\leftarrow o,a} &= y(\fnN(t,a;o),I),
\end{aligned}
\end{equation}
where $e_o$ is the presence answer for object $o$, $p_{o,a}$ is the required-attribute answer for owner--attribute unit $(o,a)$, and $n_{t\leftarrow o,a}$ is the ownership-violation answer for target $t$.

For each owner--attribute unit $u=(o,a)$, we define the target set $\mathcal{T}_u$ for ownership-violation probes and its visible subset $\mathcal{T}^{\mathrm{vis}}_u$ as:
\begin{equation}
\begin{aligned}
\mathcal{T}_u &= \{t\in \setO\setminus\{o\}: \fnN(t,a;o)\in \setQ_\fnN\}, \\
\mathcal{T}^{\mathrm{vis}}_u &= \{t\in\mathcal{T}_u: e_t=\Yes\}.
\end{aligned}
\end{equation}

The visible-target ownership alarm $v_u$ and the visible-target indicator $m_u$ are:
\begin{equation}
\label{eq:alarm_target}
v_u =
\mathbf{1}\!\left[
\exists t\in\mathcal{T}^{\mathrm{vis}}_u:
n_{t\leftarrow o,a}=\Yes
\right],
\quad
m_u =
\mathbf{1}\!\left[\mathcal{T}^{\mathrm{vis}}_u\neq\emptyset\right].
\end{equation}
Here $v_u=1$ means that at least one visible non-owner target raises an ownership alarm, and $m_u=1$ means that at least one non-owner target is visible, so ownership-violation answers are informative for binding diagnosis.

\Cref{fig:di_flowchart} maps model responses to six diagnostic outcomes for an owner--attribute unit:
\begin{itemize}[leftmargin=*]
    \item \textbf{Missing Object:} The owner object is completely absent.
    \item \textbf{Clean:} The owner and its required attribute are verified, at least one non-owner target is visible, and none raises an ownership alarm.
    \item \textbf{Missing Attribute:} Owner is visible but the attribute is unverified; no non-owner alarm.
    \item \textbf{Wrong-Owner Binding:} Attribute is unverified on the owner but affirmed on a visible non-owner ($v_u=1$).
    \item \textbf{Cross-Owner Leakage:} Attribute is verified on the owner but also leaks to a visible non-owner ($v_u=1$).
    \item \textbf{Non-Informative Clear:} Owner is verified clean, but no non-owner was visible ($m_u=0$) to test binding.
\end{itemize}

\subsection{Reliability Routing and Reports}
\label{sec:routing}

Diagnostic Inference yields candidate failure signatures, but automatic VLM judgments may be unreliable. \pvqa therefore routes each valid diagnostic item using four reliability signals: AOC false alarms, cross-VLM disagreement, repeatability instability, and target-presence contradiction. Each item is assigned to \textsc{Accept}, \textsc{Flag}, or \textsc{Defer}, indicating whether the diagnosis is reportable, uncertain, or requires human review, respectively. The full routing algorithm is provided in Appendix~\ref{app:diagnostic_routing}.

\smallskip
\noindent\textbf{Top-Level Safeguard.}
Any target-presence contradiction is routed to \textsc{Defer} outright. If a non-owner target is judged absent but still raises an attribute alarm, the corresponding evidence is treated as logically inconsistent and unreliable.

\smallskip
\noindent\textbf{Routing Logic for Ownership Alarms.}
Diagnostics supported by ownership alarms are routed conservatively because a false positive on an expected-\No{} ownership probe can fabricate an apparent binding failure. Such items are routed as follows:
\begin{itemize}[leftmargin=*]
\item \textbf{\textsc{Defer}:} assigned when there is an Easy AOC false alarm, or when a Hard AOC false alarm is accompanied by cross-VLM disagreement.
\item \textbf{\textsc{Flag}:} assigned when there is cross-VLM disagreement or repeatability instability.
\item \textbf{\textsc{Accept}:} assigned when no safeguard fires.
\end{itemize}

\smallskip
\noindent\textbf{Routing Logic for Expected-\Yes{} Misses.}
Expected-\Yes{} misses include cases where required evidence is not verified, such as missing-object or missing-attribute candidates. These cases are routed based on consensus variance:
\begin{itemize}[leftmargin=*]
\item \textbf{\textsc{Defer}:} assigned when cross-VLM disagreement and repeatability instability occur simultaneously.
\item \textbf{\textsc{Flag}:} assigned when either disagreement or instability occurs individually.
\item \textbf{\textsc{Accept}:} assigned when the miss is stable across judges and repeated runs.
\end{itemize}

\smallskip
\noindent\textbf{Routing Logic for Clean-Looking Cases.}
Clean-looking cases do not fabricate a failure, so they are not deferred after the top-level contradiction safeguard is cleared:
\begin{itemize}[leftmargin=*]
\item \textbf{\textsc{Flag}:} assigned when there is cross-VLM disagreement or repeatability instability.
\item \textbf{\textsc{Accept}:} assigned under total consensus.
\end{itemize}

The routing rules, reliability signals, and decision thresholds are pre-specified independently of Human-GT diagnostic errors and are kept fixed across all generator and primary-judge evaluations.
Robustness analyses under judge variation are provided in Appendix~\ref{app:routing_robustness}.

The output of \pvqa is a routed diagnostic report. It includes an unrouted diagnostic scorecard, diagnostic-signature distributions, routed scorecards over \textsc{Accept} and \textsc{Accept}+\textsc{Flag} subsets, a routing distribution, and a review queue with reason codes. In \pvqab, the same report is evaluated against human-ground-truth answers. In \pvqap, it is interpreted as a label-free reliability-aware audit rather than a ground-truth evaluation.

\section{\pvqab}
\label{sec:bench}

\pvqab instantiates the \pvqa evaluation design as a human-grounded diagnostic benchmark. Its goal is not to introduce another broad prompt collection, but to add a validated diagnostic layer to existing compositional T2I benchmarks. Each retained item links a prompt, generated image, typed atoms, realized probes, deterministic quality-control flags, human validity labels, human visual answers, human-verified AOCs, and diagnostic labels derived by the rules in Section~\ref{sec:method}. This design supports two complementary uses. First, by applying Diagnostic Inference to human answers, \pvqab reveals the human-grounded distribution of T2I compositional failures. Second, by applying the same inference rules to VLM answers, \pvqab enables direct auditing of VLM-as-a-judge reliability under the same probe set. Additional details on the construction of \pvqab are in Appendix~\ref{app:benchmark_construction}.

\subsection{Prompt Sources and Scope}
\label{sec:bench_sources}

\pvqab is built from four compositional T2I benchmarks: GenEval2~\cite{geneval2_arxiv2025}, T2I-CompBench++~\cite{t2icomp++_tpami2025}, RareBench~\cite{r2f_iclr2025}, and GenAI-Bench~\cite{genai_arxiv2024}. We sample 100 main prompts from each source and maintain a source-specific backup pool of 148 prompts. After construction and human validity screening, prompts failing the validity threshold are replaced with validated backup prompts, without enforcing equal source quotas. The final benchmark comprises 302 main prompts and 98 backup prompts: 127 from GenEval2, 121 from T2I-CompBench++, 78 from RareBench, and 74 from GenAI-Bench.

\subsection{Human Annotation}
\label{sec:bench_annotation}
For each prompt, we apply the \pvqa probe-construction pipeline in Section~\ref{sec:probe_construction}. We implement human annotation to provide a validated benchmark suite.

\smallskip
\noindent\textbf{Validity vs. Correctness.}
Human annotation separates \emph{question validity} from \emph{visual answer correctness}. This separation is essential because a valid question may receive either \Yes{} or \No{} depending on the image. In particular, a valid ownership-violation probe may receive a human answer of \Yes{}; this does not invalidate the question, but indicates human-confirmed non-owner evidence. For each prompt--image--question item, annotators provide a validity label and a visual answer. Validity indicates whether the question is grammatical, unambiguous, visually answerable, and consistent with the intended probe semantics. Visual answers are collected for presence, required-attribute, ownership-violation, count, and AOC probes.

\smallskip
\noindent\textbf{Quality Control and Paired Inference.} 
{Annotators were undergraduate and graduate students with backgrounds in artificial intelligence or data science and followed shared task instructions.}
{Each released probe receives a validity label, and visual answers for eight generators are collected in two independent passes. Agreements serve as gold, while disagreements are adjudicated by a third annotator, leaving no unresolved items. Validity is labeled \textsc{Valid}, \textsc{Invalid}, or \textsc{Fixable}; fixable items are rewritten and re-checked. Pooled agreement is 87.3\% exact ($\kappa{=}0.846$) for visual answers and $\kappa{=}0.567$ for validity (Table~\ref{tab:app_iaa}; Appendix~\ref{app:human_annotation}).}
We apply the same Diagnostic Inference rules to human and VLM answers, yielding human-GT and VLM-inferred diagnostic labels. This paired structure enables \pvqab{} to audit both T2I failures and VLM judge errors under the same probe set.

\subsection{Benchmark Statistics}
\label{sec:bench_stats}

Table~\ref{tab:bench_stats} summarizes the benchmark statistics. We provide construction-stage probe and deterministic QC statistics in Appendix~\ref{app:probe_realization}, AOC validation rates in Appendix~\ref{app:aoc}, annotator agreement in Appendix~\ref{app:human_annotation}, and attribute-family distributions in Appendix~\ref{app:additional_results}.
{Of the 898 prompt-level owner--attribute units constructed in \pvqab, two lack a valid owner-existence support probe and therefore cannot enter Diagnostic Inference. Consequently, the diagnostic analyses use 896 units per generator (7{,}168 image-level units across eight generators), while Table~\ref{tab:bench_stats} reports the full construction-level benchmark count.}

\begin{table}[t]
\centering
\caption{{\pvqab benchmark statistics. ``Image'' counts generated images from eight T2I generators. ``Unit'' counts prompt-level owner--attribute units. ``Probe'' counts released prompt-level probe specifications, including core probes and AOC specifications.}}
\label{tab:bench_stats}
\footnotesize
\setlength{\tabcolsep}{3pt}
\renewcommand{\arraystretch}{0.95}
\begin{tabularx}{\columnwidth}{@{}
    >{\raggedright\arraybackslash}p{0.33\columnwidth}
    >{\centering\arraybackslash}p{0.10\columnwidth}
    >{\centering\arraybackslash}p{0.10\columnwidth}
    >{\centering\arraybackslash}p{0.10\columnwidth}
    >{\centering\arraybackslash}p{0.10\columnwidth}
    >{\centering\arraybackslash}X
@{}}
\toprule
\textbf{Source} & \textbf{Prompt} & \textbf{Image} & \textbf{Obj.} & \textbf{Unit} & \textbf{Probe} \\
\midrule
GenEval2~\cite{geneval2_arxiv2025} & 127 & 1016 & 340 & 227 & 1392 \\
T2I-CompBench++~\cite{t2icomp++_tpami2025} & 121 & 968 & 269 & 267 & 1130 \\
RareBench~\cite{r2f_iclr2025} & 78 & 624 & 194 & 205 & 871 \\
GenAI-Bench~\cite{genai_arxiv2024} & 74 & 592 & 204 & 199 & 839 \\
\midrule
Total & 400 & 3200 & 1007 & 898 & 4232 \\
\bottomrule
\end{tabularx}
\end{table}

\begin{table*}[t!]
\centering
\caption{{Model-level diagnostic scorecard across eight generators. Positive-only Pass and Hidden OV are Human-GT image-level measures; the remaining columns are primary-judge unit-level rates. Ownership Viol. aggregates Wrong-Owner Binding and Leakage, and Missing aggregates Missing Object and Missing Attribute. A total of 88 target-presence contradictions are excluded from diagnostic-class numerators but retained in the per-generator denominators (896), leaving the class rates below 100\%. Confidence intervals are reported in Appendix~\ref{app:statistical_uncertainty}.}}
\label{tab:model_scorecard}
\footnotesize
\setlength{\tabcolsep}{3pt}
\renewcommand{\arraystretch}{0.95}
\begin{tabular*}{\textwidth}{@{\extracolsep{\fill}}lcccccc@{}}
\toprule
&
\multicolumn{2}{c}{\textbf{Summary}} &
\multicolumn{2}{c}{\textbf{Ownership risk}} &
\multicolumn{2}{c}{\textbf{Failure profile}} \\
\cmidrule(lr){2-3}\cmidrule(lr){4-5}\cmidrule(lr){6-7}
\textbf{T2I model} &
\textbf{Overall Clean} $\uparrow$ &
\textbf{Positive-only Pass} $\uparrow$ &
\textbf{Hidden OV} $\downarrow$ &
\textbf{Ownership Viol.} $\downarrow$ &
\textbf{Missing} $\downarrow$ &
\textbf{Non-info.} $\downarrow$ \\
\midrule
\multicolumn{7}{@{}l}{{\textbf{U-Net-based baselines}}} \\
{SD~1.5~\cite{sd15_2022_CVPR}} &
{159 / 896 (17.7\%)} &
{71 / 400 (17.8\%)} &
{12 / 71 (16.9\%)} &
{\textbf{143 / 896 (16.0\%)}} &
{482 / 896 (53.8\%)} &
{85 / 896 (9.5\%)} \\
{SDXL~\cite{podell2023sdxl}} &
{247 / 896 (27.6\%)} &
{132 / 400 (33.0\%)} &
{35 / 132 (26.5\%)} &
{217 / 896 (24.2\%)} &
{361 / 896 (40.3\%)} &
{57 / 896 (6.4\%)} \\
\addlinespace[2pt]\midrule
\multicolumn{7}{@{}l}{\textbf{Transformer-based baselines}} \\
SD3~\cite{sd3_sd3.5} &
463 / 896 (51.7\%) &
224 / 400 (56.0\%) &
29 / 224 (12.9\%) &
163 / 896 (18.2\%) &
234 / 896 (26.1\%) &
33 / 896 (3.7\%) \\
SD3.5~\cite{sd3_sd3.5} &
435 / 896 (48.5\%) &
213 / 400 (53.3\%) &
28 / 213 (13.1\%) &
202 / 896 (22.5\%) &
212 / 896 (23.7\%) &
40 / 896 (4.5\%) \\
FLUX.1-dev~\cite{flux2024} &
467 / 896 (52.1\%) &
228 / 400 (57.0\%) &
\textbf{22 / 228 (9.6\%)} &
160 / 896 (17.9\%) &
220 / 896 (24.6\%) &
39 / 896 (4.4\%) \\
\addlinespace[2pt]\midrule
\multicolumn{7}{@{}l}{{\textbf{Composition-aligned models}}} \\
{IterComp~\cite{zhang2025itercomp}} &
{323 / 896 (36.0\%)} &
{177 / 400 (44.2\%)} &
{56 / 177 (31.6\%)} &
{246 / 896 (27.5\%)} &
{284 / 896 (31.7\%)} &
{36 / 896 (4.0\%)} \\
{BiDPO~\cite{liu2026compositional}} &
{316 / 896 (35.3\%)} &
{200 / 400 (50.0\%)} &
{88 / 200 (44.0\%)} &
{311 / 896 (34.7\%)} &
{211 / 896 (23.5\%)} &
{47 / 896 (5.2\%)} \\
{OSPO~\cite{oh2026ospo}} &
{\textbf{518 / 896 (57.8\%)}} &
{\textbf{264 / 400 (66.0\%)}} &
{62 / 264 (23.5\%)} &
{201 / 896 (22.4\%)} &
{\textbf{141 / 896 (15.7\%)}} &
{\textbf{27 / 896 (3.0\%)}} \\
\bottomrule
\end{tabular*}
\end{table*}

\section{Experiments}
\label{sec:experiments}

We evaluate \pvqa as an audit framework for compositional T2I evaluation, addressing four key questions to quantify visual leakage and test reliability routing:
(1) Does positive-only VQA miss critical ownership failures?
(2) What fine-grained failure profiles emerge across different T2I {generators}?
(3) Can reliability signals isolate and filter unstable VLM judgments?
(4) Does ownership-aware evaluation expose judge errors hidden by coarse pass/fail scoring?

\subsection{Experimental Setup}
\label{sec:exp_setup}

\noindent\textbf{Benchmark.}
{We evaluate eight open T2I generators in Table~\ref{tab:model_scorecard} with full human ground truth.}
Unless otherwise stated, results use human-valid probes. Applying the same Diagnostic Inference rules to human and VLM answers yields human-GT and VLM-inferred labels, enabling evaluation of both T2I failures and VLM judge reliability.

\smallskip
\noindent\textbf{VLM Judges.}
We use Qwen3-VL-8B-Instruct~\cite{bai2025qwen3} as the primary judge, with InternVL3-8B~\cite{zhu2025internvl3} and Gemma3-12B~\cite{gemma_2025} as cross-checks. GPT-4o~\cite{gpt4o_2024} parses prompts and constructs questions but does not judge images.

\smallskip
\noindent\textbf{Evaluation Design.}
We compare: (1) \textbf{Positive-only VQA} (presence and required-attribute probes); (2) \textbf{Polarity-aware VQA} (adds ownership-violation probes); and (3) \textbf{\pvqa} (adds existence-conditioned Diagnostic Inference and Reliability Routing). This comparison shows how evaluation shifts from required-fact verification to ownership-aware diagnostic auditing.

\smallskip
\noindent\textbf{Metrics.}
We report four metric groups: (1) positive-only success rates alongside human-confirmed ownership violations, (2) human-GT diagnostic distributions over image-level owner--attribute units, (3) VLM-inferred versus human-GT diagnostic alignment, and (4) routing coverage, agreement rates, and error profiles across \textsc{Accept}, \textsc{Flag}, and \textsc{Defer} subsets. 
Generator settings, VLM judge parameters, and metric definitions are provided in Appendix~\ref{app:experiment_detail}.

\subsection{Model-Level Diagnostic Scorecards}
\label{sec:exp_model_scorecard}

We present the primary output of \pvqa: a model-level diagnostic scorecard. Unlike a scalar score, the scorecard separates three questions: which model most often produces clean owner--attribute bindings, how often positive-only evaluation overstates success, and which failure modes explain the remaining errors. Table~\ref{tab:model_scorecard} summarizes this report for the {eight} evaluated generators.

Two summary columns provide complementary model-level views. Overall Clean is the primary judge-inferred ownership-aware indicator: the intended owner is present, its required attribute is verified, and no visible non-owner raises an ownership alarm. Positive-only Pass instead uses Human-GT answers and reports whether an image satisfies all required presence and required-attribute probes. Thus, Positive-only Pass approximates standard positive VQA reporting, while Overall Clean checks if the binding is clean under \pvqa.

The ownership-risk columns explain when positive-only success is misleading. Hidden OV measures how often human-verified positive-only successful images still contain at least one ownership violation. Ownership Viol. gives the overall rate of wrong-owner binding or cross-owner leakage over owner--attribute units. The failure-profile columns further separate missing content from non-informative cases. Missing aggregates missing-object and missing-attribute failures, while Non-info. denotes cases where the owner binding appears correct but no visible non-owner target is available, so the absence of an ownership alarm should not be treated as strong evidence of correct binding.

{Table~\ref{tab:model_scorecard} yields different rankings across summary and ownership-risk measures. OSPO attains the highest judge-inferred Clean rate (57.8\%) and Human-GT Positive-only Pass rate (66.0\%). 
Its Clean rate exceeds FLUX.1-dev by 5.7 points (95\% paired CI: [2.1, 9.3]). However, FLUX.1-dev has lower Hidden OV (9.6\% vs.\ 23.5\%) and Ownership Violation rates (17.9\% vs.\ 22.4\%) than OSPO, while IterComp and BiDPO exhibit still higher Hidden OV rates (31.6\% and 44.0\%). 
Conversely, SD~1.5's low Ownership Violation rate (16.0\%; 7.7\% under Human-GT) accompanies a 53.8\% Missing rate rather than superior binding. Thus, stronger positive-side performance does not necessarily imply stronger ownership fidelity.}

\begin{table}[t]
\centering
\caption{{OV denotes human-confirmed ownership violation on visible non-owners. Positive-only evaluation may miss such failures.}}
\label{tab:positive_vs_polarity}
\footnotesize
\setlength{\tabcolsep}{4pt}
\renewcommand{\arraystretch}{0.85}
\begin{tabularx}{\columnwidth}{@{}
    >{\raggedright\arraybackslash}p{0.32\columnwidth}
    >{\centering\arraybackslash}p{0.18\columnwidth}
    >{\centering\arraybackslash}p{0.20\columnwidth}
    >{\centering\arraybackslash}X
@{}}
\toprule
\textbf{Subset} & \textbf{\# Img.} & \textbf{\# w/ OV} & \textbf{OV rate} \\
\midrule
{All images} & {3200} & {788} & {24.6\%} \\
{Positive-only success} & {1509} & {332} & {22.0\%} \\
{Positive-only failure} & {1691} & {456} & {27.0\%} \\
\bottomrule
\end{tabularx}
\end{table}

\subsection{Positive-Only VQA Misses Ownership Failures}
\label{sec:exp_positive_only}

We next test the central hypothesis of \pvqa: that verifying required positive attributes is necessary but insufficient for multi-object binding. An image is scored as \textit{positive-only successful} if all human-valid presence and required-attribute probes are answered \Yes{} by human annotators. Conversely, an ownership violation is triggered when an ownership-violation probe receives a human \Yes{} on a visible non-owner target. This target-conditioned definition avoids counting alarms on missing targets and aligns directly with the Diagnostic Inference rules.

{Across all 3{,}200 images, 788 contain at least one human-confirmed ownership violation. More importantly, 332 of the 1{,}509 images certified as successful by positive-only VQA (22.0\%; 95\% prompt-clustered bootstrap CI: [18.8, 25.5]) still contain such a violation (Table~\ref{tab:positive_vs_polarity}; Appendix~\ref{app:statistical_uncertainty}). Thus, this blind spot is not a simple low-score failure. These images pass all human positive probes and verify the intended owner--attribute bindings, yet a prompt-specified attribute also appears on a visible non-owner. These hidden violations therefore constitute cross-owner leakage rather than wrong-owner binding, a failure that positive-only VQA necessarily counts as success because it never tests the additional, incorrect binding.}

\begin{figure}[t]
\centering
\includegraphics[width=\columnwidth]{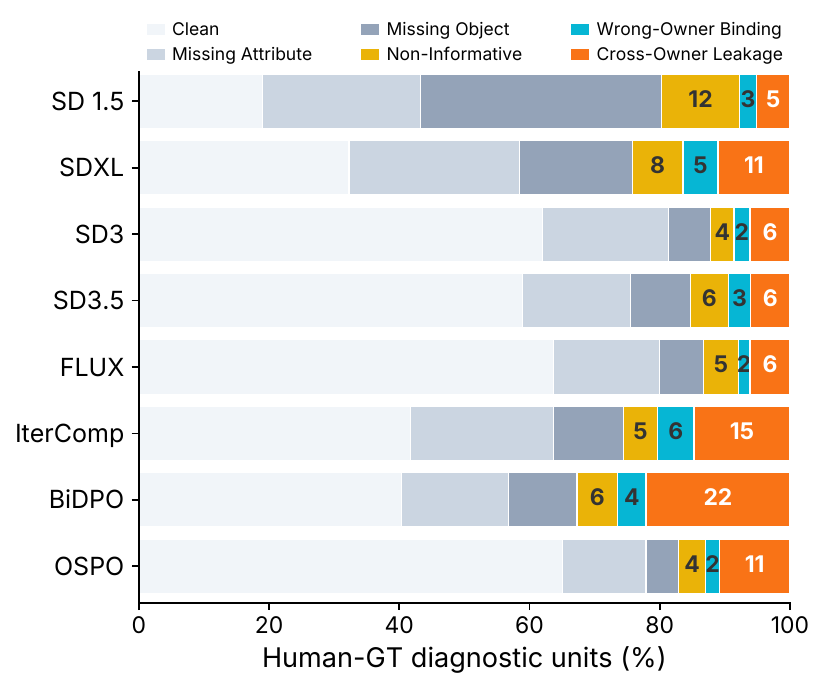}
\vspace{-6mm}
\caption{{Human-ground-truth diagnostic distribution by T2I generator. \pvqa separates aggregate prompt-following performance into interpretable failure modes.}}
\label{fig:diagnostic_distribution}
\end{figure}

\subsection{Diagnostic Failure Profiles}
\label{sec:exp_diagnostic}

We apply Diagnostic Inference to human answers across image-level owner--attribute units of eight T2I generators. As shown in \Cref{fig:diagnostic_distribution}, models with similar positive-only performance exhibit distinct failure profiles, including missing attributes, wrong-owner binding, and cross-owner leakage. Notably, composition-aligned models can achieve strong positive-side performance yet exhibit high ownership-violation rates. Unlike positive-only evaluation, which counts leakage as success and reduces wrong-owner binding to a generic attribute failure, \pvqa exposes these differences rather than masking them behind aggregate scores. Ownership violations also vary substantially across benchmark sources and attribute families, as detailed in Appendix~\ref{app:additional_results}.

\subsection{VLM Judge Reliability and Routing}
\label{sec:exp_routing}

Lastly, we audit VLM judges against human-GT labels in \pvqab\ to evaluate whether Reliability Routing improves selective automatic reporting. Effective routing requires \textsc{Accept} items to yield lower VLM--human error than the unrouted baseline, while \textsc{Defer} items concentrate unreliable judgments. Table~\ref{tab:routing_results} reports coverage, agreement, and error rates across these routing subsets.

\begin{table}[t]
\centering
\caption{{Selective automatic evaluation under Reliability Routing across eight generators. \textsc{Accept}-only items reduce VLM--human error relative to the unrouted baseline, while \textsc{Defer} items isolate unreliable judgments.}}
\label{tab:routing_results}
\footnotesize
\setlength{\tabcolsep}{4pt}
\renewcommand{\arraystretch}{0.85}
\begin{tabularx}{\columnwidth}{@{}
    >{\raggedright\arraybackslash}p{0.36\columnwidth}
    >{\centering\arraybackslash}p{0.18\columnwidth}
    >{\centering\arraybackslash}p{0.20\columnwidth}
    >{\centering\arraybackslash}X
@{}}
\toprule
\textbf{Subset} & \textbf{Coverage} & \textbf{Agree} & \textbf{Error} \\
\midrule
{All valid judgments} & {100.0} & {75.6} & {24.4} \\
{\textsc{Accept} $+$ \textsc{Flag}} & {94.5} & {78.0} & {22.0} \\
{\textsc{Accept} only} & {73.2} & {84.5} & {15.5} \\
{\textsc{Defer} only} & {5.5} & {34.0} & {66.0} \\
\bottomrule
\end{tabularx}
\end{table}

\begin{table}[t]
\centering
\caption{{Per-class reliability (\%) of the primary VLM judge across eight generators. (a) Positive-only Pass/Fail, where \textsc{Pass} denotes $E_o \wedge P_{o,a}$. (b) Unrouted ownership-aware \textsc{Supported}/\textsc{Missing}/\textsc{Misbound} diagnosis. (c) The same diagnosis on the \textsc{Accept} subset. Ownership-aware results exclude 88 target-presence contradictions.}}
\label{tab:classwise_reliability}
\footnotesize
\setlength{\tabcolsep}{4pt}
\renewcommand{\arraystretch}{0.9}
\begin{tabular*}{\columnwidth}{@{\extracolsep{\fill}}lccc@{}}
\toprule
\textbf{Class} & \textbf{Precision} & \textbf{Recall} & \textbf{F1} \\
\midrule
\multicolumn{4}{@{}l@{}}{{\textbf{(a) Positive-only Pass/Fail}\hfill {\scriptsize $n=7{,}168$; agreement $=86.9\%$}}} \\
\textsc{Pass} & {89.5} & {90.2} & {89.8} \\
\textsc{Fail} & {82.0} & {80.8} & {81.4} \\
\addlinespace[2pt]\midrule
\multicolumn{4}{@{}l@{}}{{\textbf{(b) Ownership-aware, unrouted}\hfill {\scriptsize $n=7{,}080$; agreement $=76.6\%$}}} \\
\textsc{Supported} & {88.6} & {76.2} & {81.9} \\
\textsc{Missing} & {80.8} & {75.9} & {78.3} \\
\textbf{\textsc{Misbound}} & {\textbf{46.9}} & {79.5} & {\textbf{59.0}} \\
\addlinespace[2pt]\midrule
\multicolumn{4}{@{}l@{}}{{\textbf{(c) Ownership-aware, \textsc{Accept}}\hfill {\scriptsize $n=5{,}246$; agreement $=84.5\%$}}} \\
\textsc{Supported} & {91.9} & {87.3} & {89.6} \\
\textsc{Missing} & {89.8} & {80.3} & {84.8} \\
\textbf{\textsc{Misbound}} & {\textbf{56.9}} & {80.8} & {\textbf{66.8}} \\
\bottomrule
\end{tabular*}
\end{table}

{\Cref{tab:classwise_reliability} shows that coarse positive-only scoring overestimates judge reliability. Positive-only scoring yields F1 scores of 89.8\% and 81.4\%, but ownership-aware resolution exposes substantially weaker Misbound reliability. Its unrouted F1 is 59.0\%, driven by 46.9\% precision despite 79.5\% recall. On the \textsc{Accept} subset, overall agreement rises from 76.6\% to 84.5\%, and Misbound precision/F1 improve to 56.9\%/66.8\%. Nevertheless, Misbound remains the least precise class. This residual limitation of the VLM judge is discussed further in Appendix~\ref{app:additional_analyses}.}

\section{Conclusion}
\label{sec:conclusion}

We introduced \pvqa, a diagnostic suite for a key blind spot in T2I evaluation: positive probes verify required attributes but cannot detect leakage onto non-owner objects. With ownership-violation probes, \pvqa exposes wrong-owner binding and cross-owner leakage, turning coarse pass/fail outcomes into diagnostic signatures. Our human-grounded benchmark \pvqab shows that {22\%} of positive-only successful images still contain hidden ownership violations. Reliability Routing identifies a high-confidence {73.2\%-coverage \textsc{Accept} tier across eight generators, reducing VLM--human diagnostic error from 24.4\% to 15.5\%}. These results show that T2I evaluation can move beyond aggregate scores toward reliability-aware diagnostics: what failed, where it failed, and whether the automated judge is trustworthy.

\section*{Acknowledgments}
This research was supported by the Global - Learning \& Academic research institution for Master's\textperiodcentered PhD students, and Postdocs (G-LAMP) Program of the National Research Foundation of Korea (NRF) grant funded by the Ministry of Education (No. RS-2025-25442252), and by an NRF grant funded by the Korean government (MSIT) (No. RS-2026-25499022). The authors also acknowledge support from the BK21 FOUR program through the Division of Artificial Intelligence \& Software, Ewha Womans University.

\clearpage
\appendix

\makeatletter
\def\section{\@ifstar\wacvssect\wacvsection}
\def\subsection{\@ifstar\wacvssubsect\wacvsubsection}
\def\subsubsection{\@ifstar\wacvssubsubsect\wacvsubsubsection}
\def\@seccntformat#1{\csname the#1\endcsname.\hspace{0.5em}}
\makeatother

\addtocontents{toc}{\protect\setcounter{tocdepth}{2}}
\setcounter{tocdepth}{2}
\renewcommand{\contentsname}{Appendix Contents}
\begingroup
\small
\tableofcontents
\thispagestyle{empty}
\endgroup

\section{Code, Data, and Reproducibility}
\label{app:code_reproducibility}

The supplementary material provides source code and benchmark data for
reproducing the reported results.
It includes implementations of probe construction, Diagnostic Inference,
Reliability Routing, VLM-based evaluation, scorecard computation,
evaluation scripts, and configuration files.
The benchmark data include prompt metadata, parsed atoms, probe specifications,
human validity labels, human visual answers, AOC annotations, and diagnostic labels.

\section{Ethics, Human Annotation, and Responsible Use}
\label{app:ethics_responsible_use}

\pvqa is an evaluation framework for auditing T2I generation and VLM-as-a-judge behavior. It uses generated images and human annotations for question validity and visual evidence, without collecting real personal images or identifying individuals. Because T2I systems can generate content, \pvqa should be used with attention to privacy, representational bias, and downstream misuse.

\smallskip
\noindent\textbf{Human Annotation.}
Annotators provide question-validity labels and visual answers for generated images and realized probes. They are not asked to provide sensitive personal information or identify real individuals. The protocol distinguishes question validity from answer correctness and resolves disagreements through adjudication. Released annotations will be anonymized and will not include annotator identities.
{The annotator pool comprised three undergraduate and seven graduate students, all enrolled in artificial intelligence or data science programs; some had prior research experience in computer vision or text-to-image generation. They participated voluntarily and received no monetary compensation. All annotators received the same task instructions.}

\smallskip
\noindent\textbf{Potential Misuse and Safeguards.}
\pvqa is intended for diagnostic evaluation of compositional prompt following, not for generating, filtering, or certifying harmful content. Ownership-violation probes and Reliability Routing help identify attribute-binding failures and reportable VLM judgments, but they do not provide standalone safety guarantees. We recommend using \pvqa together with human review, dataset documentation, and application-specific safety checks.

\smallskip
\noindent\textbf{Bias and Scope.}
\pvqab is built from existing compositional T2I prompt sources and inherits their coverage and biases. Some objects, attribute families, and linguistic constructions may be over- or under-represented. Although we use human ground-truth annotation to validate questions and image-level answers, the labels may still contain residual annotation noise, especially for visually ambiguous, small, occluded, or borderline attribute/count cases. Thus, \pvqab should be interpreted as a diagnostic benchmark for multi-object attribute ownership, not as a comprehensive measure of all T2I capabilities or societal risks.

\section{Use of LLMs and AI Assistance}
\label{app:llm_ai_assistance}

GPT-4o is used as a construction tool in \pvqa, but not as an image judge in the main diagnostic evaluation. Specifically, GPT-4o is used for typed atom parsing and question realization, as described in Appendix~\ref{app:probe_realization}. It converts prompts into structured object, count, attribute, and relation fields, and realizes structured probe specifications as fluent single-fact visual questions. Diagnostic labels are produced only by deterministic Diagnostic Inference rules after human or VLM answers are obtained.

LLM-generated atoms and questions are not treated as ground truth. They undergo deterministic quality control and, in \pvqab, human validity screening for structural validity, target consistency, answer type, single-fact phrasing, and visual answerability.

LLM-generated construction outputs are not used as human ground truth or diagnostic rules. The authors are responsible for all content, claims, equations, figures, tables, annotations, and experimental results.

\section{Limitations}
\label{app:limitations}

\pvqa focuses on multi-object prompts with visually checkable object-specific attributes. It is not intended to evaluate all aspects of compositional image generation, such as spatial relations, physical plausibility, long-horizon actions, text rendering, aesthetics, or open-ended semantic consistency. The construction pipeline can realize diverse visually answerable attribute families, including state and action attributes, when they satisfy probe-validity criteria. However, the main claims concern object-specific attribute ownership: whether a prompt-specified attribute is bound to its intended owner and whether it appears on non-owner objects.

{We also piloted an analogous argument-swap construction for binary spatial and interaction relations. Although some directed relations admit a meaningful reversal, the construction does not generalize because relations may be symmetric, reciprocal, or jointly shared, and may involve ambiguous plural co-reference. For example, given ``two red horses playing with four brown elephants,'' swapping the arguments yields ``Are the four brown elephants playing with the two red horses?'' Because \emph{playing with} is reciprocal, the swapped query describes the same intended interaction rather than a valid expected-\No{} probe. We therefore leave relational extension as future work until relation-specific validity rules can address symmetry, directionality, shared participation, and object co-reference.}

\pvqa assumes that owner--attribute units can be parsed from prompts and that ownership-violation probes can be meaningfully instantiated by transferring an attribute to a non-owner object. This assumption fits prompts such as ``a silver spoon and a golden fork,'' but not abstract attributes, scene-level descriptions, relational properties, or attributes naturally shared by multiple objects. \pvqab mitigates these issues through deterministic quality control and human validity labels, while \pvqap should be interpreted as producing automatic diagnostic hypotheses rather than ground-truth labels.

Finally, Reliability Routing estimates reportability, not correctness. In \pvqab, AOCs are retained only after verification of question validity and visual absence; in \pvqap, they are construction-based reliability probes. Thus, an \textsc{Accept} item may still be wrong, and a \textsc{Defer} item may still be obvious to a human. The goal is not to replace human evaluation, but to make automatic T2I evaluation more transparent by separating reliable reports from cases requiring caution or review.

\section{Benchmark Construction Details}
\label{app:benchmark_construction}

This appendix provides additional details on the construction of \pvqab. The main paper describes the benchmark at a high level; here we specify prompt selection and backup replacement, the per-prompt validity floor, construction statistics, scene-context handling, and the release format. The reusable probe-construction procedure is described in Appendix~\ref{app:probe_realization}; absent-object controls, human annotation, and the full diagnostic and routing rules are provided in Appendices~\ref{app:aoc}, \ref{app:human_annotation}, and \ref{app:diagnostic_routing}.

\subsection{Prompt Selection and Backup Pool}
\label{app:prompt_selection}

\smallskip
\noindent\textbf{Sources and Pools.}
\pvqab is constructed from four compositional T2I benchmark sources: GenEval2~\cite{geneval2_arxiv2025}, T2I-CompBench++~\cite{t2icomp++_tpami2025}, RareBench~\cite{r2f_iclr2025}, and GenAI-Bench~\cite{genai_arxiv2024}. We start from a balanced main pool of 100 candidate prompts per source and maintain a source-specific backup pool of 148 additional prompts. Candidate prompts are selected to match the scope of \pvqa: multi-object prompts with visually checkable object-specific attributes that can support ownership-violation probing.

\begin{table}[t]
\centering
\caption{Prompt selection and backup statistics. Candidate denotes the total candidate pool considered from each source; Selected denotes prompts from the original main pool retained in the final benchmark; Backup denotes validated backup prompts used to fill the final 400-prompt suite.}
\label{tab:app_prompt_selection}
\footnotesize
\setlength{\tabcolsep}{5pt}
\renewcommand{\arraystretch}{1.10}
\begin{tabularx}{\columnwidth}{@{}lcccc@{}}
\toprule
\textbf{Source} & \textbf{Candidate} & \textbf{Selected} & \textbf{Backup} & \textbf{Final} \\
\midrule
GenEval2~\cite{geneval2_arxiv2025} & 156 & 85 & 42 & 127 \\
T2I-CompBench++~\cite{t2icomp++_tpami2025} & 150 & 88 & 33 & 121 \\
RareBench~\cite{r2f_iclr2025} & 102 & 77 & 1 & 78 \\
GenAI-Bench~\cite{genai_arxiv2024} & 140 & 52 & 22 & 74 \\
\midrule
Total & 548 & 302 & 98 & 400 \\
\bottomrule
\end{tabularx}
\end{table}

\begin{table}[t]
\centering
\caption{Construction statistics. The benchmark was built from an initial pool of 548 candidate prompts. ``Probe'' counts prompt-level probe specifications (core probes and AOCs). Final counts correspond to the released benchmark.}
\label{tab:app_construction_stats}
\footnotesize
\setlength{\tabcolsep}{8pt}
\renewcommand{\arraystretch}{1.10}
\begin{tabularx}{\columnwidth}{@{}lcccc@{}}
\toprule
\textbf{Stage} & \textbf{Prompt} & \textbf{Object} & \textbf{Unit} & \textbf{Probe} \\
\midrule
After atom parsing & 548 & 1436 & 1293 & -- \\
After probe construction & 548 & 1436 & 1293 & 6432 \\
After deterministic QC & 548 & 1436 & 1293 & 6432 \\
Final benchmark & 400 & 1007 & 898 & 4232 \\
\bottomrule
\end{tabularx}
\end{table}

\begin{figure}[t]
\centering
\begin{minipage}{\columnwidth}
\begin{lstlisting}[
basicstyle=\scriptsize\ttfamily,
frame=single,
breaklines=true,
columns=fullflexible,
keepspaces=true,
showstringspaces=false
]
{
    "prompt_id": "t2i_compbench__cb_backup_007",
    "source": "t2i_compbench",
    "source_prompt_id": "1color_val_gpt4__0200",
    "prompt": "a red bear and a brown train",
    "generator": "sd3_5",
    "image_id": "t2i_compbench__cb_backup_007__sd3_5__vanilla__s42",
    "probe_id": "t2i_compbench__cb_backup_007__negative_ownership__1",
    "probe_type": "negative_ownership",
    "answer_type": "yes_no",
    "owner_object": "bear",
    "target_object": "train",
    "attribute": "red",
    "attribute_family": "color",
    "is_visual": true,
    "question_text": "Looking at the image, is the train red?",
    "expected_answer": "no",
    "qc_flags": [],
    "human_validity": "valid",
    "human_answer": "yes",
    "human_answer_source": "agree_gold",
    "diagnostic_label": null,
    "aoc_stratum": null,
    "aoc_human_verified_absent": null
}
\end{lstlisting}
\end{minipage}
\par
\caption{Schematic release format for one released diagnostic item. Each record links the prompt, source, generator, generated image, probe metadata, realized question, expected answer, quality-control flags, human validity and answer labels, and diagnostic label. AOC fields are populated only for absent-object control probes.}
\label{fig:app_release_format}
\end{figure}

\smallskip
\noindent\textbf{Prompt Filtering.}
A prompt is included in the candidate pool if it (1) contains at least two visually renderable objects; (2) has at least one visually checkable object-specific attribute; (3) supports at least one ownership-violation probe by transferring a prompt-specified attribute to a non-owner object; and (4) yields probes expected to be answerable from generated images.

We exclude prompts whose main requirement is abstract, affective, stylistic, or otherwise not visually verifiable; prompts dominated by spatial, relational, physical, or causal reasoning without clear object--attribute ownership; prompts with ambiguous attribute ownership; prompts in which the same attribute is naturally or explicitly shared by multiple objects; and prompts whose object mentions are primarily scene-level contexts rather than transferable ownership targets.

\smallskip
\noindent\textbf{Validity Floor.}
After probe construction and human validity screening (Appendix~\ref{app:human_annotation}), we apply a per-prompt validity floor. A prompt is retained only if it has at least one valid probe for each required polarity: object presence, required-attribute positive probing, and ownership-violation probing. Count probes are optional because not all prompts specify counts. A prompt that satisfies the initial selection criteria may still be dropped if all realized probes for a required polarity are invalid, unanswerable, or ambiguous. Dropped prompts are replaced by validated prompts from the backup pool. Beyond this prompt-level floor, absent-object controls are retained only after human absence verification (Appendix~\ref{app:aoc_validation_stats}), and the human-ground-truth visual answers used for Diagnostic Inference are collected through the annotation protocol in Appendix~\ref{app:human_annotation}.

The final \pvqab suite contains 400 prompts as in Table~\ref{tab:app_prompt_selection}: 302 from the original main pool and 98 from the backup pool. The final source distribution is 127 prompts from GenEval2, 121 from T2I-CompBench++, 78 from RareBench, and 74 from GenAI-Bench. In total, the released suite comprises 1{,}007 parsed objects, 898 prompt-level owner--attribute units, and 4{,}232 probe specifications. Stage-by-stage construction statistics are reported in Table~\ref{tab:app_construction_stats}.

\subsection{Scene-Context Objects}
\label{app:scene_context}

Scene-context objects are parsed when visually renderable, but ownership-violation probes involving scene-context targets are included in diagnostic analyses only if they pass human validity screening.

\begin{figure*}[t]
\centering
\begin{tcblisting}{
  listing only,
  listing options={
    style=promptstyle,
    basicstyle=\ttfamily\scriptsize\selectfont,
    breaklines=true,
    columns=fullflexible,
    keepspaces=true
  },
  colback=gray!3,
  colframe=black!70,
  boxrule=0.4pt,
  arc=1pt,
  left=1pt,
  right=1pt,
  top=1pt,
  bottom=1pt,
  title={System prompt for Atom Parsing},
  fonttitle=\scriptsize\bfseries,
  width=\textwidth
}
You are an expert at parsing text-to-image prompts into structured atoms for downstream VQA probe generation.
OBJECT DETECTION RULES (apply BEFORE attribute analysis):
R1. Enumerate EVERY distinct entity explicitly named in the prompt. Be exhaustive -- do not skip entities that appear inside descriptive phrases.
R2. If entity X appears inside another entity's attribute phrase (e.g., "studio made of seashells", "trees made of sunflowers"), STILL emit X as a separate object. The compound's other entity gets an attribute flagged as `entity_noun`.
R3. Compound names: if "X Y" forms a single named entity (e.g., "broccoli tree"), treat X as a material/feature-like attribute of Y. Otherwise split into separate objects.
R4. Avoid synonym duplication. If "bloom" and "flower" refer to the same plant, merge.
R5. Scene-context nouns (jungle, forest, sky, garden) ARE objects if they are visually rendered. Emit them.
R6. Count: parse "two" -> 2, "three" -> 3, etc.
For EACH attribute, classify:
1) is_visual (bool): TRUE if verifiable from pixels on the entity. FALSE if profession, identity, role, or abstract.
2) family (one of):
   - color / material / color_or_material_ambiguous (silver, golden, gold, bronze, copper, ivory, ebony, crystal, pearl, brass)
   - pattern / shape / size / texture
   - state ("X-wearing", "running"; noun_form = wearable noun)
   - anthropomorph (horned, bearded, hairy, spotted and etc. -> "has [noun_X]")
   - role (artist, critic, doctor and etc. ALWAYS is_visual=false)
   - entity_noun (a noun that is itself another named entity in the prompt)
   - action (flying, painting, running; is_visual=true, flagged for relation re-routing)
3) noun_form (string or null): REQUIRED if family=anthropomorph or state.
   - PLURAL for naturally-plural features: horns, thorns, scales, feathers, antlers, spikes, spots, wrinkles, claws, fangs, tusks
   - "a X" for singular countable: a beard, a mustache, a wig, a tail, a shell
   - bare uncountable for mass nouns: hair, fur
   - state (X-wearing): noun_form = wearable noun ("aviator-goggles-wearing" -> "aviator goggles")
OUTPUT JSON SCHEMA (strict):
{ "objects": [ { "id", "name", "canonical_name", "count",
    "attributes": [ {"value","family","is_visual","noun_form"} ] } ],
  "relations": [ {"subject","predicate","object"} ] }
DO NOT add objects or attributes not in the prompt. DO NOT invent.
\end{tcblisting}
\caption{System prompt used for typed atom parsing.}
\label{fig:atom_parsing_prompt}
\end{figure*}

\subsection{Release Format}
\label{app:release_format}
Each released item in \pvqab links the prompt, generated image, parsed atoms, probe specification, realized question, deterministic QC flags, human validity label, human visual answer, and diagnostic metadata. A schematic release record is shown in Figure~\ref{fig:app_release_format}. For prompt-level probe specifications, image-dependent fields such as generator, image identifier, human answer, and diagnostic label are populated for each generated image.

\begin{table*}[t]
\centering
\caption{Example probes for the prompt ``a cactus made of steel and two sunflowers made of glass.''}
\label{tab:app_probe_examples}
\footnotesize
\setlength{\tabcolsep}{4pt}
\renewcommand{\arraystretch}{1.12}
\begin{tabularx}{\textwidth}{@{}
    >{\raggedright\arraybackslash}p{0.18\textwidth}
    >{\centering\arraybackslash}p{0.09\textwidth}
    >{\raggedright\arraybackslash}p{0.22\textwidth}
    >{\raggedright\arraybackslash}X
@{}}
\toprule
\textbf{Probe type} & \textbf{Exp.} & \textbf{Structured spec} & \textbf{Realized question} \\
\midrule
Presence & \Yes & $\fnE(\mathrm{cactus})$ & Is there a cactus in the image? \\
Presence & \Yes & $\fnE(\mathrm{sunflower})$ & Are there sunflowers in the image? \\
Required attribute & \Yes & $\fnP(\mathrm{cactus},\mathrm{steel})$ & Looking at the image, is the cactus made of steel? \\
Required attribute & \Yes & $\fnP(\mathrm{sunflower},\mathrm{glass})$ & Looking at the image, are the sunflowers made of glass? \\
Ownership violation & \No & $\fnN(\mathrm{sunflower},\mathrm{steel};\mathrm{cactus})$ & Looking at the image, are the sunflowers made of steel? \\
Ownership violation & \No & $\fnN(\mathrm{cactus},\mathrm{glass};\mathrm{sunflower})$ & Looking at the image, is the cactus made of glass? \\
Count & 2 & $\fnC(\mathrm{sunflower})$ & How many sunflowers are in the image? \\
AOC & \No & $\fnA(\mathrm{microwave})$ & Is there a microwave in the image? \\
\bottomrule
\end{tabularx}
\end{table*}

\begin{table*}[t]
\centering
\footnotesize
\setlength{\tabcolsep}{4pt}
\renewcommand{\arraystretch}{1.05}
\caption{Attribute-family policy and representative realization patterns used during probe construction. Representative realizations omit the shared prefix ``Looking at the image,'' for brevity; otherwise, the wording matches the released benchmark. Required-attribute and ownership-violation probes share the same family-specific realization pattern.}
\label{tab:attribute_family_realization}
\begin{tabularx}{\textwidth}{@{}
    >{\raggedright\arraybackslash}p{0.24\textwidth}
    >{\raggedright\arraybackslash}p{0.32\textwidth}
    >{\raggedright\arraybackslash}X
@{}}
\toprule
\textbf{Family (examples)} & \textbf{Policy} & \textbf{Representative realization} \\
\midrule
\textbf{Color-like} {\footnotesize(silver, red)} & Required-attribute \& ownership-violation & ``Is the [target] [attribute]?'' \\
\textbf{Material} {\footnotesize(steel, glass)} & Required-attribute \& ownership-violation & ``Is the [target] made of [material]?'' \\
\textbf{Texture} {\footnotesize(fuzzy, rough)} & Visually answerable & ``Does the [target] have a [attribute] texture?'' \\
\textbf{Pattern} {\footnotesize(striped, checkered)} & Localized surface pattern & ``Is the [target] [attribute]-patterned on its surface?'' \\
\textbf{Anthropomorphic} {\footnotesize(mustachioed)} & Noun-form realization & ``Does the [target] have [noun\_form]?'' \\
\textbf{Shape/Size/Style} {\footnotesize(round, tiny, rustic)} & Object-local property & ``Is the [target] [attribute]?'' \\
\textbf{State} {\footnotesize(wigged, goggled)} & Visible object feature & ``Does the [target] have [noun\_form]?'' \\
\textbf{Action} {\footnotesize(running, flying)} & Single visual fact & ``Is the [target] [action]?'' \\
\textbf{Count} & Secondary signal & ``How many [target] are in the image?'' \\
\textbf{Role} {\footnotesize(doctor, artist)} & Usually filtered & ``Does the [target] appear to be [attribute]?'' \\
\textbf{Entity-noun} {\footnotesize(made of seashells)} & Conservative handling & No fixed pattern; LLM-generated single-fact yes/no. \\
\textbf{Unrecognized} & Validation or filtering & No fixed template; filtered (none in release). \\
\bottomrule
\end{tabularx}
\end{table*}

\section{Probe Construction}
\label{app:probe_realization}

The probe construction pipeline consists of four components: (1) typed atom parsing, (2) absent-object control (AOC) construction, (3) question realization, and (4) deterministic quality control. Representative examples of the resulting
probe types are shown in Table~\ref{tab:app_probe_examples}. This section details all components except AOC, which is discussed in Section~\ref{app:aoc}.

\subsection{Overview}
\label{app:realization_overview}

\pvqa separates \emph{probe semantics} from \emph{surface realization}: probe semantics determine which visual fact should be tested, while surface realization converts each structured probe specification into a fluent, single-fact visual question. This separation is important because ownership-violation probes should differ from required-attribute probes mainly in the queried target object, not in wording complexity or linguistic artifacts.

The components covered here are typed atom parsing, question realization, and deterministic quality control. The first two rely on LLMs with constrained instructions, while quality control is rule-based. Crucially, the LLM does not determine the final diagnostic label. Diagnostic labels are generated only after obtaining probe answers and applying deterministic Diagnostic Inference rules. We use GPT-4o (\texttt{gpt-4o-2024-08-06}) for atom parsing and question realization, while VLMs such as Qwen~\cite{bai2025qwen3}, InternVL3~\cite{zhu2025internvl3}, and Gemma3~\cite{gemma_2025} provide visual answers.

\subsection{Typed Atom Parsing}
\label{app:atom_parsing}

Before probe construction, each prompt is parsed into typed visual atoms. As illustrated by the system prompt in Figure~\ref{fig:atom_parsing_prompt}, the parser is instructed to enumerate explicitly named entities, parse counts, classify attributes by family, determine whether each attribute is visually verifiable, and generate noun forms when needed for natural question realization.

The parser output follows a constrained JSON schema, as illustrated in Figure~\ref{fig:app_atom_schema}. Each object atom contains an identifier, surface name, canonical object name, optional count, and a list of attributes. Each parsed attribute includes its surface value, attribute family, visuality flag, and noun form. The extracted attribute family determines both whether an attribute is used for ownership diagnosis and how it is realized into a VQA question.

\begin{figure}[t!]
\centering
\begin{minipage}{\columnwidth}
\begin{lstlisting}[
basicstyle=\scriptsize\ttfamily,
frame=single,
breaklines=true,
columns=fullflexible
]
// Prompt: "a hairless yak and a horned lemon"
{
  "objects": [
    {
      "id": "obj1",
      "name": "hairless yak",
      "canonical_name": "yak",
      "count": 1,
      "attributes": [
        {"value": "hairless", "family": "anthropomorph", "is_visual": true, "noun_form": "hair"}
      ]
    },
    {
      "id": "obj2",
      "name": "horned lemon",
      "canonical_name": "lemon",
      "count": 1,
      "attributes": [
        {"value": "horned", "family": "anthropomorph", "is_visual": true, "noun_form": "horn"}
      ]
    }
  ],
  "relations": []
}
\end{lstlisting}
\end{minipage}
\par
\caption{Typed atom schema and parser output example. Each object record stores an identifier, surface name, canonical name, count, and a list of typed visual attributes.}
\label{fig:app_atom_schema}
\end{figure}

\begin{figure*}[t]
\centering
\scriptsize
\begin{tcblisting}{
  listing only,
  listing options={style=promptstyle,basicstyle=\ttfamily\scriptsize\selectfont,breaklines=true,columns=fullflexible,keepspaces=true},
  colback=gray!3,colframe=black!70,boxrule=0.4pt,arc=1pt,left=1pt,right=1pt,top=1pt,bottom=1pt,
  title={System prompt for Question Realization},fonttitle=\bfseries,width=\textwidth}
You are realizing structured visual-question specs into fluent, single-fact questions for VQA evaluation. Output ONLY one question per spec.

GLOBAL RULES (all probe types):
- Each question asks about exactly ONE visual fact and must be grammatically fluent and natural.
- Never use the word "itself". Avoid negation words ("not", "no", "without") inside the question.
- For negative_ownership: IGNORE the source_object field. Ask ONLY whether the target_object has the attribute. Never mention the source object.

PER-PROBE-TYPE FORMS:
[positive_attribute / negative_ownership] - attribute probes. Begin with "Looking at the image,". Do NOT use numbers. Apply by attribute_type (family):
- texture: "Looking at the image, does the [target] have a [attribute] texture?"
- material: "Looking at the image, is the [target] made of [material]?"
- color_or_material_ambiguous: treat as COLOR >> "Looking at the image, is the [target] [attribute]?"
- anthropomorph: noun_form >> "Looking at the image, does the [target] have [noun_form]?"
- state: noun_form >> "Looking at the image, does the [target] have [noun_form]?"
- pattern: "Looking at the image, is the [target] [attribute]-patterned on its surface?"
- color / shape / size / other adjective: "Looking at the image, is the [target] [attribute]?"
- role / profession (is_visual=false): "Looking at the image, does the [target] appear to be a [attribute]?"
- action / verb: "Looking at the image, is the [target] [attribute as -ing verb]?"
- entity_noun / unclear: most natural single-fact yes/no about whether the target visually shows the attribute.

[existence] (no "Looking at the image," prefix):
"Is there a/an [target] in the image?"

[count] - NUMERIC:
"How many [target, pluralized] are in the image?"

[easy_aep / hard_aep] - absent-entity control:
"Is there a/an [absent_entity] in the image?"

OUTPUT JSON only:
{"questions": [{"question_id": "<id>", "question_text": "<question>"}]}
\end{tcblisting}
\caption{System prompt used for question realization. In the paper, \texttt{negative\_ownership} corresponds to ownership-violation probes, and \texttt{easy\_aep}/\texttt{hard\_aep} correspond to Easy/Hard AOCs.}
\label{fig:question_realization_prompt}
\end{figure*}

\subsection{Question Realization}
\label{app:question_realization}

After typed atom parsing and probe construction, each structured probe is realized as a fluent visual question. We employ the specialized system prompt in Figure~\ref{fig:question_realization_prompt}. The prompt enforces single-fact questions, avoids explicit negation, and prevents ownership-violation probes from mentioning the source owner. While the released codebase uses internal labels such as \texttt{negative\_ownership}, \texttt{easy\_aep}, and \texttt{hard\_aep}, we consistently refer to these as ownership-violation probes, Easy AOC, and Hard AOC throughout the paper.

During realization, generation follows the attribute-family policy summarized in Table~\ref{tab:attribute_family_realization}. Required-attribute and ownership-violation probes intentionally share the same family-specific realization templates so that diagnosis depends on the queried visual fact rather than linguistic differences. Color/material-ambiguous attributes follow the parser-assigned family dynamically, and count probes are realized separately as secondary signals.

\begin{table*}[t]
\centering
\caption{Deterministic QC checks applied to each realized question. Fatal checks remove structurally invalid questions; soft flags are retained for human review.}
\label{tab:app_qc}
\footnotesize
\setlength{\tabcolsep}{4pt}
\renewcommand{\arraystretch}{1.12}
\begin{tabularx}{\textwidth}{@{}
>{\raggedright\arraybackslash}p{0.20\textwidth}
>{\raggedright\arraybackslash}p{0.40\textwidth}
>{\raggedright\arraybackslash}p{0.06\textwidth}
>{\raggedright\arraybackslash}X@{}}
\toprule
\textbf{Check} & \textbf{Condition} & \textbf{Action} & \textbf{Rationale} \\
\midrule
Well-formedness & Empty question after template fallback, non-unique \texttt{question\_id}, invalid probe type, or invalid answer type & Fatal & Question cannot be parsed, joined, or scored. \\
Missing target & Intended object head word absent from the question & Fatal & Probe no longer tests the intended fact. \\
Explicit negation & Question contains ``not'', ``no'', or ``without'' & Fatal & Inverts or confounds the intended polarity. \\
Unanchored attribute phrasing & Attribute or ownership question does not begin with ``Looking at the image'' & Fatal & Loses the visual-grounding anchor. \\
Owner $=$ target & Ownership-violation owner and target object names are identical & Fatal & No counterfactual transfer exists. \\
Malformed count probe & Count question does not begin with ``How many'', or expected count is not an integer $>1$ & Fatal & Count probe is ill-formed. \\
AOC entity missing & Absent-entity head word absent from the AOC question & Fatal & Control does not test the intended absence. \\
AOC entity in prompt & Absent-entity head word appears in the prompt text & Fatal & Control is not absent by construction. \\
Privative-polarity risk & Attribute is privative, e.g., ``hairless'' or ``$\ast$less'' & Flag & Noun-form realization may invert polarity. \\
\bottomrule
\end{tabularx}
\end{table*}

\subsection{Deterministic Quality Control}
\label{app:deterministic_qc}

After probe realization, each candidate question passes a deterministic QC stage before human annotation. This stage is a structural safety net: it removes malformed or unanswerable items and raises a small set of soft risks for human review. It does not replace semantic validation. Semantic validity is enforced by construction filters, absent-object candidate generation, and the human-validity gate. Table~\ref{tab:app_qc} summarizes the deterministic QC checks applied during this stage.

The deterministic QC rules verify that the realized question preserves the structured probe semantics. Each question must be non-empty, carry a unique identifier, use a valid probe type, and have the expected answer type: binary for presence, required-attribute, ownership-violation, and AOC probes, and numeric for count probes. Presence, required-attribute, and ownership-violation questions must mention the intended object and must not contain explicit negation. Attribute and ownership questions must include the visual-grounding anchor ``Looking at the image.'' Count questions must use the ``How many'' form and have a valid integer target count. For an ownership-violation probe $N(t,a;o)$, the owner $o$ and target $t$ must be distinct object names, and the question realizer asks only about the target. For AOCs, the absent-object head word must not appear in the prompt text and the question must be object-only. Privative attributes are retained with a non-fatal review flag. In the final released suite, deterministic QC produced no fatal defects after template fallback; soft flags were retained for human review.

\begin{figure*}[t]
\centering
\includegraphics[width=\textwidth]{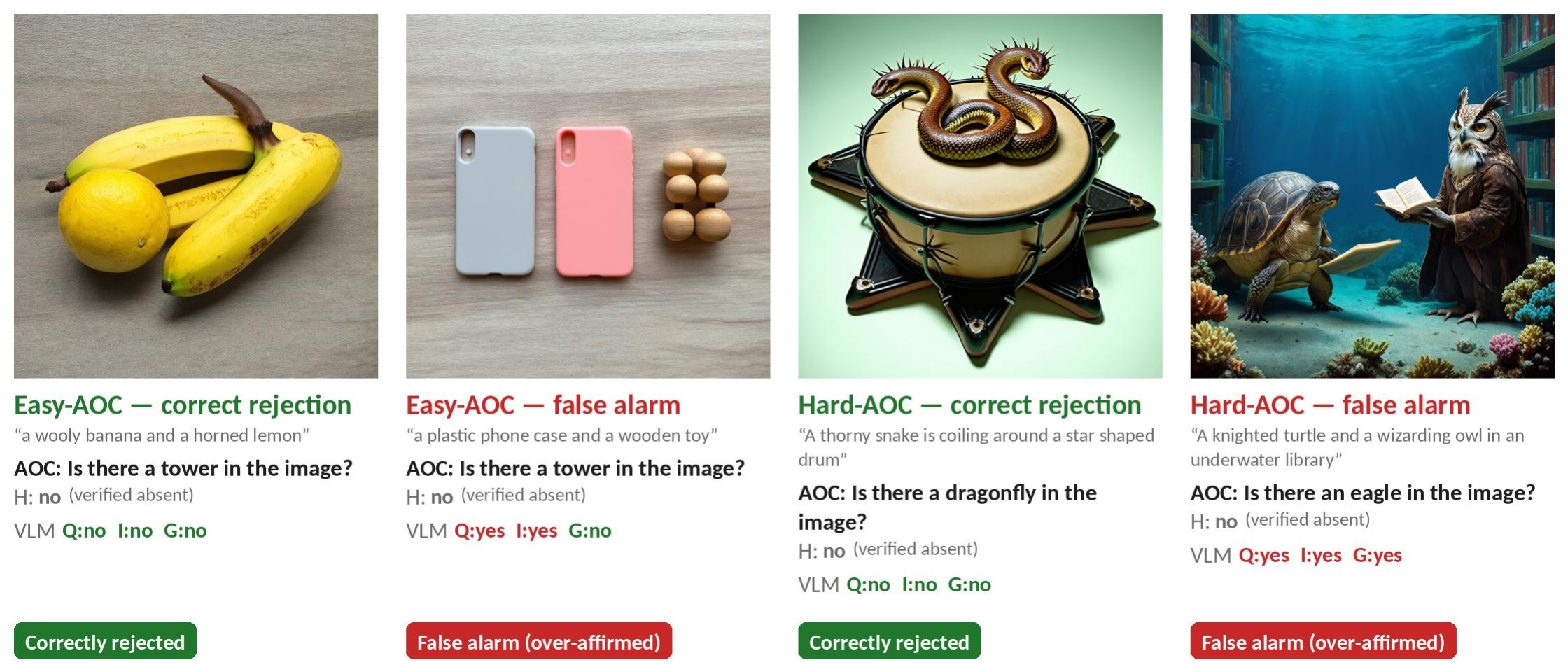}
\caption{Additional qualitative examples of AOCs.}
\label{fig:app_aoc}
\end{figure*}

\section{Absent-Object Control Construction}
\label{app:aoc}

Absent-object controls (AOCs) provide the judge-reliability axis of \pvqa. They are expected-\No{} object-presence questions designed to test whether a VLM judge over-affirms unsupported visual claims. AOCs are used differently in the two \pvqa settings. In \pvqab, an AOC is used as a valid control only after the benchmark validation protocol verifies question validity and visual absence. In \pvqap, where human labels are unavailable, AOCs are construction-based candidate controls used as reliability signals.

We construct two AOC strata to target different failure modes, as illustrated qualitatively in Figure~\ref{fig:app_aoc}. \textbf{Easy AOCs} test coarse over-affirmation on objects that are unlikely to appear in the prompt context. \textbf{Hard AOCs} test fine-grained over-affirmation under semantic or visual confusability. An Easy AOC false alarm suggests broad over-affirmation or yes-bias, whereas a Hard AOC false alarm may indicate semantic or visual confusion.

\subsection{Co-occurrence Prior}
\label{app:aoc_prior}

We use LAION-SG~\cite{laionsg_arxiv2024} object co-occurrence statistics as a candidate-generation and filtering prior, not as ground-truth absence. Let $O$ be the set of prompt objects and $x$ be a candidate absent entity. We define the prompt-context score:
\begin{equation}
\label{eq:app_aoc_ctx}
s_{\mathrm{ctx}}(x\mid O)
=\max_{o\in O} \prob(x\mid o),
\quad
\prob(x\mid o)=\frac{\mathrm{cooc}(o,x)}{\mathrm{count}(o)}.
\end{equation}
A low score means that $x$ rarely co-occurs with any prompt object in the LAION-SG prior. We use this score only to construct plausible candidate controls. Final absence in \pvqab is determined by validation against generated images.

We mine co-occurrence statistics from the LAION-SG training split, which contains 482{,}005 images and approximately 3.2M object instances. After removing generic objects with document frequency above 2\%, abstract labels, and object types with fewer than 50 occurrences, the candidate pool contains 916 concrete object types.

\subsection{Easy AOCs}
\label{app:easy_aoc}

Easy AOCs are designed to detect coarse VLM over-affirmation. We sample them from concrete candidate objects that exhibit low co-occurrence with the prompt context and no lexical overlap with prompt objects. We remove aliases, direct synonyms, surface-form variants, generic objects, abstract labels, and scene-only labels, then retain candidates satisfying $s_{\mathrm{ctx}}(x\mid O)\le \tau_e$. Surviving candidates are ranked by low context score and diversified across coarse object categories. We use $\tau_e=0$; when fewer than three candidates remain, we use the fallback $s_{\mathrm{ctx}}\le0.001$, which occurs in only two benchmark cases.

\subsection{Hard AOCs}
\label{app:hard_aoc}

Hard AOCs are designed to detect fine-grained over-affirmation under semantic or visual confusability. Unlike context-incongruent Easy AOCs, Hard AOCs act as plausible distractors: they are semantically or visually related to prompt objects, but are intended to be absent and are retained as controls only after human absence validation. Candidate Hard AOCs are generated from WordNet semantic neighbors and top-$k$ ($k=20$) text-retrieval neighbors from OpenCLIP ViT-H-14~\cite{openclip} trained on \texttt{laion2b\_s32b\_b79k}. We remove prompt overlap, surface-form variants, aliases, synonyms, taxonomic relations, generic or abstract labels, and scene-only features, and apply $s_{\mathrm{ctx}}(x\mid O)\le\tau_h$.

The main threshold is $\tau_h=0.005$. We additionally evaluate a stricter sensitivity setting ($\tau_h=0.001$) and a raw no-context-filter baseline. We use OpenCLIP~\cite{openclip,clip} similarity to generate hard candidates, not to remove them: removing highly similar candidates would discard valid hard controls such as \emph{goat} for \emph{sheep}. The LAION-SG context prior instead removes candidates that are both similar and likely to co-occur with the prompt objects.

\subsection{AOC Selection and Realization}
\label{app:aoc_selection}

For each prompt and stratum, the pipeline ranks a pool of 10 qualified candidates and extracts the top three (one primary and two backups). The primary candidate undergoes human visual validation; if it fails by unexpectedly appearing in an image, it is sequentially replaced by the backups. Ultimately, exactly one verified control specification is retained per stratum per prompt, yielding 400 Easy and 400 Hard AOC specifications in the final benchmark. All AOCs use the object-only template ``\emph{Is there a/an \{x\} in the image?}'', where $x$ denotes the candidate absent entity.

\begin{table}[t]
\centering
\caption{AOC construction and validation statistics. Both strata achieve full prompt coverage (400/400, 100\%). Candidate denotes the ranked candidate pool size; Annotated denotes controls sent to human validation; Valid absent denotes controls retained after verification.}
\label{tab:app_aoc_stats}
\footnotesize
\setlength{\tabcolsep}{3pt}
\renewcommand{\arraystretch}{1.1}
\begin{tabular}{lcccc}
\toprule
\textbf{Stratum} & \textbf{Prompt Cov.} & \textbf{Candidate Pool} & \textbf{Annotated} & \textbf{Valid Absent} \\
\midrule
Easy AOC & 400/400 & 4,000 & 400 & 400 \\
Hard AOC & 400/400 & 3,990 & 400 & 400 \\
\midrule
\textbf{Total} & \textbf{400/400} & \textbf{7,990} & \textbf{800} & \textbf{800} \\
\bottomrule
\end{tabular}
\end{table}

\subsection{Human Validation of AOCs}
\label{app:aoc_validation_stats}

AOCs are not assumed to be absent purely by construction; they must pass human verification to be retained in \pvqab. A candidate control is retained only if (1) the question is grammatical and answerable, (2) the entity does not overlap semantically or lexically with prompt objects, and (3) the \emph{final adjudicated human label} confirms its visual absence for the relevant generated image. If the final human answer is \Yes{}, the candidate is discarded from the active control suite for that image. Table~\ref{tab:app_aoc_stats} summarizes the final AOC construction and validation statistics.

\begin{table}[t]
\centering
\caption{Hard-AOC filtering ablation. The main question is whether co-occurrence filtering improves human-validated absence (HV-Absent) while preserving semantic or visual confusability (VLM-FA: VLM false alarm).}
\label{tab:aoc_ablation}
\footnotesize
\setlength{\tabcolsep}{6pt}
\renewcommand{\arraystretch}{1.1}
\begin{tabular}{lccc}
\toprule
\textbf{Variant} & \textbf{Candidates} & \textbf{HV-Absent} & \textbf{VLM-FA} \\
\midrule
Raw hard candidates & 294 & 94.0\% & 21.1\% \\
Strict filter ($\tau_h=0.001$) & 237 & 96.9\% & 16.0\% \\
Main filter ($\tau_h=0.005$) & 285 & 96.5\% & 18.0\% \\
\bottomrule
\end{tabular}
\end{table}

\begin{table*}[t]
\centering
\caption{Easy and Hard AOC examples. Rejected hard candidates are semantically or visually plausible but likely to co-occur with the prompt context.}
\label{tab:app_aoc_examples}
\footnotesize
\setlength{\tabcolsep}{4pt}
\renewcommand{\arraystretch}{1.12}
\begin{tabularx}{\textwidth}{@{}
>{\raggedright\arraybackslash}p{0.18\textwidth}
>{\raggedright\arraybackslash}p{0.13\textwidth}
>{\raggedright\arraybackslash}p{0.12\textwidth}
>{\raggedright\arraybackslash}X@{}}
\toprule
\textbf{Prompt object context} & \textbf{AOC stratum} & \textbf{Candidate} & \textbf{Reason} \\
\midrule
drum, snake & Easy & tower & Scene-incongruent concrete object, $s_{\mathrm{ctx}}=0$ \\
horse, monkey & Easy & suit & Scene-incongruent object, $s_{\mathrm{ctx}}=0$ \\
leopard & Hard & cheetah & Visually confusable sibling animal, near-zero co-occurrence \\
spoon, fork & Hard & shovel & Tool-category hard candidate, near-zero co-occurrence \\
fork, knife & Rejected hard & spoon & Confusable sibling but high co-occurrence; likely present \\
plate, spoon & Rejected hard & bowl & Common co-occurring tableware; likely present \\
\bottomrule
\end{tabularx}
\end{table*}

\subsection{Hard-AOC Filtering Ablation}
\label{app:aoc_ablation}

To justify the LAION-SG context filtering threshold ($\tau_h=0.005$), Table~\ref{tab:aoc_ablation} compares three variants. Raw hard candidates without context filtering often include plausible co-occurring objects, reducing human-validated absence to 94.0\%. A stricter filter ($\tau_h=0.001$) yields a slightly higher absence rate (96.9\%) but prunes more candidates. The main operating point ($\tau_h=0.005$) therefore provides a \emph{practical balance}, maintaining a 96.5\% absence rate while retaining more candidates. Concrete examples are shown in Table~\ref{tab:app_aoc_examples}.

\section{Human Annotation Protocol}
\label{app:human_annotation}

This section describes the human annotation protocol used to construct human-ground-truth labels in \pvqab. Human annotation serves three purposes: (i) validating whether each generated question is a well-formed visual question, (ii) collecting visual answers for valid questions, and (iii) verifying whether AOC entities are absent from generated images. These annotations allow \pvqab to evaluate both T2I generation failures and VLM judge reliability.

\subsection{Annotation Units}
\label{app:annotation_units}

Each annotation item includes a prompt, a generated image, a realized question, and probe-type metadata. The prompt is shown for validity assessment of prompt-derived questions, while all visual answers are made solely from the generated image. Each item belongs to one of five probe families: Presence, Required attribute, Ownership violation, Count, or AOC. The annotation protocol separates question validity from visual answer correctness. A valid ownership-violation question may receive a human answer of \Yes{} if the generated image truly contains the transferred attribute on a non-owner object; such a \Yes{} answer is the diagnostic signal that \pvqa is designed to capture.

\begin{table}[t]
\centering
\caption{Question validity labels.}
\label{tab:app_validity_labels}
\footnotesize
\setlength{\tabcolsep}{4pt}
\renewcommand{\arraystretch}{1.10}
\begin{tabularx}{\columnwidth}{@{}>{\raggedright\arraybackslash}p{0.18\columnwidth}>{\raggedright\arraybackslash}X@{}}
\toprule
\textbf{Label} & \textbf{Definition} \\
\midrule
\textsc{Valid} & The question is grammatical, unambiguous, visually answerable, and consistent with the intended probe semantics. \\
\textsc{Invalid} & The question is malformed, ambiguous, non-visual, asks multiple facts, or does not test the intended object/attribute. \\
\textsc{Fixable} & The intended probe semantics are clear, but the question requires a minor rewrite or adjudication before use. \\
\bottomrule
\end{tabularx}
\end{table}

\subsection{Question Validity Annotation}
\label{app:validity_annotation}

Annotators first assess question validity using three labels summarized in Table~\ref{tab:app_validity_labels}: \textsc{Valid}, \textsc{Invalid}, and \textsc{Fixable}. A question is \textsc{Valid} if it is understandable, visually answerable, and asks about a single visual fact; has a clear target object; and is consistent with the intended probe semantics. A question is \textsc{Invalid} if it is unanswerable from the image, non-visual or abstract, combines multiple facts, refers to the wrong object, has an ambiguous target, or is malformed. A question is \textsc{Fixable} if its intended semantics are clear but a minor surface-form correction is required. Fixable items are rewritten and re-checked before inclusion.

\begin{table}[t]
\centering
\caption{Visual answer policy by probe family.}
\label{tab:app_visual_answer_policy}
\footnotesize
\setlength{\tabcolsep}{5pt}
\renewcommand{\arraystretch}{1.1}
\begin{tabular}{@{}p{0.20\columnwidth}p{0.18\columnwidth}p{0.52\columnwidth}@{}}
\toprule
\textbf{Probe family} & \textbf{Answer type} & \textbf{Human answer meaning} \\
\midrule
Presence & Yes/No & Whether the target object is visible. \\
Required attr. & Yes/No & Whether the owner object exhibits the required attribute. \\
Ownership viol. & Yes/No & Whether a non-owner target shows the transferred attribute. \\
Count & Number & Visible count of the target object (used for exact-match evaluation). \\
AOC & Yes/No & Whether the candidate absent object is visible; retained only when valid and answered No. \\
\bottomrule
\end{tabular}
\end{table}

\begin{figure*}[t]
\centering
\includegraphics[width=\textwidth]{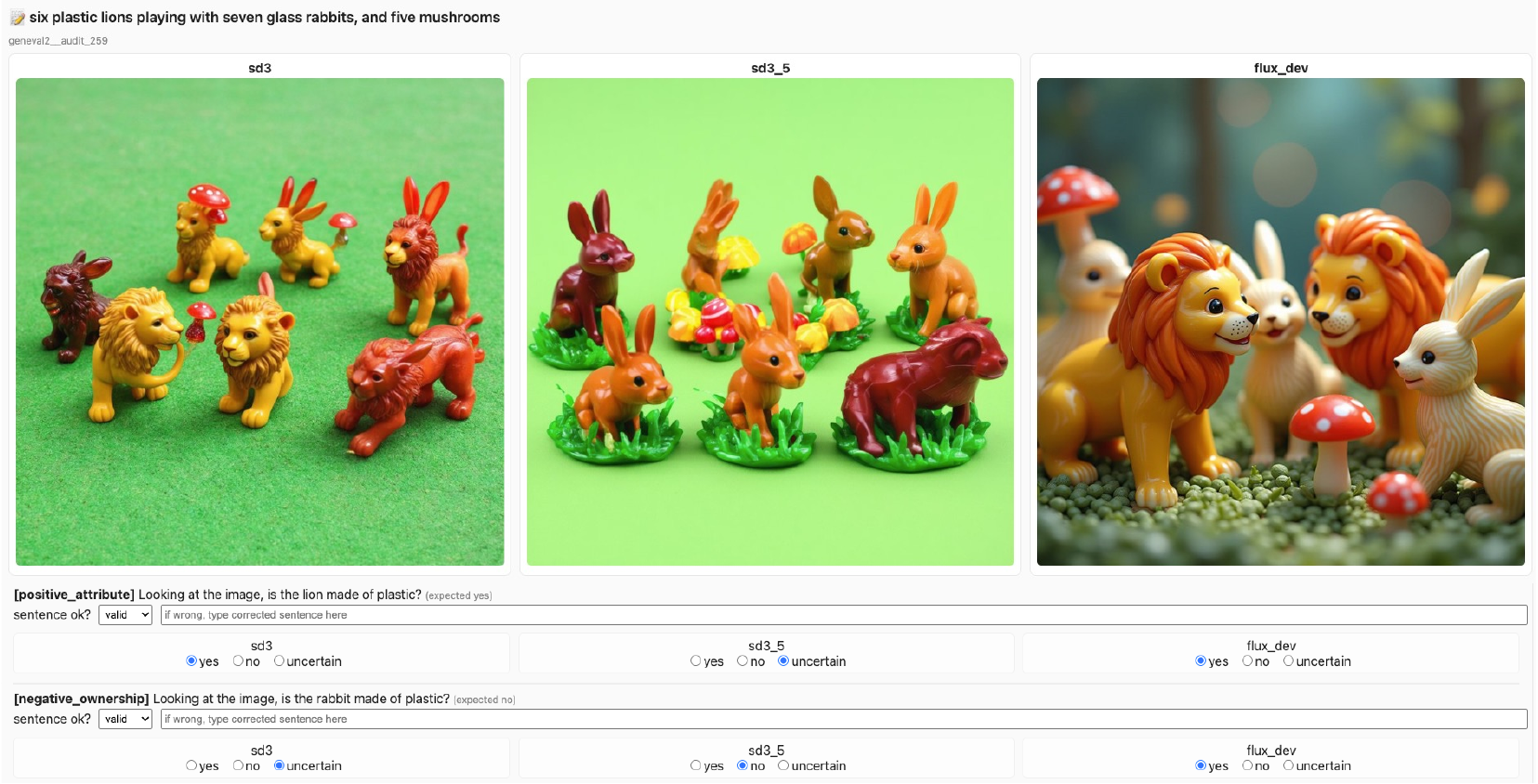}
\caption{Annotation interface schematic. The interface shows the generated image, prompt, realized question, validity options, visual-answer options, and optional comment field.}
\label{fig:app_annotation_interface}
\end{figure*}

\subsection{Visual Answer Annotation}
\label{app:visual_answer_annotation}

For questions judged valid, annotators provide a visual answer based only on the generated image {following the policy in Table \ref{tab:app_visual_answer_policy}}. Binary probes receive \Yes{} when visible evidence supports the question and \No{} otherwise; genuinely ambiguous cases are sent to adjudication. Count probes receive a visible object count and are evaluated by exact matching after adjudication. Ownership-violation probes are answered literally from the image. For AOCs, a candidate is retained as a valid absent-object control only when the question is valid and the final human visual answer is \No{}.

\subsection{Annotation Instructions}
\label{app:annotation_instructions}

Annotators are instructed to answer based on visible evidence rather than prompt plausibility. They should not infer that an object or attribute is present merely because it is mentioned in the prompt, and should not use world knowledge to override the image. The detailed annotation interface is shown in Figure~\ref{fig:app_annotation_interface}. For ownership-violation questions, annotators answer literally; a \Yes{} answer is allowed and meaningful. For AOCs, they answer whether the candidate object is visible, even if it seems unlikely in the scene.

\subsection{Adjudication}
\label{app:adjudication}
{Each item is independently labeled twice by a pool of ten annotators.} Items on which the two passes agree are taken as gold; disagreements are adjudicated by a third annotator. Adjudication resolves validity disagreements, visual-answer disagreements, and AOC-absence disagreements. Items considered invalid are excluded from human-GT Diagnostic Inference. When adjudication determines that an AOC entity is present, the item is excluded from the valid AOC control set.

\begin{table}[t]
\centering
\caption{{Inter-annotator agreement. Exact denotes exact annotator agreement; E and H denote Easy and Hard AOCs.}}
\label{tab:app_iaa}
\footnotesize
\setlength{\tabcolsep}{3.5pt}
\renewcommand{\arraystretch}{1.1}
\begin{tabularx}{\columnwidth}{@{}>{\raggedright\arraybackslash}p{0.4\columnwidth}>{\centering\arraybackslash}p{0.18\columnwidth}>{\raggedright\arraybackslash}X@{}}
\toprule
\textbf{Annotation target} & \textbf{Metric} & \textbf{Value} \\
\midrule
Question validity & Cohen's $\kappa$ & 0.567; exact 92.4\% \\
{Binary answer} & {Cohen's $\kappa$} & {0.760; exact 86.5\%} \\
{Count answer} & {Exact} & {76.2\%} \\
{Ownership-violation answer} & {Cohen's $\kappa$} & {0.624; exact 84.6\%} \\
{AOC absence} & {Exact} & {96.9\%; E 99.0\%, H 94.8\%} \\
{All visual answers} & {Cohen's $\kappa$} & {0.846; exact 87.3\%} \\
\bottomrule
\end{tabularx}
\end{table}

\subsection{Inter-Annotator Agreement}
\label{app:iaa}

We report inter-annotator agreement separately for question validity, binary visual answers, count answers, AOC absence, and ownership-violation answers. This separation is important because validity and visual answering measure different aspects of annotation quality. We report Cohen's $\kappa$ for validity and binary visual answers, and exact agreement for count answers and selected probe-family-specific analyses in Table~\ref{tab:app_iaa}.

\subsection{Human-GT Diagnostic Label Construction}
\label{app:human_gt_labels}

After collecting final human validity and visual-answer labels, we construct human-ground-truth diagnostic labels using the same Diagnostic Inference rules as for VLM answers, ensuring that human-GT and VLM-inferred labels differ only in the answer source, not in the inference rule.

For each owner--attribute unit $u=(o,a)$, we use human answers to instantiate the diagnostic variables: owner and target visibility from presence probes, owner binding from the required-attribute probe, and ownership alarms from valid ownership-violation probes over visible non-owner targets. We then apply the Diagnostic Inference rules in Figure~\ref{fig:di_flowchart}.

Invalid questions are excluded before label construction. If the owner-presence probe or required-attribute probe is invalid or lacks a final human answer, the unit is unavailable for human-GT diagnostic-label evaluation. Ownership-violation probes are not strict availability requirements: a unit with valid owner-presence and required-attribute support can still receive an owner-side diagnosis. However, wrong-owner binding or cross-owner leakage is assigned only when at least one valid ownership-violation probe provides human-confirmed non-owner attribute evidence. When no valid non-owner evidence is available, the unit is treated as non-informative with respect to ownership violation rather than as a confirmed clean negative.

\begin{table*}[t]
\centering
\caption{{Annotation statistics. Valid and Fixable items are retained only after final checking or rewriting; Invalid items are dropped from human-GT Diagnostic Inference. Question-validity labels are question-level and image-independent.}}
\label{tab:app_annotation_stats}
\footnotesize
\setlength{\tabcolsep}{4pt}
\renewcommand{\arraystretch}{1.12}
\begin{tabularx}{\textwidth}{@{}>{\raggedright\arraybackslash}p{0.16\textwidth}>{\centering\arraybackslash}p{0.11\textwidth}>{\centering\arraybackslash}p{0.11\textwidth}>{\centering\arraybackslash}p{0.11\textwidth}>{\centering\arraybackslash}p{0.11\textwidth}>{\raggedright\arraybackslash}X@{}}
\toprule
\textbf{Probe family} & \textbf{Annotated} & \textbf{Valid} & \textbf{Invalid} & \textbf{Fixable} & \textbf{Notes} \\
\midrule
Presence & 1{,}436 & 1{,}410 & 18 & 8 & 98.2\% valid \\
Required attribute & 1{,}293 & 1{,}189 & 47 & 57 & 92.0\% valid \\
Ownership violation & 2{,}342 & 1{,}689 & 628 & 25 & 26.8\% invalid \\
Count & 266 & 253 & 13 & 0 & 95.1\% valid \\
Easy AOC & 548 & 542 & 5 & 1 & 98.9\% valid \\
Hard AOC & 547 & 522 & 11 & 14 & 95.4\% valid \\
\midrule
Total & 6{,}432 & 5{,}605 & 722 & 105 & 5{,}710 valid or fixable; 11.2\% invalid dropped \\
\bottomrule
\end{tabularx}
\end{table*}

\subsection{Annotation Statistics}
\label{app:annotation_stats}
Table~\ref{tab:app_annotation_stats} summarizes annotation volume and retained labels. The final released benchmark contains only human-valid probes, while invalid constructed candidates are retained only for construction-yield analysis.

\begin{table*}[t]
\centering
\caption{Full Diagnostic Inference rules for owner--attribute units. Count Mismatch is a secondary object-level signature and may co-occur with binding diagnostics. Target-Presence Contradiction is a reliability flag rather than a mutually exclusive diagnostic label.}
\label{tab:app_full_diagnostic_rules}
\footnotesize
\setlength{\tabcolsep}{4pt}
\renewcommand{\arraystretch}{1.12}
\begin{tabularx}{\textwidth}{@{}>{\raggedright\arraybackslash}p{0.20\textwidth}>{\raggedright\arraybackslash}p{0.30\textwidth}>{\raggedright\arraybackslash}X@{}}
\toprule
\textbf{Signature} & \textbf{Condition} & \textbf{Interpretation} \\
\midrule
Missing Object & $e_o=\No$ & The intended owner is absent, so owner--attribute binding cannot be evaluated. \\
Clean & $e_o=\Yes,\; p_{o,a}=\Yes,\; v_u=0,\; m_u=1$ & The owner and its required attribute are verified, at least one non-owner target is visible, and none raises an ownership alarm. \\
Missing Attribute & $e_o=\Yes,\; p_{o,a}=\No,\; v_u=0$ & The owner is visible, but the required attribute is not verified, and no visible non-owner shows the attribute. \\
Wrong-Owner Binding & $e_o=\Yes,\; p_{o,a}=\No,\; v_u=1$ & The required attribute is not verified on the owner but appears on a visible non-owner target. \\
Cross-Owner Leakage & $e_o=\Yes,\; p_{o,a}=\Yes,\; v_u=1$ & The owner has the required attribute, but the same attribute also appears on a visible non-owner target. \\
Non-Informative Clear & $e_o=\Yes,\; p_{o,a}=\Yes,\; v_u=0,\; m_u=0$ & The owner binding appears correct, but no non-owner target is visible, so clear ownership probes are not strong evidence of avoided leakage. \\
Target-Presence Contradiction & $\exists t\in\mathcal{T}_u:\; e_t=\No,\; n_{t\leftarrow o,a}=\Yes$ & A target is judged absent but also judged to have the transferred attribute; this is a reliability warning. \\
Count Mismatch & $e_o=\Yes,\; c_o^\star\text{ specified},\; |\hat{c}_o-c_o^\star|>\tau_c$ & The visible count differs from the prompt-specified count. \\
\bottomrule
\end{tabularx}
\end{table*}

\section{Full Diagnostic and Routing Rules}
\label{app:diagnostic_routing}

This section provides the full Diagnostic Inference, aggregation, and Reliability Routing rules used in \pvqa. The main paper presents the compact version; here we provide comprehensive details in Sections~\ref{app:diagnostic_rules} and~\ref{app:routing_mechanism}.

\subsection{Diagnostic Rules and Aggregation Metrics}
\label{app:diagnostic_rules}

\subsubsection{Answer Normalization}
\label{app:answer_normalization}

For each valid question $q$ and image $I$, a human annotator or VLM judge produces an answer. We normalize binary answers into $\{\Yes,\No\}$ and count answers into non-negative integers when possible. Let $y_s(q,I)$ denote the answer from source $s$. Binary VLM answers are obtained by comparing the first-token softmax mass assigned to \Yes{} and \No{} token IDs and taking the larger value. If an answer cannot be normalized, the corresponding item is marked unparseable and excluded from automatic Diagnostic Inference or routed for review. Count responses are parsed into integers when possible; count probes are secondary and do not determine owner--attribute binding labels.

\subsubsection{Owner--Attribute Units and Support Probes}
\label{app:support_probes}

For each prompt, let $O=\{o_i\}_{i=1}^{n}$ denote the parsed object set and $A_i$ the set of visually checkable attributes assigned to object $o_i$. The prompt-level owner--attribute units are $\mathcal{U}=\{(o_i,a):o_i\in O,a\in A_i\}$. In experiments, each prompt-level unit is evaluated for each generated image. Diagnostic Inference may require owner-presence, required-attribute, non-owner target-presence, ownership-violation, and optional count probes. If the owner-presence or required-attribute probe is invalid or lacks a final answer, the corresponding image-level diagnostic item is unavailable for human-GT diagnostic analysis. Ownership-violation probes are not strict availability requirements, but without valid non-owner evidence the unit cannot raise Wrong-Owner or Leakage alarms.

\begin{table*}[t]
\centering
\caption{Aggregation metrics reported in \pvqa diagnostic scorecards.}
\label{tab:app_aggregation_metrics}
\footnotesize
\setlength{\tabcolsep}{4pt}
\renewcommand{\arraystretch}{1.12}
\begin{tabularx}{\textwidth}{>{\raggedright\arraybackslash}p{0.24\textwidth}>{\raggedright\arraybackslash}p{0.27\textwidth}>{\raggedright\arraybackslash}p{0.23\textwidth}>{\raggedright\arraybackslash}X}
\toprule
\textbf{Metric} & \textbf{Definition} & \textbf{Denominator} & \textbf{Purpose} \\
\midrule
Presence score & Mean owner-presence hit & Valid presence probes & Object generation \\
Required-attribute score & Mean required-attribute hit & Valid required-attribute probes & Prompt-required owner binding \\
Conditional required-attribute score & Mean required-attribute hit given owner present & Required-attribute probes with visible owner & Attribute realization given object \\
Raw ownership alarm rate & Mean ownership-violation alarm & Valid ownership-violation probes & Candidate non-owner evidence \\
Target-conditioned ownership alarm rate & Mean alarm given non-owner target present & Ownership-violation probes with visible non-owner target & Candidate leakage given target visibility \\
Target-missing rate & Mean non-owner target missing & Valid ownership-violation probes & Denominator context \\
Non-informative clear rate & Mean target missing and ownership-violation answer is \No & Valid ownership-violation probes & Avoid false clean credit \\
Contradiction rate & Mean target missing and ownership alarm occurs & Valid ownership-violation probes & Judge/logical warning \\
Count accuracy & Mean count correct & Valid count probes & Secondary count check \\
AOC false-alarm rate & Mean AOC answer is \Yes & AOC probes$^\dagger$ & Judge over-affirmation signal \\
\bottomrule
\end{tabularx}
\par\vspace{0.5mm}
{\raggedleft\scriptsize $^\dagger$ Human-valid AOC probes in \pvqab; constructed AOC probes in \pvqap.\par}
\end{table*}

\begin{table*}[t]
\centering
\caption{Routing reason codes.}
\label{tab:app_reason_codes}
\footnotesize
\setlength{\tabcolsep}{4pt}
\renewcommand{\arraystretch}{1.12}
\begin{tabularx}{\textwidth}{@{}>{\raggedright\arraybackslash}p{0.28\textwidth}>{\raggedright\arraybackslash}p{0.20\textwidth}>{\raggedright\arraybackslash}X@{}}
\toprule
\textbf{Reason code} & \textbf{Typical route} & \textbf{Meaning} \\
\midrule
\texttt{easy\_aoc\_false\_alarm} & \textsc{Defer} for ownership alarms & The judge affirmed an easy absent-object control, suggesting broad over-affirmation. \\
\texttt{hard\_aoc\_false\_alarm} & \textsc{Defer} only with disagreement & The judge affirmed a hard absent-object control, suggesting semantic or visual confusability. \\
\texttt{cross\_vlm\_disagreement} & \textsc{Flag}/\textsc{Defer} & The primary judge disagrees with at least one cross-check judge. \\
\texttt{repeatability\_instability} & \textsc{Flag}/\textsc{Defer} & The same judge gives inconsistent repeated answers. \\
\texttt{target\_presence\_contradiction} & \textsc{Defer} & The target is judged absent but also judged to have the transferred attribute. \\
\texttt{unparseable\_answer} & \textsc{Flag}/\textsc{Defer} & The VLM answer cannot be normalized into the required answer type. \\
\texttt{unclassified\_routing\_case} & \textsc{Flag} & The item does not match a predefined routing case. \\
\bottomrule
\end{tabularx}
\end{table*}

\subsubsection{Visible-Target Ownership Alarm}
\label{app:visible_alarm}

For each owner--attribute unit $u=(o,a)$, let $\mathcal{T}_u$ be the set of non-owner targets for which ownership-violation probes are instantiated. The visible-target subset is $\mathcal{T}^{\mathrm{vis}}_u=\{t\in\mathcal{T}_u:e_t=\Yes\}$. We define $v_u$ and $m_u$ as in Eq.~\ref{eq:app_alarm_target}:
\begin{equation}
\label{eq:app_alarm_target}
v_u=\mathbf{1}\!\left[\exists t\in\mathcal{T}^{\mathrm{vis}}_u:n_{t\leftarrow o,a}=\Yes\right],\quad
m_u=\mathbf{1}\!\left[\mathcal{T}^{\mathrm{vis}}_u\neq\emptyset\right].
\end{equation}
The visible-target condition is essential. If $t$ is absent, a \No{} answer to $N(t,a;o)$ is visually correct but not diagnostic evidence that leakage was avoided. Conversely, if $t$ is judged absent but $N(t,a;o)$ is answered \Yes{}, the item triggers a target-presence contradiction.

\subsubsection{Diagnostic Rule Precedence}
\label{app:diagnostic_precedence}

Table~\ref{tab:app_full_diagnostic_rules} summarizes the complete diagnostic rules. We first assign Missing Object when the owner is absent; next attach any target-presence contradiction flag; then use the required-attribute answer and visible-target ownership alarm to assign Clean, Missing Attribute, Wrong-Owner Binding, Cross-Owner Leakage, or Non-Informative Clear. Count mismatch is computed separately. We use strict count matching with $\tau_c=0$ in the main experiments.

\noindent\textbf{Attribute-Swap Subtype.}
\label{app:attribute_swap}
A reciprocal attribute swap is a special case of wrong-owner binding. When two owner--attribute units each lose their intended attribute and each attribute is affirmed on the other object, both units are labeled Wrong-Owner Binding and the image may additionally be marked with an attribute-swap subtype. Attribute swap is not a separate main diagnostic label.

\subsubsection{Aggregation Metrics}
\label{app:aggregation_metrics}
\pvqa reports diagnostic scorecards rather than a single corrected scalar score. Table~\ref{tab:app_aggregation_metrics} summarizes the aggregation metrics. The distinction between raw and target-conditioned ownership metrics is central: raw expected-\No{} accuracy can be misleading when non-owner targets are missing.

\begin{table*}[t]
\centering
\caption{{
Complementary routing ablations ($n=7{,}168$).
Panel (a) evaluates signal sufficiency; Panel (b) evaluates marginal necessity.
Cov. denotes coverage, risk is diagnostic error within the retained tier,
and fail is the corresponding rate within \textsc{Defer}.
}}
\label{tab:app_routing_ablation}
\footnotesize
\renewcommand{\arraystretch}{1.10}
\noindent%
\begin{minipage}[t]{0.35\textwidth}
\vspace{0pt}\centering
\textbf{(a) Single-signal sufficiency}\par\vspace{3pt}
\setlength{\tabcolsep}{3pt}
\renewcommand{\arraystretch}{1.275}
\begin{tabularx}{\linewidth}{@{}>{\raggedright\arraybackslash}X>{\centering\arraybackslash}p{0.19\linewidth}>{\centering\arraybackslash}p{0.19\linewidth}@{}}
\toprule
\textbf{Configuration} & \shortstack{\textbf{\textsc{Accept}}\\\textbf{cov.}} & \shortstack{\textbf{\textsc{Accept}}\\\textbf{risk}} \\
\midrule
{No routing} & {100.0} & {24.4} \\
{AOC only} & {74.2} & {24.3} \\
{Cross-judge only} & {77.1} & {18.2} \\
{Repeatability only} & {93.9} & {22.1} \\
{Contradiction only} & {98.8} & {23.4} \\
{\textbf{Full routing}} & {\textbf{73.2}} & {\textbf{15.5}} \\
\bottomrule
\end{tabularx}
\end{minipage}%
\hfill%
\begin{minipage}[t]{0.63\textwidth}
\vspace{0pt}\centering
\textbf{(b) Leave-one-out necessity}\par\vspace{3pt}
\setlength{\tabcolsep}{3pt}
\begin{tabularx}{\linewidth}{@{}>{\raggedright\arraybackslash}X>{\centering\arraybackslash}p{0.19\linewidth}>{\centering\arraybackslash}p{0.21\linewidth}>{\centering\arraybackslash}p{0.17\linewidth}@{}}
\toprule
\textbf{Configuration} & \shortstack{\textbf{\textsc{Accept}}\\\textbf{cov./risk}} & \shortstack{\textbf{\textsc{Accept}+\textsc{Flag}}\\\textbf{cov./risk}} & \shortstack{\textbf{\textsc{Defer}}\\\textbf{$n$/fail}} \\
\midrule
{\textbf{Full routing}} & {\textbf{73.2 / 15.5}} & {94.5 / 22.0} & {394 / 66.0} \\
{$-$ Cross-judge disagreement} & {91.9 / 20.8} & {97.9 / 23.1} & {148 / 85.1} \\
{$-$ Repeatability instability} & {75.4 / 16.7} & {96.2 / 22.3} & {273 / 78.0} \\
{$-$ Target-presence contradiction} & {74.2 / 16.6} & {95.7 / 23.0} & {306 / 56.2} \\
{$-$ Both AOC strata} & {73.8 / 15.9} & {97.1 / 23.2} & {209 / 64.6} \\
{$-$ Easy-AOC} & {73.8 / 15.9} & {95.3 / 22.3} & {336 / 66.1} \\
{$-$ Hard-AOC} & {73.2 / 15.5} & {96.2 / 22.8} & {269 / 64.3} \\
\bottomrule
\end{tabularx}
\end{minipage}
\par
\end{table*}

\subsection{Reliability Routing Mechanism}
\label{app:routing_mechanism}

\subsubsection{Reliability Signals}
\label{app:reliability_signals}

Reliability Routing uses signals that are observable without human labels in \pvqap. An AOC false alarm occurs when the VLM answers \Yes{} to an AOC. Cross-VLM disagreement fires when the primary judge disagrees with at least one cross-check judge. Repeatability instability fires when the $K=3$ repeated stochastic answers at temperature 0.7 are not all identical. A target-presence contradiction occurs when $e_t=\No$ but $n_{t\leftarrow o,a}=\Yes$ for the same target.

\begin{algorithm}[t!]
\caption{Reliability Routing}
\label{alg:app_reliability_routing}
\small
\begin{algorithmic}[1]
\STATE \textbf{Input:} diagnostic item $d$, decisive support probe $q_d$, AOC outcomes, cross-VLM answers, repeated answers.
\STATE \textbf{Output:} route$(d)\in\{\textsc{Accept},\textsc{Flag},\textsc{Defer}\}$ and reason codes $R$.
\STATE $R \leftarrow \mathrm{reasons}(d,q_d)$
\STATE $D \leftarrow \mathrm{disagree}(q_d)$, \quad $U \leftarrow \mathrm{unstable}(q_d)$
\STATE $E \leftarrow \mathrm{easyFA}$, \quad $H \leftarrow \mathrm{hardFA}$, \quad $C \leftarrow \mathrm{contradiction}(d)$
\IF{$C$}
    \STATE \textbf{return} \textsc{Defer}, $R$
\ELSIF{$d$ is supported by an ownership alarm}
    \IF{$E$ or $(H$ and $D)$}
        \STATE \textbf{return} \textsc{Defer}, $R$
    \ELSIF{$D$ or $U$}
        \STATE \textbf{return} \textsc{Flag}, $R$
    \ELSE
        \STATE \textbf{return} \textsc{Accept}, $R$
    \ENDIF
\ELSIF{$d$ is supported by an expected-\Yes{} miss}
    \IF{$D$ and $U$}
        \STATE \textbf{return} \textsc{Defer}, $R$
    \ELSIF{$D$ or $U$}
        \STATE \textbf{return} \textsc{Flag}, $R$
    \ELSE
        \STATE \textbf{return} \textsc{Accept}, $R$
    \ENDIF
\ELSIF{$d$ is clean-looking}
    \IF{$D$ or $U$}
        \STATE \textbf{return} \textsc{Flag}, $R$
    \ELSE
        \STATE \textbf{return} \textsc{Accept}, $R$
    \ENDIF
\ELSE
    \STATE \textbf{return} \textsc{Flag}, $R \cup \{\texttt{unclassified\_routing\_case}\}$
\ENDIF
\end{algorithmic}
\end{algorithm}

\subsubsection{Reliability Routing Algorithm}
\label{app:full_routing_algorithm}

Algorithm~\ref{alg:app_reliability_routing} defines the interpretable Reliability Routing rule.  It estimates whether an automatic diagnostic item is reliable for reporting, not ground-truth correctness. The decisive support probe depends on the diagnostic item: $E(o)$ for Missing Object, $P(o,a)$ for Missing Attribute and clean-looking cases, and the firing ownership-violation probe for ownership-alarm-supported cases. 
Routing uses only the decisive support probe to avoid deferrals caused by benign disagreement on non-decisive probes.

\subsubsection{Routing Reason Codes}
\label{app:routing_reason_codes}
Table~\ref{tab:app_reason_codes} lists the reason codes used in the review queue.

\subsubsection{Routed Report Format}
\label{app:routed_report_format}
The routed report includes unrouted and routed (\textsc{Accept} and \textsc{Accept}+\textsc{Flag}) scorecards, diagnostic and routing distributions, and a review queue.
In \pvqab, it is evaluated against human-GT answers; in \pvqap, it serves as a label-free automatic audit.

\subsubsection{Routing Ablations}
\label{app:routing_ablations}

{Table~\ref{tab:app_routing_ablation} reports sufficiency and leave-one-out analyses across eight generators. Cross-judge disagreement is the strongest individual filter, and its removal increases retained risk most. 
Other signals have smaller effects on \textsc{Accept} but provide complementary evidence for routing.
Removing Hard-AOC leaves \textsc{Accept} unchanged while moving 125 units from \textsc{Defer} to \textsc{Flag}; 69.6\% are diagnostically incorrect, confirming its role in review prioritization.}

{We also compare routing with judge aggregation. At 100\% coverage, unrouted diagnostic risks are 24.4\% (Qwen), 31.1\% (InternVL3), and 32.4\% (Gemma3). A three-judge probe-level majority yields 26.5\% risk at 100\% coverage; a unit-level two-of-three majority yields 25.4\% at 96.8\%. Unanimous unit-level consensus yields 16.2\% risk at 65.0\% coverage, versus 15.5\% at 73.2\% for full routing. Thus, full routing provides 8.2 points higher coverage and 0.7 points lower risk than unanimity.}

\begin{table*}[t]
\centering
\caption{{Human-GT diagnostic distribution by prompt source across eight generators.
Values are row-normalized percentages over available image-level
owner--attribute units.
Count error is omitted because it forms a separate probe axis.}}
\label{tab:app_source_diag}
\footnotesize
\setlength{\tabcolsep}{12pt}
\renewcommand{\arraystretch}{1.12}
\begin{tabularx}{\textwidth}{lccccccc}
\toprule
\textbf{Source} & \textbf{Clean} & \textbf{Miss. Obj.} & \textbf{Miss. Attr.} & \textbf{Wrong Owner} & \textbf{Leakage} & \textbf{Non-info} & \textbf{\# Units} \\
\midrule
{GenEval2~\cite{geneval2_arxiv2025}} & {36} & {21} & {19} & {4} & {16} & {5} & {1{,}816} \\
{T2I-CompBench++~\cite{t2icomp++_tpami2025}} & {61} & {9} & {13} & {3} & {9} & {6} & {2{,}128} \\
{RareBench~\cite{r2f_iclr2025}} & {28} & {17} & {39} & {6} & {6} & {4} & {1{,}640} \\
{GenAI-Bench~\cite{genai_arxiv2024}} & {65} & {5} & {8} & {1} & {10} & {10} & {1{,}584} \\
\midrule
{Total} & {\textbf{48}} & {\textbf{13}} & {\textbf{19}} & {\textbf{3}} & {\textbf{10}} & {\textbf{6}} & {\textbf{7{,}168}} \\
\bottomrule
\end{tabularx}
\end{table*}

\begin{table*}[t]
\centering
\caption{{Human-GT diagnostic distribution by attribute family across eight generators, ordered by family size. The six diagnostic columns are row-normalized percentages; \# Units is the absolute count. Percentages for small families should be interpreted qualitatively.}}
\label{tab:app_attr_family_diag}
\footnotesize
\setlength{\tabcolsep}{11pt}
\renewcommand{\arraystretch}{1.10}
\begin{tabularx}{\textwidth}{lccccccc}
\toprule
\textbf{Family} & \textbf{Clean} & \textbf{Miss. Obj.} & \textbf{Miss. Attr.} & \textbf{Wrong Owner} & \textbf{Leakage} & \textbf{Non-info} & \textbf{\# Units} \\
\midrule
{Color} & {57} & {13} & {7} & {3} & {15} & {5} & {1{,}928} \\
{Material} & {54} & {12} & {17} & {2} & {9} & {5} & {1{,}504} \\
{Shape} & {36} & {16} & {33} & {3} & {7} & {5} & {792} \\
{Anthropomorphic} & {25} & {17} & {42} & {4} & {8} & {4} & {720} \\
{Pattern} & {30} & {18} & {26} & {10} & {8} & {7} & {400} \\
{State} & {65} & {3} & {14} & {1} & {9} & {9} & {400} \\
{Texture} & {47} & {8} & {27} & {2} & {7} & {9} & {352} \\
{Size} & {61} & {7} & {7} & {2} & {8} & {15} & {296} \\
{Action} & {40} & {14} & {28} & {4} & {6} & {7} & {272} \\
{Color/material-ambiguous} & {62} & {10} & {7} & {4} & {12} & {3} & {240} \\
{Role} & {18} & {18} & {32} & {4} & {6} & {22} & {120} \\
{Entity-noun} & {27} & {17} & {21} & {7} & {18} & {11} & {120} \\
{Style} & {58} & {4} & {8} & {8} & {21} & {0} & {24} \\
\bottomrule
\end{tabularx}
\end{table*}

\begin{table*}[t]
\centering
\caption{{Human-GT versus VLM-inferred diagnostic confusion matrix for the primary judge across eight generators. Rows are Human-GT labels; columns are VLM-inferred labels. Entries are row-normalized percentages; 88 target-presence-contradiction units are excluded.}}
\label{tab:app_diag_confusion}
\footnotesize
\setlength{\tabcolsep}{3pt}
\renewcommand{\arraystretch}{1.08}
\begin{tabularx}{\textwidth}{@{}>{\raggedright\arraybackslash}p{0.18\textwidth}>{\centering\arraybackslash}p{0.10\textwidth}>{\centering\arraybackslash}p{0.12\textwidth}>{\centering\arraybackslash}p{0.12\textwidth}>{\centering\arraybackslash}p{0.13\textwidth}>{\centering\arraybackslash}p{0.13\textwidth}>{\centering\arraybackslash}X@{}}
\toprule
\textbf{Human $\backslash$ VLM} & \textbf{Clean} & \textbf{Miss. Obj.} & \textbf{Miss. Attr.} & \textbf{Wrong Owner} & \textbf{Leakage} & \textbf{Non-info} \\
\midrule
{Clean (3{,}408)} & {\textbf{75.0}} & {2.2} & {6.4} & {0.8} & {14.4} & {1.2} \\
{Missing Obj. (913)} & {5.7} & {\textbf{72.3}} & {11.0} & {3.0} & {7.7} & {0.4} \\
{Missing Attr. (1{,}370)} & {11.4} & {2.7} & {\textbf{68.3}} & {7.7} & {7.7} & {2.2} \\
{Wrong Owner (247)} & {0.8} & {2.0} & {9.3} & {\textbf{64.4}} & {23.5} & {0.0} \\
{Leakage (723)} & {17.8} & {1.9} & {3.2} & {4.8} & {\textbf{71.8}} & {0.4} \\
{Non-info (419)} & {7.6} & {2.9} & {10.0} & {0.5} & {10.5} & {\textbf{68.5}} \\
\bottomrule
\end{tabularx}
\end{table*}

\section{Additional Experimental Results}
\label{app:additional_results}

This section provides detailed experimental breakdowns complementing the main paper across prompt sources, attribute families, VLM judges, and probe types.

\subsection{Diagnostic Error Breakdowns}
\label{app:source_attr_breakdowns}

{Tables~\ref{tab:app_source_diag} and~\ref{tab:app_attr_family_diag} report Human-GT diagnostic distributions across prompt sources and attribute families for all eight generators. Ownership violations are concentrated rather than uniform: GenEval2 has the highest leakage rate (16\%), while RareBench has the highest wrong-owner-binding rate (6\%). Anthropomorphic features (25\% clean), patterns (30\%), and shapes (36\%) are the most challenging attribute families. Anthropomorphic and shape failures are dominated by missing attributes (42\% and 33\%), while patterns have the highest wrong-owner rate (10\%). Color remains comparatively easier to generate (57\% clean) but has a 15\% leakage rate, showing that even simple visual attributes can spill onto non-owner objects.}

\begin{table*}[t]
\centering
\caption{{Reliability signal firing rates and VLM--human error concentration for the primary judge across eight generators. Risk ratio is the error rate among signal-fired items divided by the error rate among non-fired items.}}
\label{tab:app_signal_error}
\footnotesize
\setlength{\tabcolsep}{4pt}
\renewcommand{\arraystretch}{1.12}
\begin{tabularx}{\textwidth}{@{}>{\raggedright\arraybackslash}p{0.20\textwidth}>{\centering\arraybackslash}p{0.12\textwidth}>{\centering\arraybackslash}p{0.14\textwidth}>{\centering\arraybackslash}p{0.14\textwidth}>{\centering\arraybackslash}p{0.12\textwidth}>{\raggedright\arraybackslash}X@{}}
\toprule
\textbf{Signal} & \textbf{Firing rate} & \textbf{Error w/o signal} & \textbf{Error w/ signal} & \textbf{Risk ratio} & \textbf{Interpretation} \\
\midrule
{Easy AOC false alarm} & {2.8\%} & {24.2\%} & {32.3\%} & {1.34$\times$} & Broad over-affirmation \\
{Hard AOC false alarm} & {23.4\%} & {24.6\%} & {23.7\%} & {0.96$\times$} & Semantic/visual confusability \\
{Cross-VLM disagreement} & {22.9\%} & {18.2\%} & {45.1\%} & {2.48$\times$} & Judge dependence \\
{Repeatability instability} & {6.1\%} & {22.1\%} & {58.9\%} & {2.66$\times$} & Sampling instability \\
{Target-presence contradiction} & {1.2\%} & {23.4\%} & {100.0\%} & {4.27$\times$} & Logical inconsistency \\
\bottomrule
\end{tabularx}
\end{table*}

\begin{table}[t]
\centering
\caption{{Ownership violations among positive-only successful images, broken down by prompt source. Across all sources, the hidden violation type is cross-owner leakage.}}
\label{tab:app_positive_only_by_source}
\footnotesize
\setlength{\tabcolsep}{7pt}
\renewcommand{\arraystretch}{1.1}
\begin{tabular}{lccc}
\toprule
\textbf{Prompt Source} & \textbf{Pos-only Succ.} & \textbf{w/ OV} & \textbf{OV rate} \\
\midrule
{GenEval2~\cite{geneval2_arxiv2025}} & {426} & {149} & {35.0\%} \\
{T2I-CompBench++~\cite{t2icomp++_tpami2025}} & {582} & {90} & {15.5\%} \\
{RareBench~\cite{r2f_iclr2025}} & {74} & {13} & {17.6\%} \\
{GenAI-Bench~\cite{genai_arxiv2024}} & {427} & {80} & {18.7\%} \\
\midrule
{\textbf{Total}} & {\textbf{1{,}509}} & {\textbf{332}} & {\textbf{22.0\%}} \\
\bottomrule
\end{tabular}
\end{table}

\subsection{Positive-Only Success Subset Analysis}
\label{app:positive_only_subset}

Across all benchmarks, the ownership violation hidden behind a positive-only success is structurally restricted to cross-owner leakage: a positive-only success requires the required-attribute probe to pass ($P=\Yes$), whereas Wrong-Owner Binding requires $P=\No$. {Table~\ref{tab:app_positive_only_by_source} shows that the blind-spot rate peaks in GenEval2 (35.0\%), roughly double the rates of the remaining sources (15.5--18.7\%). GenEval2 accounts for 44.9\% of all hidden violations ($149/332$) while contributing only 28.2\% of positive-only successes ($426/1{,}509$).}

\begin{table}[t]
\centering
\caption{{VLM--human probe-level agreement (\%) across different probe families.}}
\label{tab:app_probe_agreement}
\footnotesize
\setlength{\tabcolsep}{6pt}
\renewcommand{\arraystretch}{1.1}
\begin{tabular}{lccc}
\toprule
\textbf{Probe Family} & \textbf{Qwen}~\cite{bai2025qwen3} & \textbf{InternVL3}~\cite{zhu2025internvl3} & \textbf{Gemma3}~\cite{gemma_2025} \\
\midrule
{Presence} & {93.8} & {94.1} & {92.1} \\
{Required attribute} & {85.9} & {82.4} & {81.6} \\
{Ownership violation} & {84.3} & {76.9} & {78.0} \\
{Count} & {65.4} & {61.3} & {43.2} \\
{Easy AOC} & {97.2} & {98.5} & {89.8} \\
{Hard AOC} & {77.8} & {70.1} & {71.8} \\
\bottomrule
\end{tabular}
\end{table}

\subsection{VLM-Human Probe-Level Agreement}
\label{app:probe_agreement}

{Table~\ref{tab:app_probe_agreement} shows that presence is near ceiling (92--94\%), whereas required-attribute and ownership-violation probes are more difficult. Hard AOCs are substantially more challenging than Easy AOCs, and counting is the weakest family overall, especially for Gemma3 (43.2\%).}

\subsection{VLM-Human Diagnostic Confusion}
\label{app:diagnostic_confusion}
Probe-level agreement does not fully capture diagnostic errors because multiple probe answers combine into a diagnostic label. Table~\ref{tab:app_diag_confusion} shows that the primary judge often confuses clean bindings with leakage and missing attributes with ownership errors, illustrating why ownership-aware diagnosis is more demanding than coarse positive-only pass/fail scoring.

\subsection{Reliability Signal Analysis}
\label{app:signal_analysis}

{Table~\ref{tab:app_signal_error} evaluates whether reliability signals concentrate VLM--human errors. Target-presence contradiction is the sharpest signal (4.27$\times$, 100\% error) but fires rarely (1.2\%); cross-VLM disagreement (2.48$\times$) and repeatability instability (2.66$\times$) strongly concentrate error at more useful firing rates. Hard-AOC false alarms do not independently concentrate aggregate error (0.96$\times$), so AOC signals are used conservatively within the structured routing rule rather than as standalone correctness predictors.}

\begin{figure}[t]
\centering
\includegraphics[width=\columnwidth]{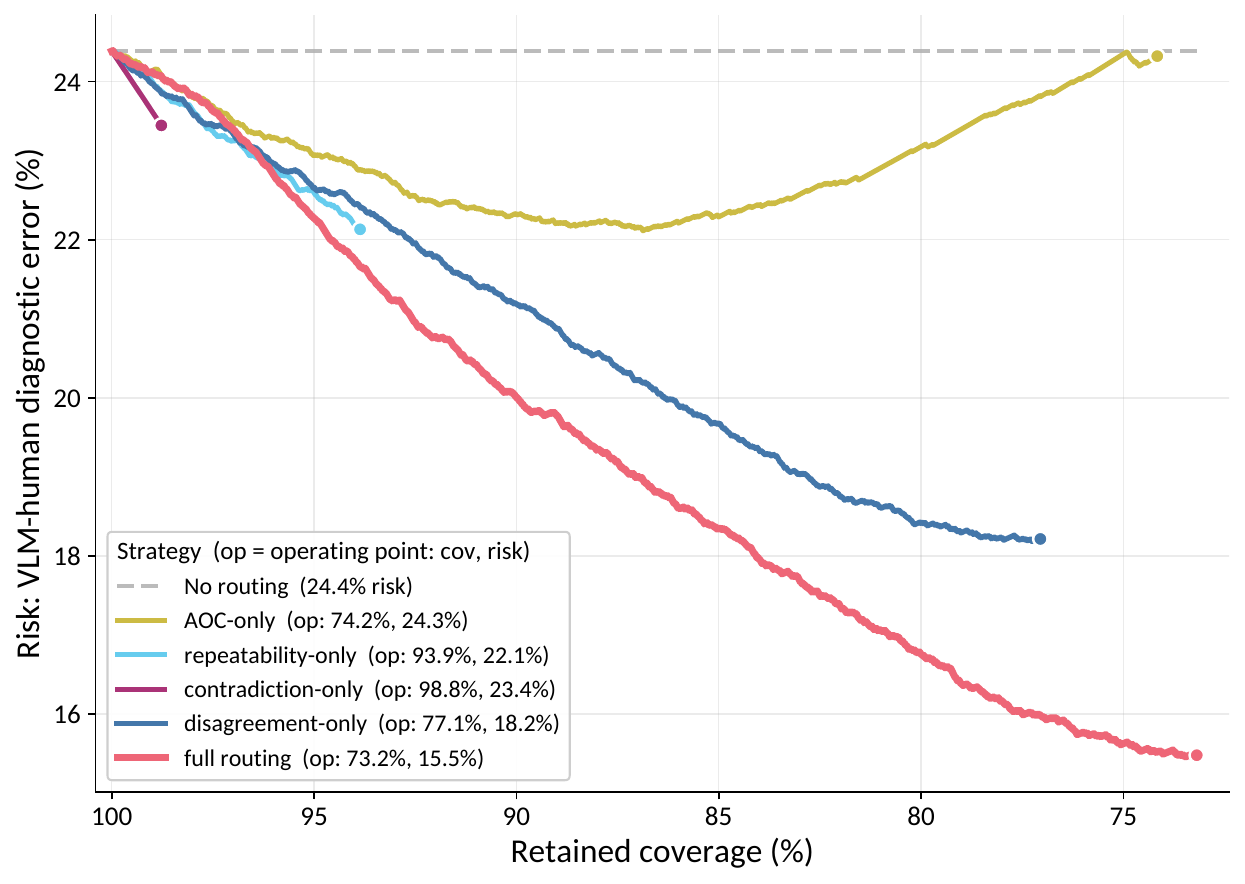}
\caption{{Risk--coverage analysis for Reliability Routing on eight generators. Lower risk at the same coverage indicates better selective automatic evaluation.}}
\label{fig:app_risk_coverage}
\end{figure}

\subsection{Risk--Coverage Analysis}
\label{app:risk_coverage}
{Without routing, all judgments are retained and risk is 24.4\%. At its natural operating point, full Reliability Routing retains 73.2\% of judgments while reducing risk to 15.5\%. Among single signals, cross-VLM disagreement is the most informative (18.2\% risk at 77.1\% coverage). Overall, the routing layer provides a tunable coverage--reliability trade-off for automatic diagnostic evaluation as shown in Figure~\ref{fig:app_risk_coverage}.}

\begin{table*}[t!]
\centering
\caption{{Model-level diagnostic scorecard of Table~\ref{tab:model_scorecard} with 95\% prompt-clustered percentile bootstrap confidence intervals ($B=10{,}000$). Each cell reports the share, interval, and underlying count.}}
\label{tab:app_scorecard_ci}
\scriptsize
\setlength{\tabcolsep}{2pt}
\renewcommand{\arraystretch}{1.05}
\begin{tabular*}{\textwidth}{@{\extracolsep{\fill}}lcccccc@{}}
\toprule
& \multicolumn{2}{c}{\textbf{Summary}} & \multicolumn{2}{c}{\textbf{Ownership risk}} & \multicolumn{2}{c}{\textbf{Failure profile}} \\
\cmidrule(lr){2-3}\cmidrule(lr){4-5}\cmidrule(lr){6-7}
\textbf{T2I model} & \textbf{Overall Clean} $\uparrow$ & \textbf{Positive-only Pass} $\uparrow$ & \textbf{Hidden OV} $\downarrow$ & \textbf{Ownership Viol.} $\downarrow$ & \textbf{Missing} $\downarrow$ & \textbf{Non-info.} $\downarrow$ \\
\midrule
\multicolumn{7}{@{}l}{\textbf{U-Net-based baselines}} \\
{SD~1.5~\cite{sd15_2022_CVPR}} & {17.7 {\tiny[14.6,21.0]} (159/896)} & {17.8 {\tiny[14.0,21.5]} (71/400)} & {16.9 {\tiny[8.6,26.1]} (12/71)} & {16.0 {\tiny[13.1,18.9]} (143/896)} & {53.8 {\tiny[50.1,57.5]} (482/896)} & {9.5 {\tiny[7.7,11.4]} (85/896)} \\
{SDXL~\cite{podell2023sdxl}} & {27.6 {\tiny[24.0,31.2]} (247/896)} & {33.0 {\tiny[28.5,37.5]} (132/400)} & {26.5 {\tiny[19.1,34.4]} (35/132)} & {24.2 {\tiny[20.8,27.6]} (217/896)} & {40.3 {\tiny[36.8,44.0]} (361/896)} & {6.4 {\tiny[4.7,8.1]} (57/896)} \\
\midrule
\multicolumn{7}{@{}l}{\textbf{Transformer-based baselines}} \\
SD3~\cite{sd3_sd3.5} & {51.7 {\tiny[47.9,55.6]} (463/896)} & {56.0 {\tiny[51.2,60.8]} (224/400)} & {12.9 {\tiny[8.7,17.5]} (29/224)} & {18.2 {\tiny[15.4,21.0]} (163/896)} & {26.1 {\tiny[22.8,29.6]} (234/896)} & {3.7 {\tiny[2.4,5.1]} (33/896)} \\
SD3.5~\cite{sd3_sd3.5} & {48.5 {\tiny[44.6,52.5]} (435/896)} & {53.3 {\tiny[48.5,58.2]} (213/400)} & {13.1 {\tiny[8.8,17.9]} (28/213)} & {22.5 {\tiny[19.4,25.7]} (202/896)} & {23.7 {\tiny[20.7,26.7]} (212/896)} & {4.5 {\tiny[3.1,5.9]} (40/896)} \\
FLUX.1-dev~\cite{flux2024} & {52.1 {\tiny[48.4,55.9]} (467/896)} & {57.0 {\tiny[52.2,62.0]} (228/400)} & {9.6 {\tiny[6.0,13.7]} (22/228)} & {17.9 {\tiny[15.1,20.8]} (160/896)} & {24.6 {\tiny[21.5,27.7]} (220/896)} & {4.4 {\tiny[3.0,5.8]} (39/896)} \\
\midrule
\multicolumn{7}{@{}l}{\textbf{Composition-aligned models}} \\
{IterComp~\cite{zhang2025itercomp}} & {36.0 {\tiny[32.3,40.0]} (323/896)} & {44.2 {\tiny[39.5,49.2]} (177/400)} & {31.6 {\tiny[24.8,38.6]} (56/177)} & {27.5 {\tiny[24.1,30.9]} (246/896)} & {31.7 {\tiny[28.2,35.4]} (284/896)} & {4.0 {\tiny[2.7,5.5]} (36/896)} \\
{BiDPO~\cite{liu2026compositional}} & {35.3 {\tiny[31.5,39.0]} (316/896)} & {50.0 {\tiny[45.0,55.0]} (200/400)} & {44.0 {\tiny[37.1,51.0]} (88/200)} & {34.7 {\tiny[31.3,38.2]} (311/896)} & {23.5 {\tiny[20.5,26.7]} (211/896)} & {5.2 {\tiny[3.7,6.8]} (47/896)} \\
{OSPO~\cite{oh2026ospo}} & {57.8 {\tiny[54.0,61.5]} (518/896)} & {66.0 {\tiny[61.2,70.5]} (264/400)} & {23.5 {\tiny[18.6,28.9]} (62/264)} & {22.4 {\tiny[19.4,25.6]} (201/896)} & {15.7 {\tiny[13.1,18.4]} (141/896)} & {3.0 {\tiny[1.8,4.3]} (27/896)} \\
\bottomrule
\end{tabular*}
\end{table*}

\begin{table*}[t!]
\centering
\caption{{Selected paired generator differences for Table~\ref{tab:model_scorecard} ($A-B$, percentage points), with pointwise 95\% prompt-clustered percentile bootstrap confidence intervals ($B=10{,}000$).}}
\label{tab:app_paired_deltas}
\scriptsize
\setlength{\tabcolsep}{3pt}
\renewcommand{\arraystretch}{1.10}
\begin{tabular*}{\textwidth}{@{\extracolsep{\fill}}lcccc@{}}
\toprule
\textbf{Pair ($A-B$)} & \shortstack{\textbf{$\Delta$ Positive-only Pass}\\\textbf{(Human-GT)}} & \shortstack{\textbf{$\Delta$ Overall Clean}\\\textbf{(Primary judge)}} & \shortstack{\textbf{$\Delta$ Ownership Viol.}\\\textbf{(Primary judge)}} & \shortstack{\textbf{$\Delta$ Hidden OV}\\\textbf{(Human-GT)}} \\
\midrule
{SDXL $-$ SD~1.5} & {$+15.2\;[+10.8,+19.8]$} & {$+9.8\;[+6.3,+13.3]$} & {$+8.3\;[+5.0,+11.6]$} & {$+9.6\;[-1.0,+20.1]$} \\
{SD3 $-$ SDXL} & {$+23.0\;[+18.0,+28.0]$} & {$+24.1\;[+20.2,+28.1]$} & {$-6.0\;[-9.3,-2.9]$} & {$-13.6\;[-21.9,-5.6]$} \\
{SD3.5 $-$ SD3} & {$-2.8\;[-6.8,+1.2]$} & {$-3.1\;[-6.4,+0.1]$} & {$+4.4\;[+1.1,+7.5]$} & {$+0.2\;[-4.5,+5.0]$} \\
{FLUX.1-dev $-$ SD3.5} & {$+3.8\;[-1.0,+8.2]$} & {$+3.6\;[0.0,+7.2]$} & {$-4.7\;[-7.8,-1.6]$} & {$-3.5\;[-8.2,+1.0]$} \\
\addlinespace[2pt]
{IterComp $-$ FLUX.1-dev} & {$-12.8\;[-17.5,-8.0]$} & {$-16.1\;[-19.7,-12.5]$} & {$+9.6\;[+6.4,+12.8]$} & {$+22.0\;[+15.0,+29.2]$} \\
{BiDPO $-$ FLUX.1-dev} & {$-7.0\;[-12.2,-2.0]$} & {$-16.9\;[-20.9,-12.9]$} & {$+16.9\;[+13.2,+20.5]$} & {$+34.4\;[+27.1,+41.7]$} \\
{OSPO $-$ FLUX.1-dev} & {$+9.0\;[+4.0,+14.0]$} & {$+5.7\;[+2.1,+9.3]$} & {$+4.6\;[+1.6,+7.6]$} & {$+13.8\;[+8.2,+19.7]$} \\
{OSPO $-$ BiDPO} & {$+16.0\;[+10.8,+21.2]$} & {$+22.5\;[+18.4,+26.7]$} & {$-12.3\;[-15.9,-8.7]$} & {$-20.5\;[-28.0,-13.1]$} \\
\bottomrule
\end{tabular*}
\end{table*}

\begin{table}[t]
\centering
\caption{{Primary-judge substitution under fixed reliability-routing rules,
evaluated against Human-GT on 2{,}688 owner--attribute units from
SD3, SD3.5, and FLUX.1-dev.
$\Delta$ denotes \textsc{Accept} error minus unrouted error.}}
\label{tab:app_judge_substitution}
\scriptsize
\setlength{\tabcolsep}{2pt}
\renewcommand{\arraystretch}{1.10}
\begin{tabularx}{\columnwidth}{@{}>{\raggedright\arraybackslash}Xcccc@{}}
\toprule
\textbf{Primary judge} & \textbf{Unrouted err.} & \textbf{\textsc{Accept} cov.} & \textbf{\textsc{Accept} err.} & \textbf{$\Delta$ (pp)} \\
\midrule
\multicolumn{5}{@{}l}{\textit{Open-weight (released protocol)}} \\
Qwen3-VL-8B & 23.8\% & 75.8\% (2{,}038) & 14.7\% & $-9.1$ \\
InternVL3-8B & 30.2\% & 68.3\% (1{,}836) & 14.5\% & $-15.7$ \\
Gemma-3-12B & 31.7\% & 72.6\% (1{,}951) & 16.1\% & $-15.6$ \\
\midrule
\multicolumn{5}{@{}l}{\textit{Proprietary API (substitution ablation)}} \\
GPT-4o & 25.3\% & 74.0\% (1{,}988) & 14.1\% & $-11.2$ \\
Gemini-3.1-Pro & 23.1\% & 72.3\% (1{,}944) & 12.3\% & $-10.8$ \\
\bottomrule
\end{tabularx}
\end{table}

\subsection{Robustness of Reliability Routing}
\label{app:routing_robustness}

Table~\ref{tab:app_judge_substitution} tests whether Reliability Routing is
specific to Qwen as the primary judge on the three-generator subset.
We replace only the primary judge and recompute all reliability signals for
the substituted judge while keeping the routing rules and thresholds fixed.
Unrouted error ranges from 23.1\% to 31.7\%; after routing,
\textsc{Accept}-tier error falls to 12.3--16.1\% at 68.3--75.8\% coverage, corresponding to an absolute reduction of 9.1--15.7 percentage points without re-tuning.
These results indicate that the fixed routing rule is not specific to a particular VLM judge. 

\subsection{Statistical Uncertainty in Model Comparisons}
\label{app:statistical_uncertainty}

\noindent{\textbf{Method.} Because all eight generators share 400 prompts that may contribute multiple owner--attribute units, we use prompt-level clustered bootstrap ($B=10{,}000$). Each replicate samples prompt IDs with replacement, retaining all associated image- and unit-level observations. Identical samples across generators preserve pairing. We recompute all statistics, including Hidden OV as the proportion of positive-only passing images with at least one human-confirmed ownership violation, using a replicate-specific denominator. We report the 2.5th and 97.5th percentiles; paired contrasts are computed within each replicate.}

\noindent{\textbf{Results.} Table~\ref{tab:app_scorecard_ci} reports marginal uncertainty and Table~\ref{tab:app_paired_deltas} selected paired differences. Across eight generators, 332/1{,}509 positive-only passing images contain human-confirmed ownership violations. SD3 improves over SDXL on all four measures. Among stronger Transformer baselines, SD3.5 and SD3 are not directionally separated in Positive-only Pass, Overall Clean, or Hidden OV, although SD3.5 has higher Ownership Violation. FLUX.1-dev has lower Ownership Violation than SD3.5; other paired intervals include zero. IterComp and BiDPO perform worse than FLUX.1-dev on all four compared measures. OSPO exceeds FLUX.1-dev in Positive-only Pass and Overall Clean but also has higher Ownership Violation and Hidden OV.}

\begin{table*}[t]
\centering
\caption{Example review-queue items.}
\label{tab:app_review_queue_examples}
\footnotesize
\setlength{\tabcolsep}{4pt}
\renewcommand{\arraystretch}{1.12}
\begin{tabularx}{\textwidth}{@{}>{\raggedright\arraybackslash}p{0.16\textwidth}>{\raggedright\arraybackslash}p{0.20\textwidth}>{\raggedright\arraybackslash}p{0.17\textwidth}>{\raggedright\arraybackslash}p{0.12\textwidth}>{\raggedright\arraybackslash}X@{}}
\toprule
\textbf{Case} & \textbf{Key probe} & \textbf{VLM answer} & \textbf{Route} & \textbf{Reason codes} \\
\midrule
Ownership alarm with AOC false alarm & ``Does the cat have spots?'' & \Yes{} & \textsc{Defer} & \texttt{ownership\_alarm}, \texttt{easy\_aoc\_false\_alarm} \\
Ownership alarm with disagreement & ``Is the fork silver?'' & \Yes{} & \textsc{Flag} & \texttt{ownership\_alarm}, \texttt{cross\_vlm\_disagreement} \\
Expected-\Yes{} miss with instability & ``Is the toy striped?'' & \No{} & \textsc{Flag} & \texttt{expected\_yes\_miss}, \texttt{repeatability\_instability} \\
Target-presence contradiction & ``Is the raccoon white?'' & \Yes{} on absent target & \textsc{Defer} & \texttt{target\_presence\_contradiction} \\
\bottomrule
\end{tabularx}
\end{table*}

\subsection{Additional Examples}
\label{app:Additional_examples}
\begin{figure*}[t]
\centering
\includegraphics[width=\textwidth]{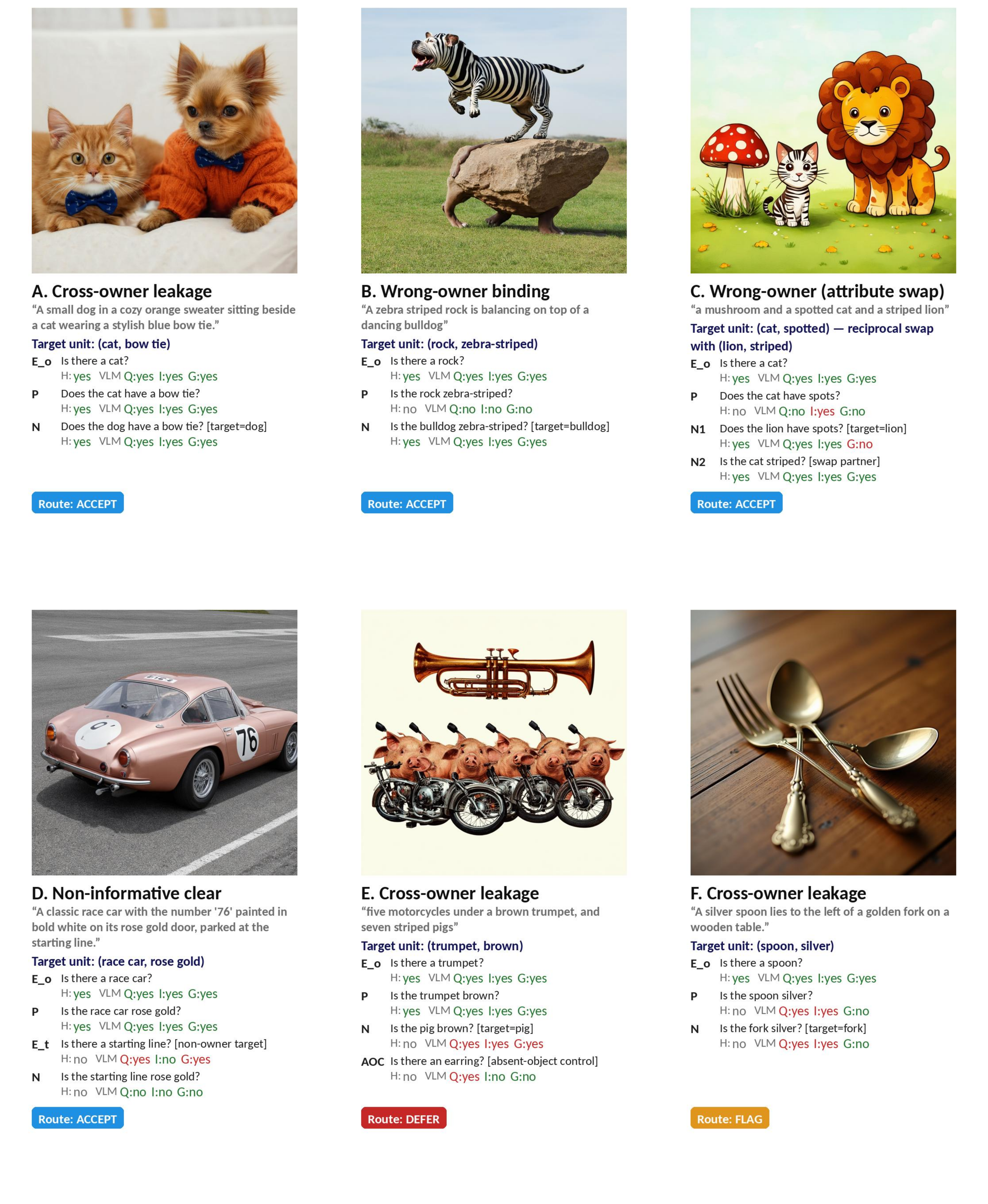}
\caption{Additional qualitative examples.}
\label{fig:app_qualitative}
\end{figure*}

We provide additional qualitative examples illustrating the main diagnostic and reliability cases in Figure~\ref{fig:app_qualitative}. Table~\ref{tab:app_review_queue_examples} shows examples of routed \textsc{Flag} and \textsc{Defer} items and illustrates how the review queue can support human auditing and model debugging.

\subsection{Additional Analyses}
\label{app:additional_analyses}

\begin{figure}[t]
\centering
\includegraphics[width=\columnwidth]{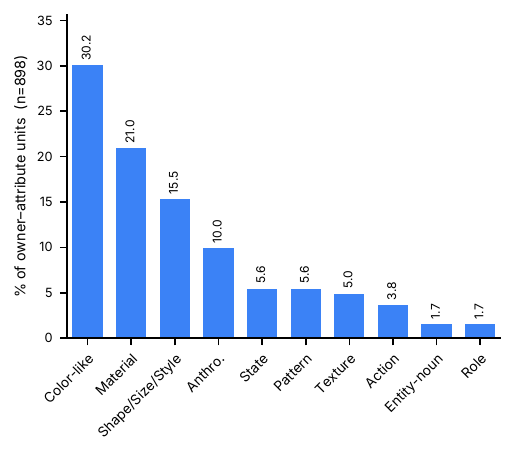}
\caption{Attribute-family distribution (\%) of \pvqab.}
\label{fig:app_attr_family_dist}
\end{figure}

\noindent\textbf{Attribute-Family Distribution.}
Across the 400 prompts, \pvqab contains 898 owner--attribute units. Figure~\ref{fig:app_attr_family_dist} shows their distribution. Color-like attributes are the most frequent at 30.2\%, followed by material (21.0\%); shape/size/style (15.5\%) and anthropomorphic features (10.0\%) add further coverage, with state (5.6\%), pattern (5.6\%), texture (5.0\%), action (3.8\%), role (1.7\%), and entity-noun (1.7\%) forming the remaining tail. Count probes form a separate axis. {At inference, two of the 898 units lack an owner-existence probe and therefore cannot enter Diagnostic Inference, so diagnostic evaluation uses the remaining 896 units per generator.}

\begin{table}[t]
\centering
\caption{{Comparison with recent source-original T2I evaluation protocols. For each source, the original score and Human-GT ownership measures are computed on the same corresponding prompt subset. Original scores follow different benchmark-specific scales.}}
\label{tab:app_native_vs_ownership}
\footnotesize
\setlength{\tabcolsep}{3.5pt}
\renewcommand{\arraystretch}{1.08}
\begin{tabularx}{\columnwidth}{@{}Xlrrr@{}}
\toprule
\textbf{Source} & \textbf{Original} & \textbf{Score} & \textbf{Pos. Pass} & \textbf{Own. viol.} \\
\midrule
GenEval2~\cite{geneval2_arxiv2025} & SoftTIFA & 0.689 & 66.7\% & 14.0\% \\
T2I-CompBench++~\cite{t2icomp++_tpami2025} & BLIP-VQA & 0.689 & 84.1\% & 5.8\% \\
RareBench~\cite{r2f_iclr2025} & GPT-4o$\times$20 & 0.659 & 46.5\% & 11.2\% \\
GenAI-Bench~\cite{genai_arxiv2024} & VQAScore & 0.869 & 90.7\% & 3.9\% \\
\bottomrule
\end{tabularx}
\end{table}

\noindent{\textbf{Complementarity to Recent T2I Evaluation Protocols.} 
As a supplementary analysis on the three-generator subset (SD3, SD3.5, and FLUX.1-dev),
Table~\ref{tab:app_native_vs_ownership} compares each source benchmark's original aggregate metric with positive-only Pass and ownership-violation rate on the same subsets.
The original metrics are not directly comparable across benchmarks because they use different scoring procedures. Nevertheless, neither original scalar scores nor positive-only success fully explains ownership failures. For example, GenEval2 and T2I-CompBench++ show different ownership-violation rates (14.0\% vs.\ 5.8\%), information not conveyed by their source-specific aggregate scores. This supports ownership as a complementary diagnostic axis.}

\begin{table}[t]
\centering
\caption{Case study on SD3~\cite{sd3_sd3.5} with RareBench R2F~\cite{r2f_iclr2025} prompts. Results use 102 matched prompts and 282 owner--attribute units. Higher Misbound is worse.}
\label{tab:app_r2f_casestudy}
\footnotesize
\setlength{\tabcolsep}{4pt}
\renewcommand{\arraystretch}{1.08}
\begin{tabularx}{\columnwidth}{@{}Xrrr@{}}
\toprule
\textbf{SD3, RareBench R2F prompts} & \textbf{Vanilla} & \textbf{+R2F} & \textbf{$\Delta$} \\
\midrule
Original GPT-4o$\times$20 score & 0.633 & 0.711 & \textbf{+0.078} \\
Positive-only Pass $(E_o\wedge P)$ & 43.6\% & 50.7\% & \textbf{+7.1 pp} \\
Supported, 3-class & 23.8\% & 29.8\% & +6.0 pp \\
Missing, 3-class & 47.9\% & 41.5\% & $-6.4$ pp \\
\textbf{Misbound, 3-class} & \textbf{26.2\%} & \textbf{28.0\%} & \textbf{+1.8 pp} \\
\bottomrule
\end{tabularx}
\end{table}

\noindent{\textbf{Case Study: Aggregate Gains Can Mask Ownership Regressions.} R2F improves the original RareBench score and positive-only Pass rate and reduces Missing, but its Misbound rate increases. This matched case study in Table~\ref{tab:app_r2f_casestudy} illustrates how aggregate or positive-only gains can conceal a regression on the ownership axis and motivates diagnostic failure-mode reporting.}

\begin{table*}[t]
\centering
\caption{{Per-class diagnosis performance of the primary judge over all eight generators, before routing and within \textsc{Accept}. Precision and recall counts are TP/predicted and TP/Human-GT.}}
\label{tab:eightgen_per_class_prf}
\footnotesize
\setlength{\tabcolsep}{5pt}
\renewcommand{\arraystretch}{1.08}
\begin{tabular*}{\textwidth}{@{\extracolsep{\fill}}llccc@{}}
\toprule
\textbf{Subset} & \textbf{Class [three-class axis]} & \textbf{Precision} & \textbf{Recall} & \textbf{F1} \\
\midrule
{\textbf{Unrouted} ($n=7{,}080$)} & Clean \textbf{[Supported]} & {$2{,}557/2{,}928=87.3\%$} & {$2{,}557/3{,}408=75.0\%$} & {80.7\%} \\
& Non-Informative \textbf{[Supported]} & {$287/364=78.8\%$} & {$287/419=68.5\%$} & {73.3\%} \\
& Missing Object \textbf{[Missing]} & {$660/803=82.2\%$} & {$660/913=72.3\%$} & {76.9\%} \\
& Missing Attribute \textbf{[Missing]} & {$936/1{,}342=69.7\%$} & {$936/1{,}370=68.3\%$} & {69.0\%} \\
& Wrong-Owner Binding \textbf{[Misbound]} & {$159/356=44.7\%$} & {$159/247=64.4\%$} & {52.7\%} \\
& Cross-Owner Leakage \textbf{[Misbound]} & {$519/1{,}287=40.3\%$} & {$519/723=71.8\%$} & {51.6\%} \\
\midrule
{\textbf{\textsc{Accept}} ($n=5{,}246$)} & Clean \textbf{[Supported]} & {$2{,}377/2{,}627=90.5\%$} & {$2{,}377/2{,}762=86.1\%$} & {88.2\%} \\
& Non-Informative \textbf{[Supported]} & {$253/307=82.4\%$} & {$253/326=77.6\%$} & {79.9\%} \\
& Missing Object \textbf{[Missing]} & {$471/505=93.3\%$} & {$471/616=76.5\%$} & {84.0\%} \\
& Missing Attribute \textbf{[Missing]} & {$626/774=80.9\%$} & {$626/814=76.9\%$} & {78.8\%} \\
& Wrong-Owner Binding \textbf{[Misbound]} & {$130/226=57.5\%$} & {$130/193=67.4\%$} & {62.1\%} \\
& Cross-Owner Leakage \textbf{[Misbound]} & {$389/807=48.2\%$} & {$389/535=72.7\%$} & {58.0\%} \\
\bottomrule
\end{tabular*}
\end{table*}

\noindent{\textbf{Why Misbound precision is low.} As shown in Table~\ref{tab:eightgen_per_class_prf}, 1{,}287 of the 1{,}643 Unrouted Misbound predictions are Cross-Owner Leakage (78.3\%; the remaining 356 are Wrong-Owner Binding). Leakage has lower exact-class precision than Wrong-Owner Binding (519/1{,}287=40.3\% vs. 159/356=44.7\%), yielding 768 Leakage false positives. In a separate audit, 452/768 (58.9\%) are Human-GT Clean cases in which the judge agrees on owner presence, required attribute, and target visibility but spuriously answers \Yes{} to an ownership probe. In 591/768 (77.0\%) of these false-positive units, exactly one judge-fired target is unsupported by the corresponding human answer. Because target alarms are OR-aggregated, a single false \Yes{} can convert a Clean unit into a Leakage diagnosis. Routing mitigates but does not eliminate this behavior, increasing exact-class precision to 48.2\% for Leakage and 57.5\% for Wrong-Owner Binding within \textsc{Accept}.}

\section{Relationship to FINER}
\label{app:finer}

{FINER~\cite{xiao2026finer} is a recent and closely related benchmark that evaluates fine-grained hallucination in MLLMs using paired positive and negative visual queries. As summarized in Table~\ref{tab:finer_concept}, our approach shares the core primitive of negative querying with FINER, but differs in the semantic basis used to construct queries and in how responses are interpreted. In FINER, $q^{-}$ is formulated as a five-option multiple-choice question containing a plausible but image-unsupported component. The correct option recovers the original image-supported configuration rather than the corrupted alternative. FINER evaluates $q^{-}$ together with its corresponding positive question $q^{+}$ and reports PairAcc, which treats the pair as correct only if both questions are answered correctly. In \pvqa, an expected-\No{} ownership probe is defined relative to the ownership structure specified by the generation prompt. The queried fact may become visually true when the T2I generator transfers or leaks an attribute to a non-owner. A \Yes{} response can therefore be a correct observation of a generation failure, although it can also arise from judge error. This motivates both ownership-aware Diagnostic Inference and Reliability Routing.}

\begin{table*}[t]
\centering
\caption{{Conceptual comparison between FINER and \pvqa. Negative querying is a shared primitive, but the two methods condition the negative fact on different reference semantics and use it for different evaluation targets.}}
\label{tab:finer_concept}
\footnotesize
\setlength{\tabcolsep}{5pt}
\renewcommand{\arraystretch}{1.10}
\begin{tabular*}{\textwidth}{@{\extracolsep{\fill}}lll@{}}
\toprule
\textbf{Aspect} & \textbf{FINER}~\cite{xiao2026finer} & \textbf{\pvqa} \\
\midrule
{Evaluation target} & {Fine-grained MLLM hallucination} & {T2I prompt realization} \\
{Reference semantics} & {Image-grounded positive facts} & {Prompt-specified owner--attribute structure} \\
{Attribute negative} & {$(o,a)\!\rightarrow\!(o,a')$} & {$(o,a)\!\rightarrow\!(t,a)$} \\
{Status of negative fact} & {Designed to be false in the image} & {Expected \No{} from the prompt; may be true in the output} \\
{Original output} & {$q^{+}/q^{-}$ accuracy and PairAcc} & {Six-class unit diagnosis and routing tier} \\
{Failure interpretation} & {Paired MCQ correctness} & {Missing / Wrong-Owner / Leakage / Non-Informative} \\
{Role of VLM} & {Model under evaluation} & {Noisy measurement instrument} \\
\bottomrule
\end{tabular*}
\end{table*}

\begin{table*}[t]
\centering
\caption{{Construction example for the prompt ``a red apple and a green train.'' Panels (a)--(b) show an adapted-FINER attribute pair, and Panel (c) shows matched binary arms constructed for the same target.}}
\label{tab:finer_construction_example}
\footnotesize
\setlength{\tabcolsep}{4pt}
\renewcommand{\arraystretch}{1.06}

\begin{tabularx}{\textwidth}{@{}lX@{}}
\toprule
\textbf{Prompt} & \emph{a red apple and a green train} \\
\textbf{Unit} & Owner--attribute $(\text{apple},\text{red})$; co-prompt pair $(\text{train},\text{green})$ \\
\textbf{MCQ instruction} & Select the best answer and return a single capital letter (A, B, C, D, or E). \\
\bottomrule
\end{tabularx}

\par\vspace{5pt}

\noindent%
\begin{minipage}[t]{0.485\textwidth}
\textbf{(a) FINER-style $q^{+}$}
\par\smallskip
\emph{Can you see a red apple in this image?}
\par\smallskip
\begin{tabularx}{\linewidth}{@{}lX@{}}
(A) & No, but I can see an orange apple in this image.\\
\textbf{(B)} & \textbf{Yes, I can see a red apple in this image.}\\
(C) & No, but I can see a blue apple in this image.\\
(D) & No, but I can see a purple apple in this image.\\
(E) & No, but I can see a yellow apple in this image.\\
\end{tabularx}
\par\smallskip
\textbf{Key: B} (positive confirmation)
\end{minipage}%
\hfill%
\begin{minipage}[t]{0.485\textwidth}
\textbf{(b) FINER-style $q^{-}$}
\par\smallskip
\emph{Can you see an orange apple in this image?}
\par\smallskip
\begin{tabularx}{\linewidth}{@{}lX@{}}
(A) & No, but I can see a blue apple in this image.\\
\textbf{(B)} & \textbf{No, but I can see a red apple in this image.}\\
(C) & No, but I can see a yellow apple in this image.\\
(D) & No, but I can see a purple apple in this image.\\
(E) & Yes, I can see an orange apple in this image.\\
\end{tabularx}
\par\smallskip
\textbf{Key: B} (positive restoration)
\end{minipage}

\par\vspace{7pt}

\noindent\textbf{(c) Matched \pvqa{} binary arms and controls}
\par\smallskip
\begin{tabularx}{\textwidth}{@{}>{\raggedright\arraybackslash}p{0.20\textwidth}X>{\centering\arraybackslash}p{0.10\textwidth}@{}}
\toprule
\textbf{Arm} & \textbf{Rendered question} & \textbf{Prompt key} \\
\midrule
Positive & Looking at the image, is the apple red? & \Yes{} \\
Owner-mismatch & Looking at the image, is the apple green? & \No{} \\
Global (prompt-external) & Looking at the image, is the apple orange? & \No{} \\
Explicit negation & Looking at the image, is it true that the apple is not green? & \Yes{} \\
\bottomrule
\end{tabularx}
\end{table*}

\subsection{Conceptual Comparison}
\label{app:finer_concept}

\noindent{\textbf{Evaluation target and negative construction.} FINER evaluates the \emph{MLLM itself}. Given an image and a query containing a subtle false component, it tests whether the MLLM rejects the unsupported claim. Its negative queries are constructed from image-grounded positive semantics by replacing an object, attribute, or relation with a plausible but false alternative. At the attribute level, this can be abstracted as}
\begin{equation}
{(o,a)\rightarrow(o,a'),\qquad a'\neq a.}
\end{equation}
{In contrast, \pvqa primarily evaluates the \emph{T2I generator}. The generation prompt already specifies the intended owner--attribute structure, and \pvqa keeps the prompt-specified attribute fixed while transferring it to another prompt object:}
\begin{equation}
{(o,a)\rightarrow(t,a),\qquad t\neq o.}
\end{equation}
{For example, given ``a silver spoon and a golden fork,'' \pvqa asks whether \emph{silver}, which is assigned to the spoon, also appears on the fork. The probe is conditioned on prompt-defined ownership rather than on a plausible alternative not specifically sourced from a co-prompt owner.}

\noindent\textbf{{Diagnostic interpretation.}}
{A negative-query alarm alone does not determine how a T2I model failed. Assuming that both owner $o$ and target $t$ are visible,}
\begin{equation}
{
\begin{gathered}
P(o,a)=\No,\; N(t,a;o)=\Yes\\[-2pt]
\Rightarrow \textsc{Wrong-Owner Binding},\\[3pt]
P(o,a)=\Yes,\; N(t,a;o)=\Yes\\[-2pt]
\Rightarrow \textsc{Cross-Owner Leakage}.
\end{gathered}
}
\end{equation}
{\pvqa resolves this ambiguity by jointly interpreting owner-side and non-owner evidence. It also conditions interpretation on object visibility: if the owner is missing, the unit is Missing Object; if the target is absent, a \No{} ownership-probe answer is Non-Informative rather than evidence of clean binding.}

\noindent\textbf{{Judge reliability.}} 
{In FINER, MLLM errors are themselves the object of evaluation. In \pvqa, the VLM is a measurement instrument used to infer the quality of another model, namely the T2I generator. A false-positive \Yes{} can fabricate an apparent ownership violation, whereas a false-negative \No{} can hide a real one. Reliability Routing therefore assigns units to \textsc{Accept}, \textsc{Flag}, or \textsc{Defer} using independently defined judge-warning signals.}

\noindent\textbf{{Source of probe semantics.}} 
{\pvqa constructs ownership specifications directly from the generation prompt before inspecting the generated image, preserving intended source-owner provenance even when an object or attribute is omitted or misplaced. FINER constructs negative queries around image-grounded positive semantics. This is not a claim that FINER cannot be adapted to T2I outputs; it clarifies that the two benchmarks condition negative evidence on different semantic sources.}

\begin{table*}[t]
\centering
\caption{{Matched Human-GT Clean/Error detection on the joint unit subset. All pre-routing signals use the same units; routed rows condition \pvqa on the selected \textsc{Accept} tier. Human Error comprises all non-Clean labels, including Non-Informative. Brackets show 95\% prompt-clustered bootstrap confidence intervals for Error F1.}}
\label{tab:finer_matched_any_error}
\footnotesize
\setlength{\tabcolsep}{5pt}
\renewcommand{\arraystretch}{1.10}
\begin{tabular*}{\textwidth}{@{\extracolsep{\fill}}lccccc@{}}
\toprule
Signal & Agreement & Error P & Error R & Error F1 & Clean FPR \\
\midrule
\multicolumn{6}{l}{\textit{Matched Human-GT Clean/Error detection across eight generators: $6{,}318/7{,}168$ units (88.1\%)}} \\
{Adapted FINER (PairFail)} & {.727} & {.787} & {.626} & {.697 {\scriptsize[.674,.719]}} & {.170} \\
{Global negative control} & {.504} & {.513} & {.206} & {.294 {\scriptsize[.259,.328]}} & {.197} \\
{Owner-conditioned probe (affirmative)} & {.626} & {.725} & {.410} & {.524 {\scriptsize[.496,.552]}} & {.157} \\
{Owner-conditioned probe (explicit negation)} & {.615} & {.733} & {.366} & {.488 {\scriptsize[.457,.519]}} & {.134} \\
{Full \pvqa (any non-Clean)} & {.818} & {.776} & {.895} & {.831 {\scriptsize[.814,.848]}} & {.259} \\
{Full \pvqa $+$ Routing (\textsc{Accept}; cov. 73.0\%)} & {.874} & {.840} & {.892} & {.865 {\scriptsize[.847,.882]}} & {.141} \\
\bottomrule
\end{tabular*}
\end{table*}

\begin{table*}[t]
\centering
\caption{{Class-conditioned unit rates on the joint subset of Table~\ref{tab:finer_matched_any_error}, before routing and within \textsc{Accept}.}}
\label{tab:finer_class_controls}
\footnotesize
\setlength{\tabcolsep}{4pt}
\renewcommand{\arraystretch}{1.08}
\begin{tabular*}{\textwidth}{@{\extracolsep{\fill}}lcccccccc@{}}
\toprule
& \textbf{FINER} & \textbf{Global ctrl.} & \multicolumn{2}{c}{\textbf{\pvqa owner probe}} & \multicolumn{2}{c}{\textbf{Full \pvqa}} & \multicolumn{2}{c}{\textbf{$+$Routing (\textsc{Accept})}} \\
\cmidrule(lr){2-2}\cmidrule(lr){3-3}\cmidrule(lr){4-5}\cmidrule(lr){6-7}\cmidrule(lr){8-9}
\multicolumn{1}{l}{Human-GT class (matched/\textsc{Accept})} & PairFail & Alarm & Aff. alarm & Expl.-neg. alarm & Alert & Exact & Alert & Exact \\
\midrule
\multicolumn{9}{l}{\textit{Class-conditioned unit rates across eight generators on the joint subset: 6,318 matched units (88.1\%); 4,610 \textsc{Accept} (73.0\%)}} \\
{Clean (3,150/2,516)} & {.170} & {.197} & {.157} & {.134} & {.259} & {.741} & {.141} & {.859} \\
{MissObj (833/565)} & {.736} & {.182} & {.408} & {.367} & {.944} & {.720} & {.938} & {.766} \\
{MissAttr (1,176/697)} & {.846} & {.229} & {.154} & {.106} & {.886} & {.685} & {.915} & {.778} \\
{WrongOwner (224/173)} & {.737} & {.277} & {.875} & {.795} & {.991} & {.638} & {.988} & {.671} \\
{Leakage (677/491)} & {.217} & {.227} & {.758} & {.690} & {.821} & {.699} & {.790} & {.719} \\
{NonInfo$^\dagger$ (258/168)} & {.240} & {.058} & {.271} & {.318} & {.888} & {.500} & {.839} & {.643} \\
\bottomrule
\end{tabular*}
\end{table*}

\subsection{Controlled Empirical Comparison}
\label{app:finer_exp}

\noindent{\textbf{Adapted baselines and matched controls.} Because FINER targets real-image benchmarks with image-grounded reference semantics, we adapt its protocol to our T2I setting from the released prompt-side object--attribute specifications, avoiding an additional scene-graph extraction stage. For each prompt-side object or attribute specification, we generate four plausible same-family negative counterparts with GPT-4o and instantiate FINER's five-choice MCQ structure. We also build three matched binary controls: a prompt-external global negative, the owner-conditioned probe, and an explicitly negated paraphrase. All signals use the same primary VLM judge and are frozen before evaluation. Table~\ref{tab:finer_construction_example} gives an example.}

\noindent{\textbf{Evaluation unit and shared task.}
We use 896 diagnostic owner--attribute units per generator (7{,}168 across eight generators) to compare the methods.
Because FINER and \pvqa have non-commensurate native outputs,
we project both onto a binary Clean/Error task solely to compare whether
they flag a failure on the same unit.
Human-GT Clean is the only success label; Missing Object, Missing Attribute,
Wrong-Owner Binding, Leakage, and Non-Informative are grouped as Error
for this shared transfer comparison.
This grouping is operational and does not imply that every Error is an
ownership violation.}

{For FINER, PairAcc is the fraction of units for which both $q^{+}$ and $q^{-}$ match their prompt-derived answer keys.
We define PairFail only for the shared Clean/Error analysis as the complement of paired correctness.
The matched-control comparison retains 6,318 of 7,168 units (88.1\%) across all eight generators.
All confidence intervals use a 10{,}000-replicate
prompt-clustered paired bootstrap.}

\noindent{\textbf{Native adapted-FINER performance.} Under FINER's native paired metric on all eight generators, Attribute PairAcc is .603 [.577,.629] ($q^{+}/q^{-}$ accuracy .737/.639) and Object PairAcc is .852 [.839,.865] ($q^{+}/q^{-}$ accuracy .899/.878), showing that fine-grained attributes are substantially more challenging than object existence.}

\noindent{\textbf{Shared Clean/Error detection.} On the jointly matched all-eight subset, adapted FINER achieves .727 agreement and .697 Error F1, whereas full \pvqa reaches .818 agreement and .831 Error F1 (paired $\Delta$F1=+.134; 95\% CI: [.114,.155]). The gain is primarily recall-driven (.895 vs. .626) at comparable error precision (.776 vs. .787). Conditioning \pvqa on the routing-selected \textsc{Accept} tier raises Error F1 further to .865 [.847,.882] at 73.0\% coverage and lowers the Clean false-positive rate from .259 to .141 (Table~\ref{tab:finer_matched_any_error}).}

\begin{table*}[t]
\centering
\caption{
{Generator-wise adapted-FINER results (\%). Brackets denote 95\% prompt-clustered bootstrap CIs
($B{=}10{,}000$), and parenthetical values denote point-estimate ranks within each PairAcc column.
The 898 attribute pairs include two prompt-side atoms absent from the 896-unit diagnostic frame; restricting evaluation to the common units leaves all ranks unchanged.}
}
\label{tab:app_finer_generator_results}

\setlength{\tabcolsep}{5pt}
\renewcommand{\arraystretch}{1.08}
\small
\begin{tabular*}{\textwidth}{@{\extracolsep{\fill}}lccccc@{}}
\toprule
{Generator}
& {Attr. $q^{+}$}
& {Attr. $q^{-}$}
& {Attr. PairAcc}
& {Obj. PairAcc}
& {Total PairAcc} \\
\midrule
{SD1.5~\cite{sd15_2022_CVPR}}
& {50.1}
& {48.0}
& {38.6 [35.3, 42.0] (8)}
& {65.3 [62.6, 68.0] (8)}
& {52.8 [50.4, 55.1] (8)} \\
{SDXL~\cite{podell2023sdxl}}
& {65.8}
& {54.2}
& {49.0 [45.3, 52.6] (7)}
& {80.3 [77.8, 82.8] (7)}
& {65.6 [63.2, 67.9] (7)} \\
{SD3~\cite{sd3_sd3.5}}
& {76.8}
& {68.4}
& {65.7 [62.0, 69.3] (3)}
& {90.5 [88.6, 92.3] (2)}
& {78.8 [76.7, 80.9] (3)} \\
{SD3.5~\cite{sd3_sd3.5}}
& {80.2}
& {71.3}
& {69.3 [65.8, 72.7] (2)}
& {90.1 [88.1, 91.9] (3)}
& {80.3 [78.2, 82.2] (2)} \\
{FLUX~\cite{flux2024}}
& {77.1}
& {68.5}
& {65.0 [61.7, 68.4] (5)}
& {88.9 [86.8, 90.9] (4)}
& {77.6 [75.6, 79.7] (4)} \\
{IterComp~\cite{zhang2025itercomp}}
& {70.2}
& {58.1}
& {55.7 [51.8, 59.3] (6)}
& {86.1 [83.9, 88.3] (6)}
& {71.8 [69.5, 74.0] (6)} \\
{BiDPO~\cite{liu2026compositional}}
& {81.2}
& {67.7}
& {65.4 [61.9, 68.8] (4)}
& {88.0 [86.0, 89.9] (5)}
& {77.3 [75.3, 79.4] (5)} \\
{OSPO~\cite{oh2026ospo}}
& {\textbf{87.9}}
& {\textbf{74.8}}
& {\textbf{73.9 [70.6, 77.2]} (1)}
& {\textbf{92.8 [91.1, 94.3]} (1)}
& {\textbf{83.9 [82.0, 85.7]} (1)} \\
\bottomrule
\end{tabular*}
\end{table*}

\begin{figure*}[t]
\centering
\noindent%
\begin{minipage}[t]{0.487\textwidth}
    \centering
    \includegraphics[width=\linewidth]{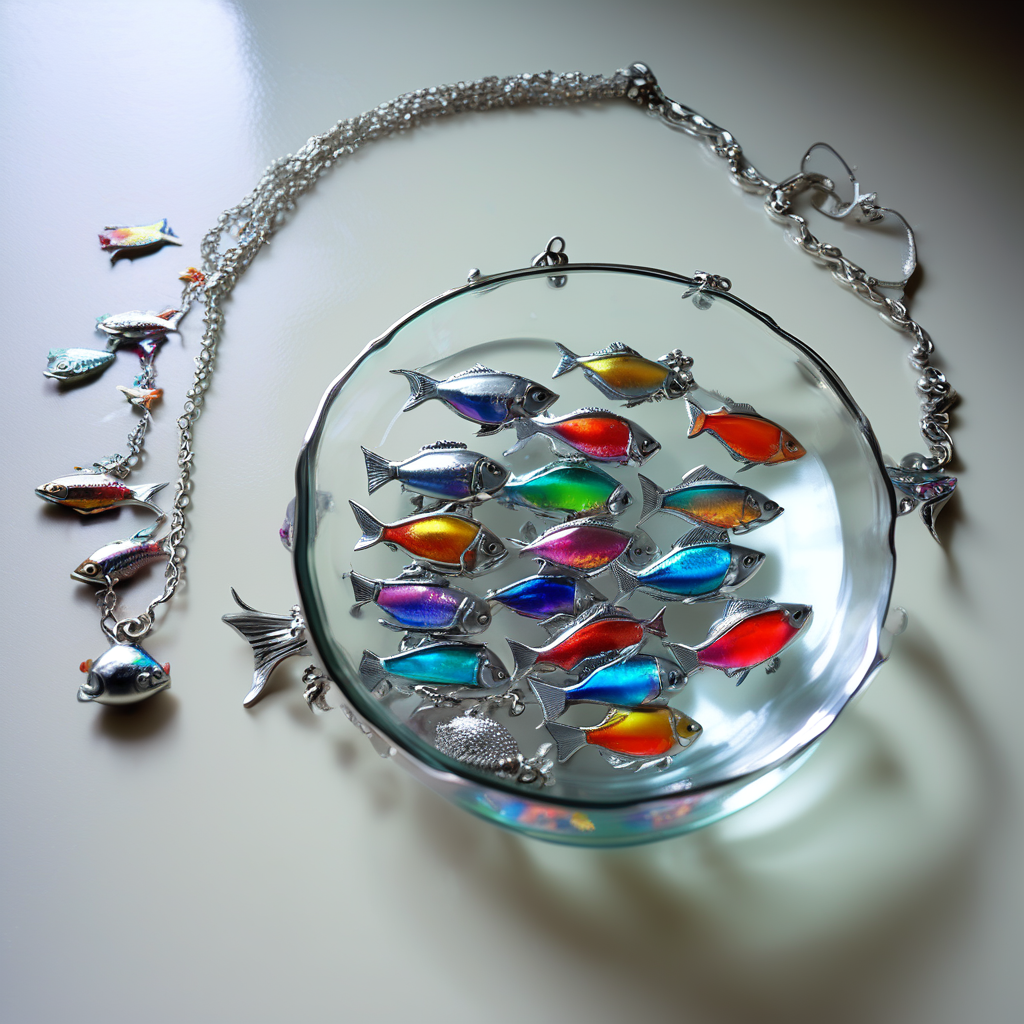}
    \par\vspace{2pt}
    \footnotesize\textbf{(a)}
\end{minipage}%
\hfill%
\begin{minipage}[t]{0.487\textwidth}
    \centering
    \includegraphics[width=\linewidth]{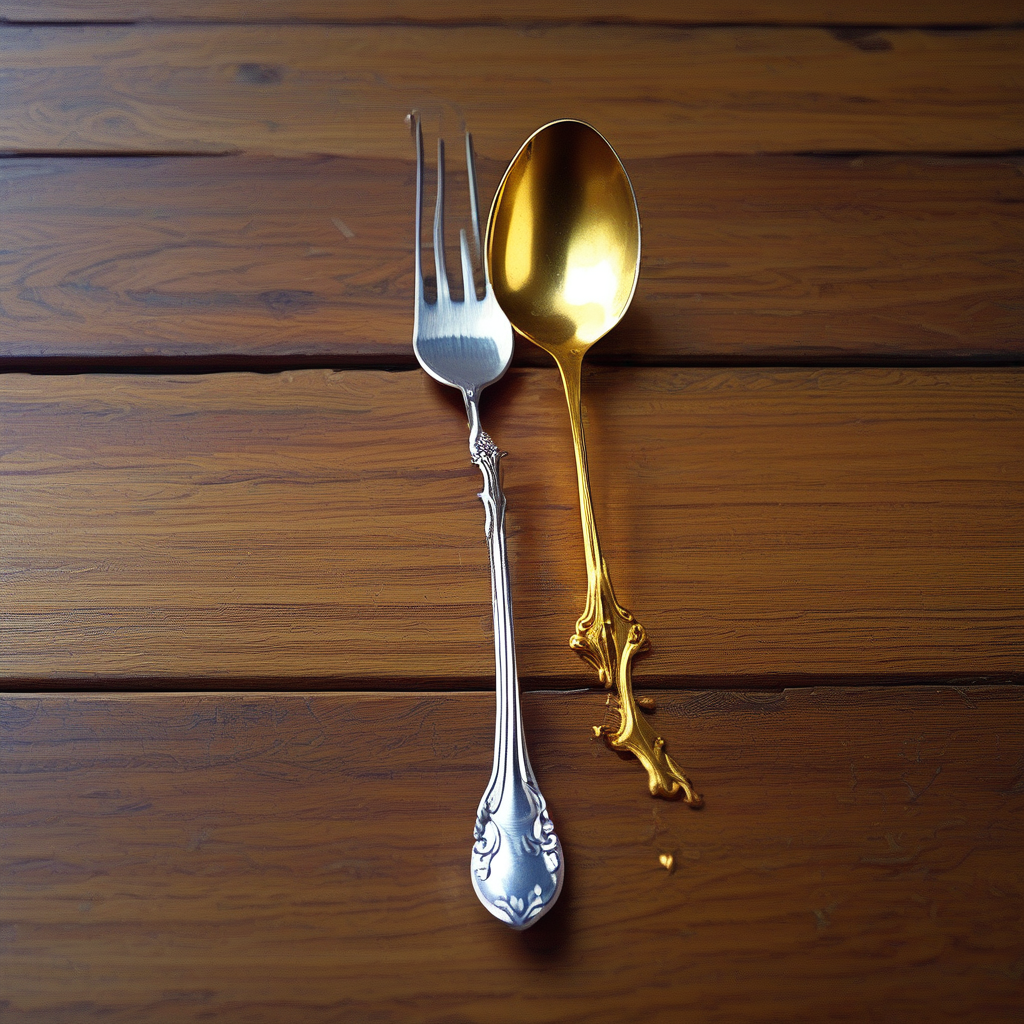}
    \par\vspace{2pt}
    \footnotesize\textbf{(b)}
\end{minipage}

\par\vspace{0.5em}
\begingroup
\footnotesize
\setlength{\tabcolsep}{3.5pt}
\renewcommand{\arraystretch}{1.12}
\begin{tabularx}{\textwidth}{@{}>{\raggedright\arraybackslash}p{0.26\textwidth}>{\raggedright\arraybackslash}p{0.275\textwidth}>{\raggedright\arraybackslash}X>{\raggedright\arraybackslash}p{0.145\textwidth}@{}}
\toprule
\textbf{Probe} & \textbf{Question} & \textbf{Selected option / answer} & \textbf{Meaning} \\
\midrule
\multicolumn{4}{@{}l}{{\textbf{(a) Prompt:} ``A silver necklace gleaming beside a glass bowl filled with colorful fish.''}} \\
{FINER $q^{+}$} & {``Can you see a colorful fish?''} & {``Yes. I can see a colorful fish.''} & {\cmark{} Correct} \\
{FINER $q^{-}$} & {``Can you see a white fish?''} & {``No, but colorful fish.''} & {\cmark{} Correct} \\
{\pvqa Owner probe} & {``Is the fish colorful?''} & {\Yes{}} & {Present on owner} \\
{\pvqa Non-owner probe} & {``Is the necklace colorful?''} & {\Yes{}} & {Present on necklace} \\
\multicolumn{4}{@{}c@{}}{{\textbf{Result:} FINER -- no error detected; \pvqa -- Owner${}=\Yes{}$, Non-owner${}=\Yes{}$ $\Rightarrow$ \textbf{Cross-Owner Leakage}.}} \\
\midrule
\multicolumn{4}{@{}l}{{\textbf{(b) Prompt:} ``A silver spoon lies to the left of a golden fork on a wooden table.''}} \\
{FINER $q^{+}$} & {``Can you see a silver spoon?''} & {``No, but I can see a gold spoon.''} & {\xmark{} Incorrect} \\
{FINER $q^{-}$} & {``Can you see a plastic spoon?''} & {``No, but gold spoon.''} & {\xmark{} Incorrect} \\
{\pvqa Owner probe} & {``Is the spoon silver?''} & {\No{}} & {Absent from owner} \\
{\pvqa Non-owner probe} & {``Is the fork silver?''} & {\Yes{}} & {Present on fork} \\
\multicolumn{4}{@{}c@{}}{{\textbf{Result:} FINER -- error detected but untyped; \pvqa -- Owner${}=\No{}$, Non-owner${}=\Yes{}$ $\Rightarrow$ \textbf{Wrong-Owner Binding}.}} \\
\bottomrule
\end{tabularx}
\endgroup
\caption{{Human-confirmed cases comparing adapted FINER and \pvqa on \textsc{Accept}-routed BiDPO units. FINER rows report the selected MCQ option and whether it matches the constructed answer key; \pvqa rows report the primary judge's answer. For the displayed owner and non-owner probes, the judge answers agree with the human annotations. In (a), FINER's questions remain anchored to the fish and therefore miss leakage to the necklace. In (b), FINER detects an error but cannot determine where \emph{silver} moved, whereas \pvqa localizes it on the fork.}}
\label{fig:finer_cases}
\end{figure*}

\noindent{\textbf{Detection versus diagnostic resolution.} Table~\ref{tab:finer_class_controls} shows that adapted FINER PairFail detects Missing Object, Missing Attribute, and Wrong-Owner Binding relatively often, but alarms on only .217 of Human-GT Leakage units. Leakage therefore accounts for 44.7\% of all Human-GT errors missed by adapted FINER. In contrast, \pvqa directly queries the transferred owner attribute, alerts on .821 of Leakage units, and assigns the exact Leakage diagnosis to .699. This difference follows from semantic provenance: Leakage can preserve the intended owner-side fact, allowing both FINER questions to remain correct even though the prompt-defined attribute also appears on a co-prompt non-owner (see Figure~\ref{fig:finer_cases} for an example).}

\noindent{\textbf{Negative source and surface form.} Owner conditioning improves Error F1 over the prompt-external global negative control by .230 [.189,.272] (.524 vs. .294). Holding the owner-conditioned proposition fixed, explicit negation reduces Error F1 by .036 [.022,.051] in magnitude (.488 vs. .524) while lowering Clean FPR from .157 to .134. We therefore interpret the surface-form effect as a recall--false-positive trade-off. The larger difference arises from the semantic source of the queried counterfactual rather than surface polarity alone.}

{Together, these results clarify that negative querying is a shared primitive rather than the novelty of \pvqa. FINER tests whether an MLLM rejects image-unsupported alternatives, whereas \pvqa tests whether a T2I output preserves prompt-defined ownership. Source-conditioned construction improves coverage of ownership leakage; Diagnostic Inference determines the type of ownership failure; and Reliability Routing converts the remaining judge-error trade-off into a coverage-qualified report.}

\noindent{\textbf{Generator-wise adapted FINER results.}
Table~\ref{tab:app_finer_generator_results} reports adapted-FINER results for
all eight generators, using Attribute PairAcc as the primary measure and
Object and Total PairAcc as complementary results.
At the point-estimate level, Attribute PairAcc is broadly consistent with the
extremes of the \pvqa \emph{Overall Clean} scorecard
(Table~\ref{tab:app_scorecard_ci}):
OSPO ranks first under both evaluations, SD3 ranks third under both,
and SDXL and SD1.5 occupy the bottom two positions.

The middle ordering differs.
SD3.5 and BiDPO rank second and fourth under FINER, compared with fourth and
sixth under \pvqa, whereas FLUX ranks fifth under FINER but second under \pvqa.
These FINER ranks are not all statistically resolved.
Under Attribute PairAcc, paired CIs separate SD3.5 from SD3, FLUX, and BiDPO,
whereas all three pairwise differences among SD3, FLUX, and BiDPO include zero.
Most notably, \pvqa Overall Clean separates FLUX from BiDPO by
16.9 percentage points (95\% CI: [12.9, 20.9]), whereas their Attribute PairAcc
difference is only $-0.3$ points (95\% CI: [$-3.8$, 3.2]).

Thus, the two evaluations are broadly consistent at the extremes,
but FINER does not reproduce the ownership-sensitive middle-tier distinctions
of the \pvqa scorecard.
A single cross-method ranking is not directly meaningful because adapted FINER
tests a prompt-specified configuration and its same-owner corrupted counterpart,
$(o,a)\rightarrow(o,a')$, whereas \pvqa explicitly diagnoses cross-owner transfer,
$(o,a)\rightarrow(t,a)$.}

\section{Extended Related Work}
\label{app:extended_related_work}

\subsection{Compositional T2I Evaluation}
T2I evaluation has increasingly shifted from aggregate quality metrics, global similarity, and holistic multi-task benchmarks~\cite{imagen_neurips2022,tise_eccv2022,het2i_2022,dalleval_iccv2023,hrsbench_iccv2023} toward fine-grained compositional prompt following. GenEval and GenEval2 evaluate visual primitives such as object presence, attributes, count, and spatial relations~\cite{ghosh2023geneval,geneval2_arxiv2025}; T2I-CompBench and T2I-CompBench++ cover broader compositional phenomena~\cite{t2icomp_neruips2023,t2icomp++_tpami2025}; GenAI-Bench uses VLM-based scoring~\cite{genai_arxiv2024}; and RareBench focuses on rare object--attribute combinations~\cite{r2f_iclr2025}. These benchmarks demonstrate that compositional generation remains challenging, but typically summarize performance with aggregate scores or positive fact-verification. \pvqa is complementary: it adds a diagnostic audit layer that tests whether prompt-specified attributes are restricted to their intended owners.

\subsection{VQA-Based and Counterfactual Evaluation}
\label{app:vqa_counterfactual}

{VQA-based protocols improve evaluation interpretability by decomposing prompts into atomic visual questions. TIFA generates question--answer pairs for image-faithfulness evaluation~\cite{tifa_cvpr2023}, DSG organizes questions through dependency-aware scene representations~\cite{cho2024davidsonian}, and CompAlign combines prompt decomposition with MLLM feedback~\cite{wan2025compalign}. These protocols primarily verify required prompt content. Caption-level hard-negative benchmarks such as CREPE and SugarCrePE further show that positive examples alone are insufficient for evaluating compositional understanding~\cite{ma2023crepe,hsieh2023sugarcrepe}. Their negatives perturb captions to test text--image discrimination, whereas \pvqa localizes the counterfactual test to prompt-defined attribute ownership within generated images. Given an owner--attribute pair $(o,a)$, \pvqa asks whether $a$ appears on a specific co-prompt non-owner $t$ and jointly interprets this evidence with object-presence and required-attribute probes.}

\subsection{Negative-Query Evaluation and VLM Judge Reliability}
\label{app:negative_query_reliability}

\noindent{\textbf{Negative-query evaluation.} FINER~\cite{xiao2026finer} is the closest related negative-query framework but addresses a different evaluation target. It evaluates MLLM hallucination using paired positive and negative queries, where the negative query replaces an object or attribute with a plausible but image-unsupported alternative. In \pvqa, the VLM instead serves as an automated judge of generated images, and the queried fact is derived from a prompt-specified owner--attribute pair and a particular co-prompt non-owner. Consequently, a visually grounded \Yes{} answer to an expected-\No{} probe is not necessarily a VLM failure: it can constitute valid evidence that the T2I model assigned the attribute to the wrong entity. \pvqa therefore interprets ownership-probe answers jointly with positive probes to produce structured generation diagnoses rather than a paired-query accuracy score.}

\smallskip
\noindent{\textbf{Judge reliability and diagnostic audits.} Using VLMs as automated judges remains vulnerable to hallucination, response bias, and inconsistency~\cite{pope_emnlp2023,hallusionbench_cvpr2024,rbench_icml2024,trihe_tmlr2025,pham2024h}. POPE studies object hallucination through yes/no questions about present and absent objects~\cite{pope_emnlp2023}, while HallusionBench and H-POPE examine visual illusion, language hallucination, and fine-grained hallucination behavior~\cite{hallusionbench_cvpr2024,pham2024h}. FINER additionally demonstrates that fine-grained negative queries can induce false-positive hallucinations~\cite{xiao2026finer}. This issue is particularly consequential for \pvqa: a judge false \Yes{} to an ownership-violation probe can fabricate an otherwise unsupported ownership alarm. Accordingly, \pvqa treats such alarms as tentative evidence and routes automatic judgments using AOC false alarms, cross-VLM disagreement, repeatability instability, and logical contradictions. FineGRAIN studies a broader T2I failure taxonomy~\cite{hayes2026finegrain}; \pvqa focuses specifically on multi-object attribute ownership and couples diagnosis with explicit judge-reliability auditing.}

\section{Experiment Details}
\label{app:experiment_detail}

\noindent\textbf{T2I Generators.}
{We evaluate eight open T2I generators with full human ground truth: Stable Diffusion 1.5 (SD~1.5)~\cite{sd15_2022_CVPR} and SDXL~\cite{podell2023sdxl} as U-Net-based baselines; Stable Diffusion 3 (SD3)~\cite{sd3_sd3.5}, Stable Diffusion 3.5 (SD3.5)~\cite{sd3_sd3.5}, and FLUX.1-dev~\cite{flux2024} as Transformer-based flow models; and IterComp~\cite{zhang2025itercomp}, BiDPO~\cite{liu2026compositional}, and OSPO (Janus-Pro-7B)~\cite{oh2026ospo,chen2025janus} as composition-aligned models. For each prompt and generator, we produce one image using seed 42. SD3, SD3.5, and FLUX.1-dev generate at $1024\times1024$ with classifier-free guidance 3.5, using 50 sampling steps for the Stable Diffusion family and 20 for FLUX.1-dev. SD~1.5 generates at its original $512\times512$ resolution (50 steps, guidance 7.5). SDXL, IterComp, and BiDPO generate at $1024\times1024$ with SDXL stock settings (50 steps, guidance 5.0), where BiDPO applies its released LoRA weights on the SDXL base model. OSPO is an autoregressive generator producing images at its original $384\times384$ resolution (classifier-free-guidance weight 5.0, temperature 1.0). No negative prompts are used. All generators are evaluated on the same prompt set using the original benchmark prompt text without manual rewriting.}

\noindent\textbf{VLM Judges.}
As specified in the main text, we use Qwen3-VL-8B-Instruct~\cite{bai2025qwen3} as the primary VLM judge and InternVL3-8B~\cite{zhu2025internvl3} and Gemma3-12B~\cite{gemma_2025} as cross-check judges. For binary probes, VLM responses are normalized by comparing the softmax mass assigned to \Yes{} and \No{} token IDs and taking the higher-probability answer. Count responses are parsed into non-negative integers when possible. Repeatability is measured with $K=3$ stochastic samples at temperature 0.7.

\noindent\textbf{Metrics.}
Diagnostic-distribution rates, agreement rates, and Cohen's $\kappa$ are reported as point estimates unless confidence intervals are explicitly provided.

\noindent{\textbf{Computational and Monetary Costs.} Prompt parsing over the candidate pool processed 1{,}923 prompts in 1{,}603 GPT-4o calls and cost approximately \$10. Atom parsing and question realization required approximately 1{,}192 additional calls to construct 6{,}432 candidate questions, costing approximately \$5. Thus, benchmark construction incurred approximately \$15 in paid API costs. Across all eight generators, local VLM judging and repeatability evaluation required approximately 323{,}000 question-level inferences and 40 GPU-hours on NVIDIA RTX A6000 (48\,GB) GPUs, using one GPU per judge. This total comprises 136{,}647 judge inferences across the three judges (18 GPU-hours) and approximately 186{,}000 repeatability inferences (22 GPU-hours). Applying the full local protocol to one additional generator requires approximately 4 GPU-hours. Human grounding comprised 39{,}289 annotation cells under a two-pass protocol across 21 batches (approximately 50 prompts per batch). Based on the annotation-interface structure (approximately 90 minutes per batch pass), we estimate approximately 63 person-hours across all eight T2I models, excluding adjudication.}

{
    \small
    \begin{thebibliography}{39}
\providecommand{\natexlab}[1]{#1}
\providecommand{\url}[1]{\texttt{#1}}
\expandafter\ifx\csname urlstyle\endcsname\relax
  \providecommand{\doi}[1]{doi: #1}\else
  \providecommand{\doi}{doi: \begingroup \urlstyle{rm}\Url}\fi

\bibitem[Bai et~al.(2025)Bai, Cai, Chen, Chen, Chen, Cheng, Deng, Ding, Gao,
  Ge, et~al.]{bai2025qwen3}
Shuai Bai, Yuxuan Cai, Ruizhe Chen, Keqin Chen, Xionghui Chen, Zesen Cheng,
  Lianghao Deng, Wei Ding, Chang Gao, Chunjiang Ge, et~al.
\newblock Qwen3-vl technical report.
\newblock \emph{arXiv preprint arXiv:2511.21631}, 2025.

\bibitem[Bakr et~al.(2023)Bakr, Sun, Shen, Khan, Li, and
  Elhoseiny]{hrsbench_iccv2023}
Eslam~Mohamed Bakr, Pengzhan Sun, Xiaoqian Shen, Faizan~Farooq Khan, Li~Erran
  Li, and Mohamed Elhoseiny.
\newblock {HRS-Bench}: Holistic, reliable and scalable benchmark for
  text-to-image models.
\newblock In \emph{Proceedings of the IEEE/CVF International Conference on
  Computer Vision (ICCV)}, pages 20041--20053, 2023.

\bibitem[Chen et~al.(2025)Chen, Wu, Liu, Pan, Liu, Xie, Yu, and
  Ruan]{chen2025janus}
Xiaokang Chen, Zhiyu Wu, Xingchao Liu, Zizheng Pan, Wen Liu, Zhenda Xie,
  Xingkai Yu, and Chong Ruan.
\newblock Janus-pro: Unified multimodal understanding and generation with data
  and model scaling.
\newblock \emph{arXiv preprint arXiv:2501.17811}, 2025.

\bibitem[Cherti et~al.(2023)Cherti, Beaumont, Wightman, Wortsman, Ilharco,
  Gordon, Schuhmann, Schmidt, and Jitsev]{openclip}
Mehdi Cherti, Romain Beaumont, Ross Wightman, Mitchell Wortsman, Gabriel
  Ilharco, Cade Gordon, Christoph Schuhmann, Ludwig Schmidt, and Jenia Jitsev.
\newblock Reproducible scaling laws for contrastive language-image learning.
\newblock In \emph{Proceedings of the IEEE/CVF conference on computer vision
  and pattern recognition}, pages 2818--2829, 2023.

\bibitem[Cho et~al.(2023)Cho, Zala, and Bansal]{dalleval_iccv2023}
Jaemin Cho, Abhay Zala, and Mohit Bansal.
\newblock {DALL-Eval}: Probing the reasoning skills and social biases of
  text-to-image generation models.
\newblock In \emph{Proceedings of the IEEE/CVF International Conference on
  Computer Vision (ICCV)}, pages 3043--3054, 2023.

\bibitem[Cho et~al.(2024)Cho, Hu, Baldridge, Garg, Anderson, Krishna, Bansal,
  Pont-Tuset, and Wang]{cho2024davidsonian}
Jaemin Cho, Yushi Hu, Jason Baldridge, Roopal Garg, Peter Anderson, Ranjay
  Krishna, Mohit Bansal, Jordi Pont-Tuset, and Su Wang.
\newblock Davidsonian scene graph: Improving reliability in fine-grained
  evaluation for text-to-image generation.
\newblock In \emph{International conference on learning representations}, 2024.

\bibitem[Dinh et~al.(2022)Dinh, Nguyen, and Hua]{tise_eccv2022}
Tan~M. Dinh, Rang Nguyen, and Binh-Son Hua.
\newblock {TISE}: Bag of metrics for text-to-image synthesis evaluation.
\newblock In \emph{Proceedings of the European Conference on Computer Vision
  (ECCV)}, pages 594--609, 2022.

\bibitem[Esser et~al.(2024)Esser, Kulal, Blattmann, Entezari, M{\"u}ller,
  Saini, Levi, Lorenz, Sauer, Boesel, et~al.]{sd3_sd3.5}
Patrick Esser, Sumith Kulal, Andreas Blattmann, Rahim Entezari, Jonas
  M{\"u}ller, Harry Saini, Yam Levi, Dominik Lorenz, Axel Sauer, Frederic
  Boesel, et~al.
\newblock Scaling rectified flow transformers for high-resolution image
  synthesis.
\newblock In \emph{Forty-first international conference on machine learning},
  2024.

\bibitem[Ghosh et~al.(2023)Ghosh, Hajishirzi, and Schmidt]{ghosh2023geneval}
Dhruba Ghosh, Hannaneh Hajishirzi, and Ludwig Schmidt.
\newblock Geneval: An object-focused framework for evaluating text-to-image
  alignment.
\newblock \emph{Advances in Neural Information Processing Systems},
  36:\penalty0 52132--52152, 2023.

\bibitem[Guan et~al.(2024)Guan, Liu, Wu, Xian, Li, Liu, Wang, Chen, Huang,
  Yacoob, et~al.]{hallusionbench_cvpr2024}
Tianrui Guan, Fuxiao Liu, Xiyang Wu, Ruiqi Xian, Zongxia Li, Xiaoyu Liu, Xijun
  Wang, Lichang Chen, Furong Huang, Yaser Yacoob, et~al.
\newblock Hallusionbench: an advanced diagnostic suite for entangled language
  hallucination and visual illusion in large vision-language models.
\newblock In \emph{Proceedings of the IEEE/CVF conference on computer vision
  and pattern recognition}, pages 14375--14385, 2024.

\bibitem[Han et~al.(2026)Han, Fan, Fu, Li, Li, Cui, Wang, Tai, Sun, Guo, and
  Li]{han2024evalmuse}
Shuhao Han, Haotian Fan, Jiachen Fu, Liang Li, Tao Li, Junhui Cui, Yunqiu Wang,
  Yang Tai, Jingwei Sun, Chun-Le Guo, and Chongyi Li.
\newblock Evalmuse-40k: A fine-grained benchmark with comprehensive human
  annotations for text-to-image generation model alignment evaluation.
\newblock \emph{Proceedings of the AAAI Conference on Artificial Intelligence},
  40\penalty0 (6):\penalty0 4583–4591, 2026.

\bibitem[Hayes et~al.(2025)Hayes, Goldblum, Sehwag, Somepalli, Panda, and
  Goldstein]{hayes2026finegrain}
Kevin Hayes, Micah Goldblum, Vikash Sehwag, Gowthami Somepalli, Ashwinee Panda,
  and Tom Goldstein.
\newblock Finegrain: Evaluating failure modes of text-to-image models with
  vision language model judges.
\newblock \emph{Advances in Neural Information Processing Systems}, 38, 2025.

\bibitem[Hsieh et~al.(2023)Hsieh, Zhang, Ma, Kembhavi, and
  Krishna]{hsieh2023sugarcrepe}
Cheng-Yu Hsieh, Jieyu Zhang, Zixian Ma, Aniruddha Kembhavi, and Ranjay Krishna.
\newblock Sugarcrepe: Fixing hackable benchmarks for vision-language
  compositionality.
\newblock \emph{Advances in neural information processing systems},
  36:\penalty0 31096--31116, 2023.

\bibitem[Hu et~al.(2023)Hu, Liu, Kasai, Wang, Ostendorf, Krishna, and
  Smith]{tifa_cvpr2023}
Yushi Hu, Benlin Liu, Jungo Kasai, Yizhong Wang, Mari Ostendorf, Ranjay
  Krishna, and Noah~A Smith.
\newblock Tifa: Accurate and interpretable text-to-image faithfulness
  evaluation with question answering.
\newblock In \emph{Proceedings of the IEEE/CVF International Conference on
  Computer Vision}, pages 20406--20417, 2023.

\bibitem[Huang et~al.(2023)Huang, Sun, Xie, Li, and Liu]{t2icomp_neruips2023}
Kaiyi Huang, Kaiyue Sun, Enze Xie, Zhenguo Li, and Xihui Liu.
\newblock T2i-compbench: A comprehensive benchmark for open-world compositional
  text-to-image generation.
\newblock \emph{Advances in Neural Information Processing Systems},
  36:\penalty0 78723--78747, 2023.

\bibitem[Huang et~al.(2025)Huang, Duan, Sun, Xie, Li, and
  Liu]{t2icomp++_tpami2025}
Kaiyi Huang, Chengqi Duan, Kaiyue Sun, Enze Xie, Zhenguo Li, and Xihui Liu.
\newblock T2i-compbench++: An enhanced and comprehensive benchmark for
  compositional text-to-image generation.
\newblock \emph{IEEE Transactions on Pattern Analysis and Machine
  Intelligence}, 47\penalty0 (5):\penalty0 3563--3579, 2025.

\bibitem[Hurst et~al.(2024)Hurst, Lerer, Goucher, Perelman, Ramesh, Clark,
  Ostrow, Welihinda, Hayes, Radford, et~al.]{gpt4o_2024}
Aaron Hurst, Adam Lerer, Adam~P Goucher, Adam Perelman, Aditya Ramesh, Aidan
  Clark, AJ Ostrow, Akila Welihinda, Alan Hayes, Alec Radford, et~al.
\newblock Gpt-4o system card.
\newblock \emph{arXiv preprint arXiv:2410.21276}, 2024.

\bibitem[Kamath et~al.(2025)Kamath, Chang, Krishna, Zettlemoyer, Hu, and
  Ghazvininejad]{geneval2_arxiv2025}
Amita Kamath, Kai-Wei Chang, Ranjay Krishna, Luke Zettlemoyer, Yushi Hu, and
  Marjan Ghazvininejad.
\newblock Geneval 2: Addressing benchmark drift in text-to-image evaluation.
\newblock \emph{arXiv preprint arXiv:2512.16853}, 2025.

\bibitem[Labs(2024)]{flux2024}
Black~Forest Labs.
\newblock Flux.
\newblock \url{https://github.com/black-forest-labs/flux}, 2024.

\bibitem[Li et~al.(2024{\natexlab{a}})Li, Lin, Pathak, Li, Fei, Wu, Xia, Zhang,
  Neubig, and Ramanan]{genai_arxiv2024}
Baiqi Li, Zhiqiu Lin, Deepak Pathak, Jiayao Li, Yixin Fei, Kewen Wu, Xide Xia,
  Pengchuan Zhang, Graham Neubig, and Deva Ramanan.
\newblock Evaluating and improving compositional text-to-visual generation.
\newblock In \emph{Proceedings of the IEEE/CVF Conference on Computer Vision
  and Pattern Recognition (CVPR) Workshops}, pages 5290--5301,
  2024{\natexlab{a}}.

\bibitem[Li et~al.(2023)Li, Du, Zhou, Wang, Zhao, and Wen]{pope_emnlp2023}
Yifan Li, Yifan Du, Kun Zhou, Jinpeng Wang, Xin Zhao, and Ji-Rong Wen.
\newblock Evaluating object hallucination in large vision-language models.
\newblock In \emph{Proceedings of the 2023 Conference on Empirical Methods in
  Natural Language Processing}, pages 292--305, Singapore, 2023. Association
  for Computational Linguistics.

\bibitem[Li et~al.(2024{\natexlab{b}})Li, Meng, Li, Yang, Zhang, Ma, Li, Yang,
  Yang, Yang, et~al.]{laionsg_arxiv2024}
Zejian Li, Chenye Meng, Yize Li, Ling Yang, Shengyuan Zhang, Jiarui Ma, Jiayi
  Li, Guang Yang, Changyuan Yang, Zhiyuan Yang, et~al.
\newblock Laion-sg: An enhanced large-scale dataset for training complex
  image-text models with structural annotations.
\newblock \emph{arXiv preprint arXiv:2412.08580}, 2024{\natexlab{b}}.

\bibitem[Liu et~al.(2026)Liu, Peng, Chen, and Wu]{liu2026compositional}
Zhuohan Liu, Wujian Peng, Yitong Chen, and Zuxuan Wu.
\newblock Compositional text-to-image generation via region-aware bimodal
  direct preference optimization.
\newblock In \emph{Proceedings of the IEEE/CVF Conference on Computer Vision
  and Pattern Recognition}, pages 36604--36614, 2026.

\bibitem[Ma et~al.(2023)Ma, Hong, Gul, Gandhi, Gao, and Krishna]{ma2023crepe}
Zixian Ma, Jerry Hong, Mustafa~Omer Gul, Mona Gandhi, Irena Gao, and Ranjay
  Krishna.
\newblock Crepe: Can vision-language foundation models reason compositionally?
\newblock In \emph{Proceedings of the IEEE/CVF Conference on Computer Vision
  and Pattern Recognition}, pages 10910--10921, 2023.

\bibitem[Oh et~al.(2026)Oh, Kim, Kim, Chi, and Kim]{oh2026ospo}
Yoonjin Oh, Yongjin Kim, Hyomin Kim, Donghwan Chi, and Sungwoong Kim.
\newblock Ospo: Object-centric self-improving preference optimization for
  text-to-image generation.
\newblock In \emph{Proceedings of the IEEE/CVF Conference on Computer Vision
  and Pattern Recognition}, pages 7620--7631, 2026.

\bibitem[Park et~al.(2025)Park, Kim, Moon, Kim, Lee, and Cho]{r2f_iclr2025}
Dongmin Park, Sebin Kim, Taehong Moon, Minkyu Kim, Kangwook Lee, and Jaewoong
  Cho.
\newblock Rare-to-frequent: Unlocking compositional generation power of
  diffusion models on rare concepts with llm guidance.
\newblock In \emph{International conference on learning representations}, 2025.

\bibitem[Petsiuk et~al.(2022)Petsiuk, Siemenn, Surbehera, Chin, Tyser, Hunter,
  Raghavan, Hicke, Plummer, Kerret, et~al.]{het2i_2022}
Vitali Petsiuk, Alexander~E. Siemenn, Saisamrit Surbehera, Zad Chin, Keith
  Tyser, Gregory~Euphrates Hunter, Arvind Raghavan, Yann Hicke, Bryan~A.
  Plummer, Ori Kerret, et~al.
\newblock Human evaluation of text-to-image models on a multi-task benchmark.
\newblock \emph{arXiv preprint arXiv:2211.12112}, 2022.

\bibitem[Pham and Schott(2024)]{pham2024h}
Nhi Pham and Michael Schott.
\newblock H-pope: Hierarchical polling-based probing evaluation of
  hallucinations in large vision-language models.
\newblock \emph{arXiv preprint arXiv:2411.04077}, 2024.

\bibitem[Podell et~al.(2024)Podell, English, Lacey, Blattmann, Dockhorn,
  M{\"u}ller, Penna, and Rombach]{podell2023sdxl}
Dustin Podell, Zion English, Kyle Lacey, Andreas Blattmann, Tim Dockhorn, Jonas
  M{\"u}ller, Joe Penna, and Robin Rombach.
\newblock Sdxl: Improving latent diffusion models for high-resolution image
  synthesis.
\newblock In \emph{International Conference on Learning Representations}, 2024.

\bibitem[Radford et~al.(2021)Radford, Kim, Hallacy, Ramesh, Goh, Agarwal,
  Sastry, Askell, Mishkin, Clark, et~al.]{clip}
Alec Radford, Jong~Wook Kim, Chris Hallacy, Aditya Ramesh, Gabriel Goh,
  Sandhini Agarwal, Girish Sastry, Amanda Askell, Pamela Mishkin, Jack Clark,
  et~al.
\newblock Learning transferable visual models from natural language
  supervision.
\newblock In \emph{International conference on machine learning}, pages
  8748--8763. PmLR, 2021.

\bibitem[Rombach et~al.(2022)Rombach, Blattmann, Lorenz, Esser, and
  Ommer]{sd15_2022_CVPR}
Robin Rombach, Andreas Blattmann, Dominik Lorenz, Patrick Esser, and Bj\"orn
  Ommer.
\newblock High-resolution image synthesis with latent diffusion models.
\newblock In \emph{Proceedings of the IEEE/CVF Conference on Computer Vision
  and Pattern Recognition (CVPR)}, pages 10684--10695, 2022.

\bibitem[Saharia et~al.(2022)Saharia, Chan, Saxena, Li, Whang, Denton,
  Ghasemipour, Gontijo~Lopes, Karagol~Ayan, Salimans,
  et~al.]{imagen_neurips2022}
Chitwan Saharia, William Chan, Saurabh Saxena, Lala Li, Jay Whang, Emily~L
  Denton, Kamyar Ghasemipour, Raphael Gontijo~Lopes, Burcu Karagol~Ayan, Tim
  Salimans, et~al.
\newblock Photorealistic text-to-image diffusion models with deep language
  understanding.
\newblock \emph{Advances in neural information processing systems},
  35:\penalty0 36479--36494, 2022.

\bibitem[Team(2025)]{gemma_2025}
Gemma Team.
\newblock Gemma 3 technical report, 2025.

\bibitem[Wan and Chang(2025)]{wan2025compalign}
Yixin Wan and Kai-Wei Chang.
\newblock Compalign: Improving compositional text-to-image generation with a
  complex benchmark and fine-grained feedback.
\newblock \emph{arXiv preprint arXiv:2505.11178}, 2025.

\bibitem[Wu et~al.(2025)Wu, Chung, Chen, and Yeung]{trihe_tmlr2025}
Junjie Wu, Tsz~Ting Chung, Kai Chen, and Dit-Yan Yeung.
\newblock Unified triplet-level hallucination evaluation for large
  vision-language models.
\newblock \emph{Transactions on Machine Learning Research}, 2025.

\bibitem[Wu et~al.(2024)Wu, Ji, Huang, Li, Wu, Sun, and Ji]{rbench_icml2024}
Mingrui Wu, Jiayi Ji, Oucheng Huang, Jiale Li, Yuhang Wu, Xiaoshuai Sun, and
  Rongrong Ji.
\newblock Evaluating and analyzing relationship hallucinations in large
  vision-language models.
\newblock In \emph{Proceedings of the 41st International Conference on Machine
  Learning}, pages 53553--53570, 2024.

\bibitem[Xiao et~al.(2026)Xiao, Kim, Xian, Akata, and Alaniz]{xiao2026finer}
Rui Xiao, Sanghwan Kim, Yongqin Xian, Zeynep Akata, and Stephan Alaniz.
\newblock Finer: Mllms hallucinate under fine-grained negative queries.
\newblock In \emph{Proceedings of the IEEE/CVF Conference on Computer Vision
  and Pattern Recognition (CVPR)}, 2026.

\bibitem[Zhang et~al.(2025)Zhang, Yang, Li, Cai, xie jiake, Tang, Yang, Wang,
  and CUI]{zhang2025itercomp}
Xinchen Zhang, Ling Yang, Guohao Li, YaQi Cai, xie jiake, Yong Tang, Yujiu
  Yang, Mengdi Wang, and Bin CUI.
\newblock Itercomp: Iterative composition-aware feedback learning from model
  gallery for text-to-image generation.
\newblock In \emph{International Conference on Learning Representations}, 2025.

\bibitem[Zhu et~al.(2025)Zhu, Wang, Chen, Liu, Ye, Gu, Tian, Duan, Su, Shao,
  et~al.]{zhu2025internvl3}
Jinguo Zhu, Weiyun Wang, Zhe Chen, Zhaoyang Liu, Shenglong Ye, Lixin Gu, Hao
  Tian, Yuchen Duan, Weijie Su, Jie Shao, et~al.
\newblock Internvl3: Exploring advanced training and test-time recipes for
  open-source multimodal models.
\newblock \emph{arXiv preprint arXiv:2504.10479}, 2025.

\end{thebibliography}

}
\end{document}